%% file: main.tex
\PassOptionsToPackage{table}{xcolor}
\documentclass[10pt,logo]{hitsztechreport}
\input{report-preamble}
\input{metadata}

\begin{document}
\maketitle
\input{sec/0_abstract}

\input{sec/1_intro}

\input{sec/2_related_work}
\input{sec/3_method}

\input{sec/4_experiment}

\input{sec/5_conclusion}

\FloatBarrier
{\small\setlength{\parskip}{0pt}\setlength{\bibsep}{0pt plus .3pt}\bibliographystyle{ieeenat_fullname}\bibliography{main}}

\input{sec/X_suppl}

\end{document}

%% file: report-preamble.tex
\usepackage{flafter}
\usepackage[numbers,sort&compress]{natbib}
\usepackage{subcaption,placeins,float,wrapfig,adjustbox,longtable,pgfplots}
\pgfplotsset{compat=1.18}
\usepackage[noabbrev,nameinlink]{cleveref}
\makeatletter
\renewcommand\AB@affilsepx{\protect\\\protect\Affilfont}
\makeatother
\renewcommand\Affilfont{\normalfont\fontsize{9}{11}\selectfont}
\fancypagestyle{firststyle}{\fancyhf{}\fancyhead[L]{\includegraphics[height=14mm]{\institutionlogo}}\fancyhead[R]{}}
\newcommand{\reportprojecturl}{}
\let\hitoldmaketitle\maketitle
\renewcommand{\maketitle}{\hitoldmaketitle\vspace{-15pt}{\small\noindent\textsuperscript{\ensuremath{\dagger}}Corresponding author: Yangyang Xu.\par}\ifdefempty{\reportprojecturl}{}{{\small\ttfamily\color{HITBlue}\href{\reportprojecturl}{\reportprojecturl}\par}}\vspace{7pt}}
\newcommand{\beginsupplement}{\clearpage\appendix\setcounter{figure}{0}\setcounter{table}{0}\setcounter{equation}{0}\renewcommand{\thefigure}{S\arabic{figure}}\renewcommand{\thetable}{S\arabic{table}}\renewcommand{\theequation}{S\arabic{equation}}\renewcommand{\theHfigure}{supp.\arabic{figure}}\renewcommand{\theHtable}{supp.\arabic{table}}\renewcommand{\theHequation}{supp.\arabic{equation}}{\titlefont Supplementary Material\par}\medskip\linespread{1.0}\selectfont}
\providecommand{\maketitlesupplementary}{\beginsupplement}

\definecolor{cvprblue}{rgb}{0.21,0.49,0.74}

\usepackage{booktabs}
\usepackage{graphicx}
\usepackage{multirow}
\usepackage{tabularx}

\usepackage[table]{xcolor}
\definecolor{oursbg}{RGB}{230,240,250}
\usepackage[normalem]{ulem}

\usepackage[most]{tcolorbox}

\usepackage{tabularx}
\usepackage{booktabs}
\usepackage{tcolorbox}
\usepackage{tikz}
\tcbuselibrary{skins}

\definecolor{promptbg}{HTML}{F7F9FC}
\definecolor{prompttitle}{HTML}{E8EFF6}
\definecolor{promptborder}{HTML}{CAD7E4}
\definecolor{prompttext}{HTML}{304B66}
\definecolor{promptfail}{HTML}{A15D55}
\definecolor{promptpass}{HTML}{487C6B}

\usepackage{caption}
\usepackage{amssymb}

\newif\ifshowchanges
\showchangesfalse

\makeatletter
\@ifpackageloaded{ulem}{\normalem}{\usepackage[normalem]{ulem}}
\makeatother

\definecolor{ExpRevisionDelete}{HTML}{C62828}
\definecolor{ExpRevisionAdd}{HTML}{008238}

\newif\ifshowexprevisions
\newif\ifshoworiginalrevision

\usepackage{fix-cm}

%% file: metadata.tex
\title{SPIRE: Spatially-grounded Progressive Injection with Reciprocal Exchange for Medical Reasoning Segmentation}
\author[1]{Xinting Zhang}\author[2]{Jiayuan Xie}\author[1,\ensuremath{\dagger}]{Yangyang Xu}\author[1]{Jun Yu}
\affil[1]{Harbin Institute of Technology, Shenzhen}\affil[2]{Hong Kong Polytechnic University}
\renewcommand{\reportshorttitle}{SPIRE: Medical Reasoning Segmentation}

\hypersetup{pdftitle={SPIRE: Spatially-grounded Progressive Injection with Reciprocal Exchange for Medical Reasoning Segmentation},pdfauthor={Xinting Zhang, Jiayuan Xie, Yangyang Xu, Jun Yu},pdfsubject={Technical report}}

%% file: sec/0_abstract.tex
\par\noindent{\headingfont Abstract}\par\vspace{4pt}
{\small Medical reasoning segmentation aims to generate precise target masks and spatially consistent positional explanations from natural-language queries. However, existing approaches often lack progressively refined spatial guidance for accurate target localization and delineation, while effective guidance injection remains challenging due to the insufficient correspondence between spatial maps and their associated semantic conditions. Moreover, limited or unidirectional vision-language interaction prevents intermediate segmentation evidence from informing shared representations for mask and text generation. To address these limitations, we propose SPIRE, a unified framework that couples a multimodal large language model with diffusion-based mask generation through three complementary modules. Multi-Granularity Spatial Reasoning supervises successive, interdependent latent states, yielding paired spatial probability maps and semantic conditions at complementary granularities. Mask-Guided Attention Injection then modulates each condition's diffusion attention with its paired map, preserving semantic--spatial correspondence during mask generation. Furthermore, Reciprocal Vision--Language Exchange returns intermediate segmentation features to the language model, whose updated representations guide mask completion and positional explanation, promoting spatial consistency between them. Experiments across six imaging modalities demonstrate state-of-the-art segmentation quality and mask--text spatial consistency, while ablations support the effectiveness of all three modules.\par}

%% file: sec/1_intro.tex
\section{Introduction}
\label{sec:intro}

\begin{wrapfigure}{r}{0.49\linewidth}
    \vspace{-6pt}
    \centering
    \includegraphics[
    width=\linewidth,
    trim={10mm 6mm 10mm 6mm},
    clip
    ]{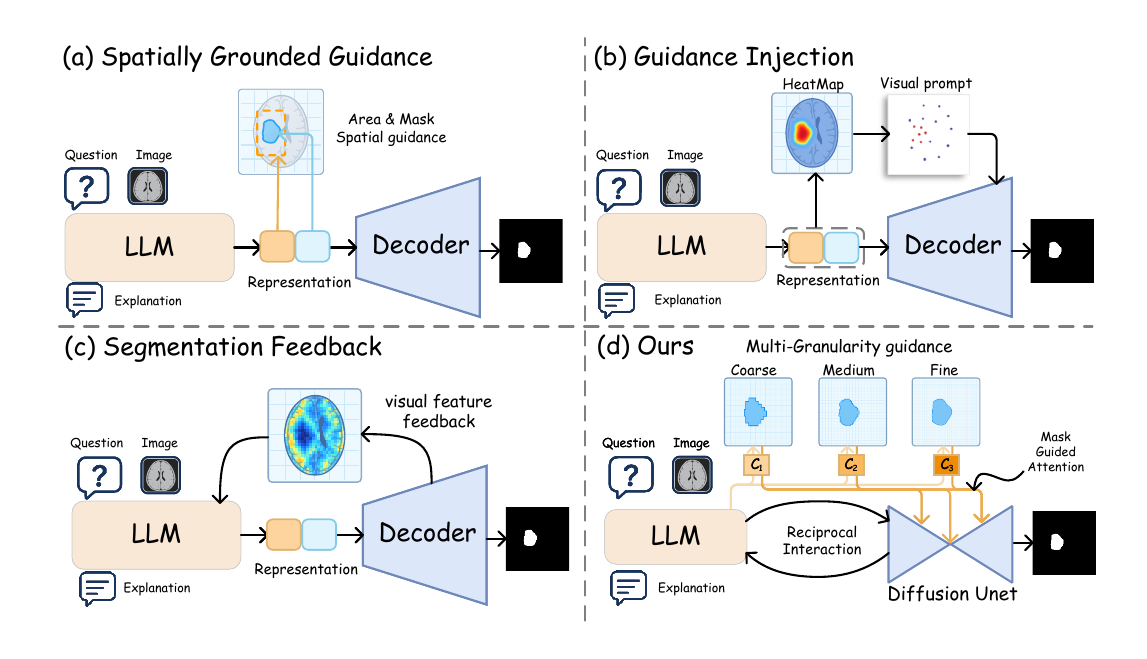}
    
    \captionsetup{font=footnotesize,skip=4pt}
    \caption{
Prior works (a--c) design for spatial grounding, guidance injection, and segmentation feedback, respectively.
(d) SPIRE integrates multi-granularity guidance, mask-guided attention, and reciprocal interaction.
    }
\label{fig:teaser}

\end{wrapfigure}

Medical image segmentation delineates anatomical structures and pathological regions, providing spatial evidence for medical image interpretation. Beyond delineation, clinicians also use medical knowledge and spatial context to identify targets and describe their locations. This motivates medical reasoning segmentation, which combines semantic understanding and spatial reasoning to generate target masks and positional explanations from natural language queries.

Several studies have sought to strengthen the connection between language-based target interpretation and spatial prediction. LISA~\cite{lisa} introduces a segmentation-token interface, and PixelLM~\cite{pixellm} enriches it with multi-scale representations and mask-guided feature refinement. In medical imaging, PRS-Med~\cite{prsmed} jointly generates masks and positional explanations. Beyond this language-to-mask interface, spatial supervision and positional priors make the grounding of language representations more explicit (Fig.~\ref{fig:teaser}a)~\cite{coprs,crseg}. Spatial guidance is further incorporated into mask decoding through feature interaction and visual prompts (Fig.~\ref{fig:teaser}b)~\cite{coprs,pixellm,crseg}, while segmentation-informed feedback supports language reasoning and spatial consistency through alignment supervision or evidence from predicted regions (Fig.~\ref{fig:teaser}c)~\cite{cgreasoner,segllm,lira}. These advances strengthen spatial grounding and visual-language interaction, but leave gaps in how language reasoning and mask generation are connected.

These limitations are particularly consequential in medical reasoning segmentation, where specialized medical concepts must be grounded in images with low-contrast boundaries and heterogeneous appearances, and positional explanations must accurately reflect the segmented regions. Addressing them requires guidance that supports detailed spatial prediction and incorporates evidence from the ongoing segmentation process. We therefore identify three requirements: \emph{(i) Spatially grounded guidance.} Multimodal Large Language Models (MLLMs) should provide explicit spatial guidance at complementary granularities, supporting both localization and detailed delineation. \emph{(ii) Effective guidance injection.} The decoder should use this guidance to spatially direct the influence of its associated semantic conditions. \emph{(iii) Bidirectional interaction.} Intermediate segmentation evidence should update language representations that guide subsequent mask prediction and positional explanation.

To address these requirements, we introduce \textbf{S}patially-grounded \textbf{P}rogressive \textbf{I}njection with \textbf{R}eciprocal \textbf{E}xchange (\textbf{SPIRE}), a framework for medical reasoning segmentation. Through \emph{Multi-Granularity Spatial Reasoning}, SPIRE supervises successive, interdependent latent states at complementary granularities to capture the target's broad distribution and detailed extent. Each state yields a spatial probability map paired with a semantic condition. To inject this guidance, \emph{Mask-Guided Attention Injection} uses each map to spatially bias the attention logits of its paired semantic condition within a diffusion U-Net, preserving semantic-spatial correspondence across granularities. Finally, \emph{Reciprocal Vision-Language Exchange} feeds intermediate U-Net features to the MLLM and returns updated language representations to guide mask completion within a single U-Net forward pass. The resulting language context also conditions positional explanations, promoting spatial consistency between the two outputs.
Experiments across six imaging modalities show that SPIRE's segmentation performance and positional answer accuracy each rank first in five of six modalities, alongside the highest mask--text spatial consistency.

Our contributions are threefold:
\begin{itemize}
    \item We introduce SPIRE, a medical reasoning segmentation framework that couples spatially grounded reasoning with mask generation to improve delineation and mask--text spatial consistency.

    \item We develop three coupled designs for multi-granularity spatial guidance, its injection through mask-guided attention, and reciprocal exchange within a single U-Net forward pass.

    \item Experiments on PosMed demonstrate state-of-the-art performance in segmentation quality and mask--text spatial consistency.
\end{itemize}

%% file: sec/2_related_work.tex
\section{Related Work}
\label{sec:related work}

\subsection{Medical Image Segmentation}

Medical image segmentation traditionally relies on task-specific CNNs~\cite{unet,nnunet} or Transformers~\cite{swinunetr}.
SAM-based medical models~\cite{medsam,sammed3d} extend this paradigm through pretraining and visual prompts.
Natural-language methods further link descriptions to image regions.
SAT~\cite{sat} uses medical terminology to specify anatomical targets, while VoxTell~\cite{voxtell} supports free-form descriptions for large-vocabulary segmentation.
BiomedParse~\cite{biomedparse} couples segmentation, detection, and recognition around textual object descriptions without user-supplied bounding boxes.
However, these methods specify targets without explicitly addressing positional explanations or explanation--mask agreement.
This motivates medical reasoning segmentation.

\subsection{Language-Guided Reasoning Segmentation}

Reasoning segmentation addresses queries requiring semantic and contextual inference beyond text-guided segmentation.
LISA~\cite{lisa} connects language reasoning with mask prediction through a segmentation token, while PixelLM~\cite{pixellm} combines segmentation tokens with multiscale visual features for pixel-level reasoning.
In medical images, low-contrast boundaries and heterogeneous appearances make target delineation challenging.
PRS-Med~\cite{prsmed} jointly generates masks and positional explanations, while CG-Reasoner~\cite{cgreasoner} uses centroid supervision to strengthen spatial alignment.
Still, centroid-based priors indicate target location without fully delimiting its extent.
We therefore supervise successive reasoning states at complementary granularities to specify both target location and extent.

\subsection{MLLM--Decoder Interaction}

MLLM--decoder interaction remains largely one-directional: language conditions mask prediction, while segmentation evidence seldom returns to the MLLM.
Recent methods introduce feedback through input augmentation, subsequent reasoning, or iterative refinement.
OMG-LLaVA~\cite{omgllava} uses object-level segmentation representations to inform visual understanding.
SegLLM~\cite{segllm} and MediRound~\cite{mediround} reuse segmented regions for subsequent reasoning, while LIRA~\cite{lira} re-encodes predicted regions for local description.
IBISAgent~\cite{ibisagent} and MedSAM-Agent~\cite{medsamagent} iteratively inspect masks and issue spatial prompts for refinement.
However, such feedback relies on existing masks and cannot affect their ongoing prediction without additional refinement rounds.
In contrast, SPIRE's \emph{Reciprocal Vision--Language Exchange} returns intermediate features to the MLLM within one U-Net forward pass, allowing updated representations to condition both mask completion and positional explanation.
\FloatBarrier

%% file: sec/3_method.tex
\section{Method}
\label{sec:method}

\begin{figure}[!t]
    \centering
    \includegraphics[
        width=\textwidth,
        trim={7mm 7mm 7mm 10mm},
        clip
    ]{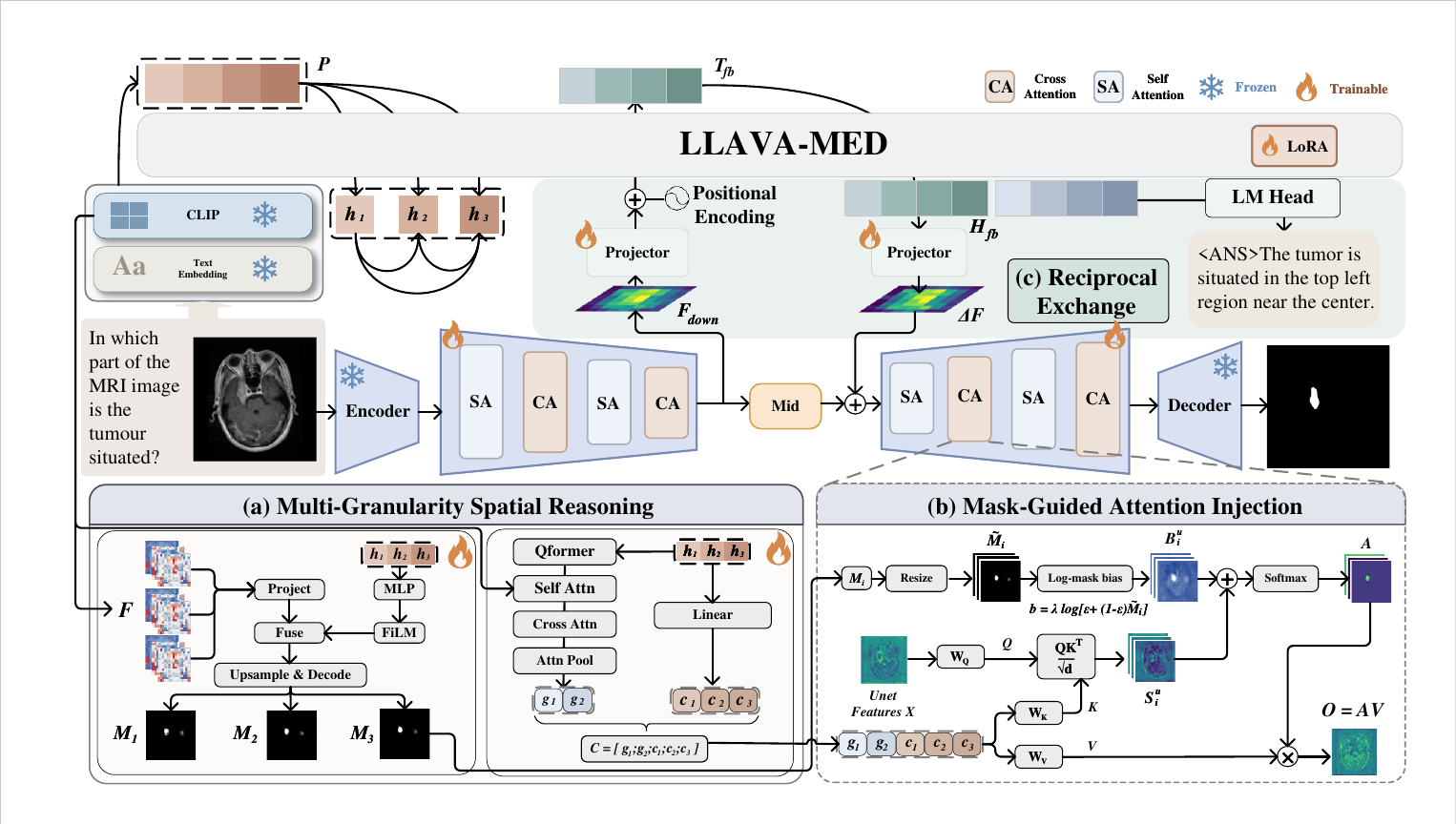}
    \caption[Overview of SPIRE.]{
    Overview of SPIRE.
    SPIRE integrates three modules for spatially grounded guidance, guidance injection, and reciprocal interaction.
    Given a medical image and natural-language query, \textbf{Multi-Granularity Spatial Reasoning} progressively constructs three interdependent latent states $h_i$, deriving spatial probability maps $M_i$ paired with semantic conditions $c_i$ at complementary granularities and global context tokens $g_j$.
    These representations enter the diffusion U-Net through \textbf{Mask-Guided Attention Injection}.
    Each $\widetilde{M}_i$ resized from $M_i$ supplies a spatial bias $B_i^{\mathrm{u}}$ for the cross-attention logit map $S_i^{\mathrm{u}}$ of its paired condition $c_i$, directing attention $A$ toward likely target regions while preserving unrestricted global context.
    To promote spatial consistency, \textbf{Reciprocal Vision--Language Exchange} projects intermediate features $F_{\mathrm{down}}$ into feedback embeddings $T_{\mathrm{fb}}$ appended to the preceding MLLM context.
    This context supports generating language representations and a residual $\Delta F$ that modulates the U-Net mid-block output, providing shared conditioning for mask completion and positional explanation.
    SA and CA denote self-attention and cross-attention, respectively.
    }
    \label{fig:framework}
\end{figure}

\paragraph{Problem Formulation.}
Given a medical image $I$ and query $q$, medical reasoning segmentation predicts a target mask $\widehat{M}$ and its positional explanation $a$.
Since positional explanations are evaluated against predicted masks, their spatial consistency is an essential aspect of medical reasoning segmentation.

\paragraph{Overview.}

As shown in Fig.~\ref{fig:framework}, SPIRE jointly generates both outputs within a single U-Net forward pass.
\emph{Multi-Granularity Spatial Reasoning} derives spatial maps $M_i$ paired with semantic conditions $c_i$ from three MLLM latent states.
\emph{Mask-Guided Attention Injection} biases each condition's cross-attention logits with its paired map.
During decoding, \emph{Reciprocal Vision--Language Exchange} returns intermediate features to the MLLM, whose updated states modulate the U-Net mid-block and condition the explanation.
The U-Net then predicts the mask latent $\widehat{z}_M$ in one step ($t_0=1$) from image latent $z_I$.

\subsection{Multi-Granularity Spatial Reasoning}
\label{sec:latent_reasoning}

Existing MLLM--decoder interfaces use dedicated token embeddings~\cite{lisa,pixellm}, leaving segmentation-relevant information to be extracted implicitly during decoding.
Final-mask supervision alone leaves the spatial roles of intermediate representations unspecified.
We therefore supervise three interdependent latent states at complementary spatial granularities, assigning each an explicit spatial role.

Let $\mathcal{L}_{\theta}$ denote the MLLM and $P\in\mathbb{R}^{L\times d}$ the prefix embeddings containing the image, query, and assistant prefix.
Latent reasoning proceeds through continuous state updates:
\begin{equation}
\begin{aligned}
h_i &=
\operatorname{LastHidden}
\left(\mathcal{L}_{\theta}(P_{i-1})\right),\\
P_i &= P_{i-1}\oplus h_i,
\qquad i\in\{1,2,3\},
\end{aligned}
\label{eq:latent_reasoning}
\end{equation}
where $\oplus$ concatenates sequences and $\operatorname{LastHidden}$ extracts the final-layer hidden state at the last position.
For $i=1$, the input is $P$.
Appending each state directly as an input embedding lets subsequent steps refine reasoning over the accumulated latent context.

After obtaining these states, we construct supervision targets at different granularities from the ground-truth mask $Y$:
\begin{equation}
\begin{aligned}
& Y_i = \operatorname{Up}^{\mathrm{nearest}}_{512}
\left(\operatorname{Resize}^{\mathrm{area}}_{s_i}(Y)\right),\\
& (s_1,s_2,s_3) = (32,128,512).
\end{aligned}
\label{eq:granularity_targets}
\end{equation}
Area resizing provides soft foreground-coverage targets at the first two granularities, while $Y_3=Y$ retains the original mask.
All targets have $512\times512$ resolution, with supervision progressing from the broad target distribution to its detailed spatial extent.

We then fuse multi-depth CLIP features~\cite{clip} into a shared map $F$ for spatial prediction.

Each state $h_i$ modulates $F$ through a FiLM-style channel-wise affine transformation~\cite{film}, followed by a shared spatial prediction head:
\begin{equation}
\begin{aligned}
F_i &= F\odot\left(1+\tanh\gamma(h_i)\right)+\beta(h_i),\\
M_i &= \sigma\left(\mathcal{D}_{\eta}(F_i)\right),
\end{aligned}
\label{eq:spatial_prediction}
\end{equation}
where $\gamma$ and $\beta$ are learned projections, $\mathcal{D}_{\eta}$ is the shared prediction head, and $\sigma$ denotes sigmoid.
Supervising each $M_i$ with its corresponding $Y_i$ gives the associated state an explicit spatial objective.

The modulation projections and prediction head are shared across steps.

In parallel, a shared linear map yields each state's semantic condition:
\begin{equation}
c_i = W_h h_i,
\label{eq:semantic_condition}
\end{equation}
thus pairing each condition $c_i$ with its corresponding map $M_i$.

Because regional conditions underrepresent context beyond their predicted regions, we introduce two complementary global tokens:
\begin{equation}
G=[g_1;g_2]
=\operatorname{Pool}_{\mathrm{attn}}
\left(\mathcal{B}_{\psi}
\left(\mathcal{Q}_{\phi}(H),F_v\right)\right),
\end{equation}

where $H=[h_1;h_2;h_3]$, $\mathcal{Q}_{\phi}$ denotes the Q-Former~\cite{blip2}, and $\mathcal{B}_{\psi}$ fuses its outputs with CLIP features $F_v$.

The pairs $(c_i,M_i)$ provide spatially grounded semantic conditions, while $G$ supplies global context for mask generation.

\subsection{Mask-Guided Attention Injection}
\label{sec:guided_generation}

To guide mask generation, we build on masked attention~\cite{mask2former} and layout-guided attention modulation~\cite{densediffusion}, using predicted maps as cross-attention biases for their corresponding semantic conditions.
Regional conditions $c_i$ and global tokens $g_i$ form the U-Net cross-attention context, with
\begin{equation}
Q=XW_Q,\qquad K=CW_K,\qquad V=CW_V,
\label{eq:cross_attention_qkv}
\end{equation}
where $X$ denotes U-Net features and $C=[g_1;g_2;c_1;c_2;c_3]$ combines both token groups.
Each key's affinity with $Q$ yields an attention logit map:

\begin{equation}
S_i^{u}=\frac{Q(K_i^{u})^\top}{\sqrt{d}},
\qquad u\in\{\mathrm{g},\mathrm{c}\},
\label{eq:attention_logits}
\end{equation}

where $\mathrm{g}$ and $\mathrm{c}$ denote global and regional conditions, respectively.

We then inject each map $M_i$ into its paired condition $c_i$ through an additive logit bias, leaving global logits unchanged:
\begin{equation}
{S_i^{u}}'=S_i^{u}+B_i^{u},
\label{eq:logit_modulation}
\end{equation}
with
\begin{equation}
B_i^{u}=
\begin{cases}
\mathbf{0}, & u=\mathrm{g},\\
\lambda\log\left[\epsilon+(1-\epsilon)\widetilde{M}_i\right],
& u=\mathrm{c}.
\end{cases}
\label{eq:mask_bias}
\end{equation}
Here, $\widetilde{M}_i$ is the area-resized map flattened to match $S_i^{\mathrm{r}}$.
The logarithm is element-wise, with $\lambda$ controlling modulation strength and $\epsilon>0$ ensuring numerical stability.
This suppresses attention to background regions while leaving global tokens unrestricted.

Finally, the modulated attention output is computed as:
\begin{equation}
A=\operatorname{Softmax}(S'),
\qquad O=AV.
\label{eq:modulated_attention}
\end{equation}
where
\begin{equation}
S'=[
{S_1^{\mathrm{g}}}',{S_2^{\mathrm{g}}}',
{S_1^{\mathrm{r}}}',{S_2^{\mathrm{r}}}',{S_3^{\mathrm{r}}}'
].
\label{eq:modulated_attention_S}
\end{equation}
The same bias rule is applied at every cross-attention layer.

\subsection{Reciprocal Vision--Language Exchange}
\label{sec:answer_feedback}

The preceding modules ground mask generation spatially, but the MLLM lacks segmentation evidence for explanation generation.
We therefore feed intermediate segmentation evidence back to the MLLM within the same forward pass to update the shared context for both outputs.

We project features $F_{\mathrm{down}}$ from the last U-Net downsampling block into 64 feedback embeddings and append them to $P_3$:
\begin{equation}
\begin{aligned}
T_{\mathrm{fb}}
&=\mathcal{A}_{\mathrm{in}}
\left(\operatorname{Flatten}(F_{\mathrm{down}})\right)
+E_{\mathrm{2D}},\\
P_{\mathrm{fb}}
&=P_3\oplus T_{\mathrm{fb}},
\end{aligned}
\label{eq:feedback_projection}
\end{equation}

where $\mathcal{A}_{\mathrm{in}}$ maps features to the MLLM embedding space and $E_{\mathrm{2D}}$ encodes their coordinates.
This context $P_{\mathrm{fb}}$ conditions both output paths.

For mask generation, we project final-layer hidden states at the 64 feedback positions back into the U-Net feature space:
\begin{equation}
\begin{aligned}
H_{\mathrm{fb}}
&=\operatorname{Select}_{\mathrm{fb}}
\left(\mathcal{L}_{\theta}(P_{\mathrm{fb}})\right),\\
\Delta F
&=\operatorname{Unflatten}
\left(\mathcal{A}_{\mathrm{out}}(H_{\mathrm{fb}})\right).
\end{aligned}
\label{eq:feedback_return}
\end{equation}

We then inject the projected features into the U-Net mid-block:
\begin{equation}
\widetilde{F}_{\mathrm{mid}}
=F_{\mathrm{mid}}+\Delta F.
\label{eq:bidirectional_modulation}
\end{equation}

The updated features enter the first upsampling block to guide mask completion. Following DiffewS~\cite{diffews}, the U-Net predicts the final mask latent in a single forward pass:
\begin{equation}
\widehat{z}_M
=\mathcal{U}_{\omega}
\left(z_I,t_0;C,\{M_i\}_{i=1}^{3},
\widetilde{F}_{\mathrm{mid}}\right),
\qquad t_0=1,
\label{eq:mask_latent_prediction}
\end{equation}
where the frozen VAE encodes the image into $z_I$ and decodes $\widehat{z}_M$ into $\widehat{M}$.

For answer generation, the MLLM generates the explanation autoregressively from the shared context $P_{\mathrm{fb}}$:
\begin{equation}
p_{\theta}(a\mid I,q)
=\prod_{t=1}^{T_a}
p_{\theta}\left(a_t\mid P_{\mathrm{fb}},a_{<t}\right).
\label{eq:answer_generation}
\end{equation}

Thus, both mask completion and positional explanation are conditioned on $P_{\mathrm{fb}}$, promoting spatial consistency.

\subsection{Training Objectives}
\label{sec:objectives}

We jointly optimize spatial reasoning, positional explanation, and segmentation through:
\begin{equation}
\mathcal{L}
=\lambda_{\mathrm{spatial}}\mathcal{L}_{\mathrm{spatial}}
+\lambda_{\mathrm{ans}}\mathcal{L}_{\mathrm{ans}}
+\lambda_{\mathrm{latent}}\mathcal{L}_{\mathrm{latent}},
\label{eq:total_loss}
\end{equation}

where $\lambda$ balances the three objectives.

The spatial loss $\mathcal{L}_{\mathrm{spatial}}$ supervises each $M_i$ using its corresponding target $Y_i$:
\begin{equation}
\mathcal{L}_{\mathrm{spatial}}
=\frac{1}{3}\sum_{i=1}^{3}
\left[
\mathcal{L}_{\mathrm{BCE}}(M_i,Y_i)
+\mathcal{L}_{\mathrm{Dice}}(M_i,Y_i)
\right].
\label{eq:spatial_loss}
\end{equation}

The answer loss trains the MLLM to generate positional explanations from shared context $P_{\mathrm{fb}}$:
\begin{equation}
\mathcal{L}_{\mathrm{ans}}
=-\frac{1}{T_a}\sum_{t=1}^{T_a}
\log p_{\theta}
\left(a_t^*\mid P_{\mathrm{fb}},a_{<t}^*\right),
\label{eq:answer_loss}
\end{equation}

where $a^*$ denotes the ground-truth answer and $T_a$ its length.

Finally, the latent loss supervises mask generation in latent space:
\begin{equation}
\mathcal{L}_{\mathrm{latent}}
=\frac{1}{N_z}
\left\|\widehat{z}_M-z_Y\right\|_2^2,
\label{eq:latent_loss}
\end{equation}
where $z_Y$ is the ground-truth mask latent containing $N_z$ elements.

We freeze the visual encoder, language projection, and VAE, while adapting the MLLM with LoRA and training the diffusion U-Net and new modules.

%% file: sec/4_experiment.tex
\section{Experiments}
\label{sec:experiment}

\input{tables/main_results.tex}

\input{tables/further_analysis_seg_group}

\input{tables/prscore_result.tex}

\input{tables/acc_result.tex}

\paragraph{Dataset.}

Following CG-Reasoner and PRS-Med~\cite{cgreasoner,prsmed}, we evaluate SPIRE on PosMed, which covers six imaging modalities.
It contains 34,083 training/validation and 4,647 test samples.

\paragraph{Evaluation Metric.}
We evaluate segmentation quality, positional-answer correctness, and mask--text consistency.
Segmentation quality is measured by mean Dice (mDice) and mean IoU (mIoU).
We measure positional-answer accuracy (ACC) by comparing generated and reference descriptions using Qwen3.8-Flash~\cite{qwen38}, with an evaluation protocol similar to PRS-Med~\cite{prsmed}. Additional ACC results using different LLM judges are provided in the Appendix (Sec.~\ref{sec:llm_judege}).
Mask--text consistency is measured by PRScore~\cite{cgreasoner}, which evaluates semantic agreement with reference explanations and spatial agreement using Text2Centroid-derived coordinates and predicted mask centroids.
All methods use our reimplemented Text2Centroid module, as the original checkpoint is unavailable.

\paragraph{Implementation Details.}

SPIRE uses LLaVA-Med v1.5~\cite{llavamed} and Stable Diffusion 2.1-base~\cite{ldm}, with CLIP and diffusion inputs resized to $336\times336$ and $512\times512$, respectively.
We freeze CLIP, its language projection, and the VAE, fine-tune the diffusion U-Net and new modules, and adapt the MLLM through LoRA.
We use AdamW with learning rates of $10^{-5}$ for the U-Net and LoRA and $10^{-4}$ for new modules, with an effective batch size of 16.
Loss weights are $(\lambda_{\mathrm{spatial}},\lambda_{\mathrm{ans}},\lambda_{\mathrm{latent}})=(1,0.5,1)$.
We train for 20 epochs on two NVIDIA H100 GPUs.

\paragraph{Competing Methods.}

We compare three groups of baselines according to their outputs.
Mask-only baselines include GroundingDINO + SAM-Med2D~\cite{groundingdino,sammed2d} and BiomedParse~\cite{biomedparse}, evaluated using mDice and mIoU.
Text-only baselines include LLaVA-Med~\cite{llavamed}, HuatuoGPT-Vision~\cite{huatuogptvision}, Med-MoE~\cite{medmoe}, and MedVLM-R1~\cite{medvlmr1}, evaluated using ACC.
Joint mask--text baselines include LISA-7B/13B~\cite{lisa}, PixelLM~\cite{pixellm}, PRS-Med~\cite{prsmed}, and CG-Reasoner~\cite{cgreasoner}.
These methods are evaluated using all four metrics.
For PRS-Med~\cite{prsmed}, we use the officially released checkpoint throughout our experiments; all other baselines are reimplemented and trained for the same number of optimization steps.

\subsection{Segmentation Performance}

\paragraph{Quantitative comparison.}

We evaluate all 4,647 test samples across six modalities.
As shown in Table~\ref{tab:main_results}, SPIRE achieves the highest mDice and mIoU in five of six modalities, demonstrating its effectiveness across diverse imaging domains.
To further examine the source of SPIRE's segmentation gains, we decompose its mDice improvements over each baseline across low-, middle-, and high-quality prediction groups.
As shown in Table~\ref{tab:dice_gain_decomposition}, low- and middle-quality groups account for most gains despite representing a smaller combined sample proportion than the high-quality group.
This indicates that SPIRE is particularly effective on challenging cases, while also improving samples already well segmented by both methods.
Nevertheless, BiomedParse outperforms SPIRE on polyp endoscopy. Its reported training data include approximately 2,800 annotated polyp examples, compared with 1,305 in PosMed, suggesting that its greater exposure to polyp-specific supervision may partly explain this advantage.

\paragraph{Qualitative comparison.}
\input{figures/qualitative_figure_zoom_v3.tex}

Fig.~\ref{fig:qualitative} shows examples across six modalities, where SPIRE achieves the highest Dice in all displayed cases.
Specifically, in brain MRI, SPIRE better localizes the target, whereas several baselines produce misplaced or incomplete masks.
Similarly, SPIRE captures both annotated polyps, while some baselines miss one or both targets.
In contrast, for lung X-ray and skin images, where baselines already achieve good segmentation, SPIRE further improves boundary alignment with less over- and under-segmentation.
These examples further illustrate the quantitative findings: SPIRE achieves larger gains on poorly segmented cases while further refining predictions that are already accurate.

\subsection{Positional Answer Accuracy}

To assess positional reasoning, we measure agreement between generated answers and reference position descriptions.
As shown in Table~\ref{tab:acc_results}, SPIRE achieves the highest ACC in five modalities.
The largest gains occur on brain MRI and lung CT, exceeding the strongest baselines by 9.1 and 7.2 percentage points, respectively.
We attribute these gains partly to Reciprocal Vision--Language Exchange, which feeds segmentation evidence back into answer generation, a pathway absent from language-conditioned baselines such as LISA and PixelLM.
Nevertheless, LISA-7B achieves higher ACC than SPIRE on breast ultrasound (0.655 vs.\ 0.566), indicating that the gains remain modality-dependent.

Figure~\ref{fig:qualitative} further presents paired segmentation and positional-answer examples.
In lung CT, PixelLM produces an accurate mask but an incorrect positional answer, whereas SPIRE correctly predicts both.
This contrast highlights that accurate mask prediction and positional reasoning should be jointly aligned to ensure spatial consistency between visual and textual outputs.

\subsection{Mask--Text Spatial Consistency}

\input{tables/further_analysis_prscore}

Beyond evaluating masks and positional answers separately, we further assess their spatial consistency using PRScore.
As shown in Table~\ref{tab:prscore_results}, SPIRE achieves the highest PRScore across all six modalities (tied on lung X-ray), with the largest gains on brain MRI (0.903 vs.\ 0.881), followed by polyp endoscopy (0.886 vs.\ 0.875).

To further characterize these gains, we examine the three PRScore components: semantic agreement with reference explanations, spatial agreement with reference positions, and visual agreement with predicted mask centroids.
Table~\ref{tab:prscore_components} shows that SPIRE achieves the highest scores across all three components.
Compared with PixelLM, SPIRE achieves similar semantic agreement (0.973 vs.\ 0.972), but higher spatial and visual agreement (0.942 vs.\ 0.930 and 0.856 vs.\ 0.848).
This indicates stronger spatial alignment between generated explanations, reference positions, and predicted masks.
We attribute these gains in part to Reciprocal Vision--Language Exchange, which feeds intermediate segmentation evidence back into the MLLM, providing shared spatial context for positional explanation and mask generation, unlike PixelLM's one-way conditioning.

Figure~\ref{fig:qualitative} further illustrates mask--text spatial correspondence through paired predictions.
In breast ultrasound, PixelLM describes the lesion as upper-right despite predicting an upper-left mask, whereas SPIRE's description matches its predicted location.
A complementary location-level analysis in
Section~\ref{sec:supp_location_consistency} of the supplementary
material further examines mask--text spatial correspondence
and joint positional correctness.
SPIRE yields more spatially consistent and positionally correct pairs, with fewer jointly incorrect and inconsistent cases.

\subsection{Ablation Studies}

\label{sec:ablations}

To evaluate the contribution of each core component to medical reasoning segmentation performance, we conduct comprehensive ablation studies on the PosMed dataset, following the same data split and evaluation protocol as the main experiments.

\input{tables/ablation.tex}

\paragraph{Multi-Granularity Spatial Reasoning.}

To examine multi-granularity supervision, we compare SPIRE with a \textit{Uni-Granularity} variant that uses the same ground-truth mask for all three spatial maps, i.e., $Y_1=Y_2=Y_3=Y$.

As shown in Table~\ref{tab:ablation}, SPIRE improves mDice from 0.921 to 0.924, mIoU from 0.880 to 0.884, PRScore from 0.913 to 0.924, and ACC from 0.588 to 0.704. These gains suggest that pairing each semantic condition $c_i$ with its spatial map $M_i$ at complementary granularities provides effective guidance for segmentation and positional reasoning, improving mask--text consistency.

\paragraph{Mask-Guided Attention Injection.}

To disentangle the effects of spatial-map injection, attention modulation, and map--condition pairing, we design three variants of our mechanism.
\textit{W/O Mask Bias} removes the spatial attention biases, while \textit{Direct Feature Fusion} replaces them with projected spatial maps added to U-Net features.
\textit{Shared Bias} applies the average of the three log-mask biases to all regional conditions, removing their individual map--condition correspondence.
We further compare our injection strategy with T2I-Adapter and ControlNet, using the same predicted maps as conditioning inputs.
As shown in Table~\ref{tab:ablation}, all variants underperform SPIRE across the four metrics. \textit{Direct Feature Fusion} performs similarly to \textit{W/O Mask Bias}, indicating that spatial features alone are insufficient without attention modulation. \textit{Shared Bias} further reduces PRScore and ACC, highlighting the importance of preserving map--condition correspondence. T2I-Adapter and ControlNet also yield lower performance, supporting the effectiveness of our paired attention injection design.

\paragraph{Reciprocal Vision--Language Exchange.}
To evaluate reciprocal interaction, we compare \textit{W/O Feedback}, \textit{U-Net $\rightarrow$ MLLM only}, and full SPIRE.
To examine whether its benefits stem from spatially aligned feedback rather than merely introducing intermediate visual features, we further introduce \textit{Shuffled Feedback}, which randomly permutes feedback features while keeping the original 2D positional embeddings fixed.
As shown in Table~\ref{tab:ablation}, all four metrics improve progressively from \textit{W/O Feedback}, through \textit{U-Net $\rightarrow$ MLLM only}, to full SPIRE, demonstrating the benefits of one-way and reciprocal interactions for segmentation, positional reasoning, and mask--text consistency.
Notably, \textit{Shuffled Feedback} maintains comparable segmentation performance but reduces ACC from 0.704 to 0.595 and PRScore from 0.924 to 0.913.
These results demonstrate that reciprocal exchange improves segmentation, positional reasoning, and mask--text consistency, while the shuffled-feedback ablation indicates that its gains in positional reasoning and consistency stem largely from spatial correspondence in the feedback features.

%% file: tables/main_results.tex
\begin{table}[t]
\centering

\caption{Segmentation performance on PosMed across six imaging modalities.
We report mDice and mIoU on a 0–1 scale; higher values indicate better performance.}

\label{tab:main_results}

\small
\setlength{\tabcolsep}{4pt}
\renewcommand{\arraystretch}{1.1}

\adjustbox{max width=\linewidth}{
\begin{tabular}{@{}l*{12}{c}@{}}
\toprule

\multicolumn{1}{c}{\multirow{2}{*}[-0.5ex]{\textbf{Method}}}
& \multicolumn{2}{c}{Breast Ultrasound}
& \multicolumn{2}{c}{Brain MRI}
& \multicolumn{2}{c}{Lung CT}
& \multicolumn{2}{c}{Lung X-ray}
& \multicolumn{2}{c}{Polyp Endoscopy}
& \multicolumn{2}{c}{Skin Image} \\

\cmidrule(lr){2-3}
\cmidrule(lr){4-5}
\cmidrule(lr){6-7}
\cmidrule(lr){8-9}
\cmidrule(lr){10-11}
\cmidrule(lr){12-13}

& \textbf{mDice} $\uparrow$ & \textbf{mIoU} $\uparrow$
& \textbf{mDice} $\uparrow$ & \textbf{mIoU} $\uparrow$
& \textbf{mDice} $\uparrow$ & \textbf{mIoU} $\uparrow$
& \textbf{mDice} $\uparrow$ & \textbf{mIoU} $\uparrow$
& \textbf{mDice} $\uparrow$ & \textbf{mIoU} $\uparrow$
& \textbf{mDice} $\uparrow$ & \textbf{mIoU} $\uparrow$ \\

\midrule

GroundingDINO~\cite{groundingdino} + SAM-Med2D~\cite{sammed2d}
& 0.826 & \underline{0.758}
& 0.743 & 0.667
& 0.968 & 0.943
& 0.968 & 0.938
& 0.673 & 0.611
& 0.898 & 0.839 \\

BiomedParse~\cite{biomedparse}

& 0.783 & 0.698
& 0.718 & 0.612
& 0.968 & 0.942
& 0.972 & 0.949
& \textbf{0.824} & \textbf{0.774}
& 0.893 & 0.822 \\

LISA-7B~\cite{lisa}
& \underline{0.831} & 0.751
& 0.745 & 0.653
& 0.971 & \underline{0.948}
& 0.964 & 0.931
& 0.717 & 0.644
& 0.898 & 0.828 \\

LISA-13B~\cite{lisa}
& 0.832 & 0.748
& 0.748 & 0.657
& \underline{0.971} & 0.948
& 0.964 & 0.932
& 0.732 & 0.656
& 0.904 & 0.836 \\

PixelLM~\cite{pixellm}
& 0.803 & 0.715
& \underline{0.804} & \underline{0.700}
& 0.966 & 0.939
& 0.974 & 0.950
& 0.755 & 0.670
& \underline{0.918} & \underline{0.857} \\

PRS-Med~\cite{prsmed}
& 0.801 & 0.711
& 0.782 & 0.688
& 0.970 & 0.946
& \underline{0.974} & \underline{0.951}
& 0.658 & 0.574
& 0.894 & 0.823 \\

CG-Reasoner~\cite{cgreasoner}
& 0.748 & 0.630
& 0.683 & 0.563
& 0.962 & 0.930
& 0.967 & 0.937
& 0.596 & 0.494
& 0.841 & 0.748 \\

\midrule

\rowcolor{oursbg}
\textbf{SPIRE (Ours)}
& \textbf{0.840} & \textbf{0.762} & \textbf{0.849} & \textbf{0.766} & \textbf{0.975} & \textbf{0.955} & \textbf{0.984} & \textbf{0.968} & \underline{0.802} & \underline{0.737} & \textbf{0.926} & \textbf{0.871} \\
\bottomrule
\end{tabular}
}

\end{table}

%% file: tables/further_analysis_seg_group.tex
\begin{table}[t]
\centering

\caption{Sample proportions and contributions of prediction-quality
groups to SPIRE's overall mDice gains over each baseline.
Low includes pairs where at least one method has Dice $\leq 0.5$;
High requires Dice $>0.9$ for both methods;
Middle contains all remaining pairs.
Prop.\ denotes each group's proportion (\%) of test samples, and
Contrib.\ denotes its mean Dice gain (percentage points) weighted by this proportion.}

\label{tab:dice_gain_decomposition}

\small
\setlength{\tabcolsep}{3pt}
\renewcommand{\arraystretch}{1.1}

\adjustbox{max width=\linewidth}{
\begin{tabular}{@{}l*{7}{c}@{}}
\toprule

\multicolumn{1}{c}{
    \multirow{2}{*}[-0.9ex]{\textbf{Method}}
}
& \multicolumn{2}{c}{Low}
& \multicolumn{2}{c}{Middle}
& \multicolumn{2}{c}{High}
& \multirow{2}{*}[-0.9ex]{
    \shortstack{\textbf{Overall}\\\textbf{gain}}
} \\

\cmidrule(lr){2-3}
\cmidrule(lr){4-5}
\cmidrule(lr){6-7}

& \textbf{Prop.}
& \textbf{Contrib.}
& \textbf{Prop.}
& \textbf{Contrib.}
& \textbf{Prop.}
& \textbf{Contrib.}
& \\
\midrule

GD+SAM2D$^{\dagger}$~\cite{groundingdino,sammed2d}
& 7.88 & \textbf{+3.42}
& 16.4 & +0.414
& 75.8 & +0.645
& +4.48 \\

BiomedParse~\cite{biomedparse}
& 5.47 & +0.150
& 17.6 & \textbf{+0.653}
& 77.0 & +0.242
& +1.05 \\

LISA-7B~\cite{lisa}
& 6.69 & \textbf{+1.97}
& 18.9 & +1.01
& 74.4 & +0.608
& +3.58 \\

LISA-13B~\cite{lisa}
& 6.31 & \textbf{+1.69}
& 19.2 & +0.984
& 74.5 & +0.603
& +3.28 \\

PixelLM~\cite{pixellm}
& 4.80 & +0.432
& 20.9 & \textbf{+0.975}
& 74.4 & +0.695
& +2.10 \\

CG-Reasoner~\cite{cgreasoner}
& 17.3 & \textbf{+5.08}
& 22.1 & +1.90
& 60.6 & +0.483
& +7.46 \\

PRS-Med~\cite{prsmed}
& 7.06 & \textbf{+2.26}
& 20.2 & +1.31
& 72.8 & +0.518
& +4.08 \\

\bottomrule
\end{tabular}
}

\vspace{4pt}

\parbox{\columnwidth}{\small
$^{\dagger}$GD+SAM2D denotes GroundingDINO + SAM-Med2D.
}

\end{table}

%% file: tables/prscore_result.tex
\begin{table}[t]
\centering
\caption{Quantitative comparison of mask–text consistency across six modalities.}
\label{tab:prscore_results}

\small
\setlength{\tabcolsep}{3pt}
\renewcommand{\arraystretch}{1.1}

\adjustbox{max width=\linewidth}{
\begin{tabular}{@{}l*{6}{c}@{}}
\toprule
\multicolumn{1}{c}{\multirow{2}{*}{\textbf{Method}}}
& \shortstack{Breast\\Ultrasound}
& \shortstack{Brain\\MRI}
& \shortstack{Lung\\CT}
& \shortstack{Lung\\X-ray}
& \shortstack{Polyp\\Endoscopy}
& \shortstack{Skin\\Image} \\
\cmidrule(lr){2-2}
\cmidrule(lr){3-3}
\cmidrule(lr){4-4}
\cmidrule(lr){5-5}
\cmidrule(lr){6-6}
\cmidrule(lr){7-7}
& \textbf{PRScore} $\uparrow$
& \textbf{PRScore} $\uparrow$
& \textbf{PRScore} $\uparrow$
& \textbf{PRScore} $\uparrow$
& \textbf{PRScore} $\uparrow$
& \textbf{PRScore} $\uparrow$ \\
\midrule

LISA-13B~\cite{lisa}
& 0.892 & 0.854 & 0.920 & 0.935 & 0.851 & 0.759 \\

PixelLM~\cite{pixellm}
& \underline{0.903} & \underline{0.881} & \underline{0.935}
& \underline{0.957} & \underline{0.875} & \underline{0.879} \\

PRS-Med~\cite{prsmed}
& 0.772 & 0.727 & 0.820 & 0.767 & 0.758 & 0.734 \\

CG-Reasoner~\cite{cgreasoner}
& 0.693 & 0.735 & 0.876 & 0.897 & 0.714 & 0.723 \\
\midrule

\rowcolor{oursbg}
\textbf{SPIRE (Ours)}
& \textbf{0.909} & \textbf{0.903} & \textbf{0.939}
& \textbf{0.957} & \textbf{0.886} & \textbf{0.883} \\
\bottomrule
\end{tabular}
}

\end{table}

%% file: tables/acc_result.tex
\begin{table}[t]
\centering
\caption{Quantitative comparison of positional agreement between generated and reference answers across six modalities.}
\label{tab:acc_results}

\small
\setlength{\tabcolsep}{3pt}
\renewcommand{\arraystretch}{1.1}

\adjustbox{max width=\linewidth}{
\begin{tabular}{@{}l*{6}{c}@{}}
\toprule
\multicolumn{1}{c}{\multirow{2}{*}{\textbf{Method}}}
& \shortstack{Breast\\Ultrasound}
& \shortstack{Brain\\MRI}
& \shortstack{Lung\\CT}
& \shortstack{Lung\\X-ray}
& \shortstack{Polyp\\Endoscopy}
& \shortstack{Skin\\Image} \\
\cmidrule(lr){2-2}
\cmidrule(lr){3-3}
\cmidrule(lr){4-4}
\cmidrule(lr){5-5}
\cmidrule(lr){6-6}
\cmidrule(lr){7-7}
& \textbf{ACC} $\uparrow$
& \textbf{ACC} $\uparrow$
& \textbf{ACC} $\uparrow$
& \textbf{ACC} $\uparrow$
& \textbf{ACC} $\uparrow$
& \textbf{ACC} $\uparrow$ \\
\midrule

LLaVA-Med~\cite{llavamed}
& 0.336 & 0.308 & 0.378
& 0.997 & 0.417 & 0.937 \\

HuatuoGPT-Vision~\cite{huatuogptvision}
& 0.513 & 0.642 & \underline{0.433}
& 0.997 & 0.619 & 0.939 \\

Med-MoE~\cite{medmoe}
& 0.381 & 0.432 & 0.383
& 0.997 & 0.444 & \underline{0.955} \\

MedVLM-R1~\cite{medvlmr1}
& 0.531 & 0.452 & 0.411
& 0.997 & 0.598 & 0.950 \\

LISA-7B~\cite{lisa}
& \textbf{0.655} & 0.648 & 0.323
& \textbf{0.999} & \underline{0.623} & 0.950 \\

LISA-13B~\cite{lisa}
& \underline{0.628} & \underline{0.652} & 0.382
& \textbf{0.999} & \underline{0.623} & 0.942 \\

PixelLM~\cite{pixellm}
& 0.442 & 0.618 & 0.389
& 0.997 & 0.521 & 0.953 \\

PRS-Med~\cite{prsmed}
& 0.398 & 0.360 & 0.255
& \underline{0.998} & 0.420 & 0.929 \\

CG-Reasoner~\cite{cgreasoner}
& 0.491 & 0.202 & 0.322
& 0.923 & 0.184 & 0.895 \\
\midrule

\rowcolor{oursbg}
\textbf{SPIRE (Ours)}
& 0.566 & \textbf{0.743} & \textbf{0.505}
& \textbf{0.999} & \textbf{0.669} & \textbf{0.958} \\
\bottomrule
\end{tabular}
}

\end{table}

%% file: figures/qualitative_figure_zoom_v3.tex
\begin{figure}[p]
\centering
\begingroup
\setlength{\tabcolsep}{0pt}
\renewcommand{\arraystretch}{0}
\edef\QualGap{1.2pt}
\edef\QualWidth{\the\dimexpr(\linewidth-\QualGap*8)/9\relax}
\edef\QualPairWidth{\the\dimexpr\QualWidth+\QualWidth+\QualGap\relax}
\definecolor{QualPred}{HTML}{FFDD00}
\definecolor{QualGT}{HTML}{1684FF}
\definecolor{QualGood}{HTML}{147A3D}
\definecolor{QualBad}{HTML}{BF2838}
\newcommand{\QualPanel}[3]{%
\begin{minipage}[t]{\QualWidth}%
\setlength{\unitlength}{\QualWidth}%
\begin{picture}(1,1)%
\put(0,0){\includegraphics[width=\QualWidth,height=\QualWidth]{figures/representative6_zoom_v3/#1/#2.png}}%
\if\relax\detokenize{#3}\relax\else
\put(.02,.02){\makebox(0,0)[bl]{\setlength{\fboxsep}{.8pt}\colorbox{black}{\textcolor{white}{\sffamily\bfseries\fontsize{6}{6.5}\selectfont Dice #3}}}}%
\fi
\end{picture}%
\end{minipage}%
}
\newcommand{\QualHead}[1]{\begin{minipage}[c][17pt][c]{\QualWidth}\centering\fontsize{6}{7}\selectfont #1\end{minipage}}
\newcommand{\QualMeta}[3]{%
\begin{minipage}[t][27pt][t]{\QualWidth}%
\centering\fontsize{6.2}{7}\selectfont\setlength{\parskip}{0pt}%
\strut\ifnum\pdfstrcmp{#1}{NaN}=0\textcolor{gray}{PR: NaN}\else\textbf{PR: #1}\fi\par
\textcolor{#2}{#3}\par
\end{minipage}%
}
\newcommand{\QualRef}[1]{\begin{minipage}[t][27pt][t]{\QualPairWidth}\raggedright\fontsize{6.5}{7.5}\selectfont\setlength{\parskip}{0pt}\strut\textbf{Ref:} #1\end{minipage}}
\newcommand{\QualCase}[2]{\colorbox{black!5}{\parbox{\dimexpr\linewidth-2\fboxsep\relax}{\fontsize{7}{8}\selectfont\strut\textbf{#1.}\enspace\textbf{Ques:} #2\strut}}}
\begin{tabular}{@{}c@{\hspace{\QualGap}}c@{\hspace{\QualGap}}c@{\hspace{\QualGap}}c@{\hspace{\QualGap}}c@{\hspace{\QualGap}}c@{\hspace{\QualGap}}c@{\hspace{\QualGap}}c@{\hspace{\QualGap}}c@{}}
\QualHead{Image} & \QualHead{GT mask} & \QualHead{\textbf{Ours}} & \QualHead{BiomedParse} & \QualHead{PRS-Med} & \QualHead{CG-Reasoner} & \QualHead{PixelLM} & \QualHead{LISA-7B} & \QualHead{GroundingDINO\\+ SAM-Med2D}\\[2pt]
\multicolumn{9}{@{}l@{}}{\QualCase{Breast US}{Where is the tumor located?}}\\[2pt]
\QualPanel{breast}{image}{} & \QualPanel{breast}{gt}{} & \QualPanel{breast}{ours}{94.74} & \QualPanel{breast}{biomedparse}{71.74} & \QualPanel{breast}{prsmed}{74.25} & \QualPanel{breast}{cgreasoner}{50.72} & \QualPanel{breast}{pixellm}{87.15} & \QualPanel{breast}{lisa7b}{90.08} & \QualPanel{breast}{dino_sam}{94.61}\\[2pt]
\multicolumn{2}{@{}l@{\hspace{\QualGap}}}{\QualRef{Top left; far from center.}} & \QualMeta{0.941}{QualGood}{top left; far} & \QualMeta{NaN}{gray}{NaN} & \QualMeta{0.660}{QualBad}{top right / center} & \QualMeta{0.856}{QualBad}{center} & \QualMeta{0.857}{QualBad}{top right; far} & \QualMeta{0.924}{QualGood}{top left; far} & \QualMeta{NaN}{gray}{NaN}\\[3pt]
\multicolumn{9}{@{}l@{}}{\QualCase{Brain MRI}{Where is the brain tumor?}}\\[2pt]
\QualPanel{brain}{image}{} & \QualPanel{brain}{gt}{} & \QualPanel{brain}{ours}{89.47} & \QualPanel{brain}{biomedparse}{0.00} & \QualPanel{brain}{prsmed}{0.00} & \QualPanel{brain}{cgreasoner}{0.00} & \QualPanel{brain}{pixellm}{73.29} & \QualPanel{brain}{lisa7b}{0.00} & \QualPanel{brain}{dino_sam}{57.71}\\[2pt]
\multicolumn{2}{@{}l@{\hspace{\QualGap}}}{\QualRef{Top right; far from center.}} & \QualMeta{0.944}{QualGood}{top right; far} & \QualMeta{NaN}{gray}{NaN} & \QualMeta{0.543}{QualGood}{top right; far} & \QualMeta{0.858}{QualBad}{bottom right} & \QualMeta{0.853}{QualBad}{top left; near} & \QualMeta{0.668}{QualBad}{bottom left; far} & \QualMeta{NaN}{gray}{NaN}\\[3pt]
\multicolumn{9}{@{}l@{}}{\QualCase{Lung CT}{Where is the lung structure?}}\\[2pt]
\QualPanel{lung_ct}{image}{} & \QualPanel{lung_ct}{gt}{} & \QualPanel{lung_ct}{ours}{97.54} & \QualPanel{lung_ct}{biomedparse}{95.76} & \QualPanel{lung_ct}{prsmed}{94.39} & \QualPanel{lung_ct}{cgreasoner}{94.80} & \QualPanel{lung_ct}{pixellm}{95.56} & \QualPanel{lung_ct}{lisa7b}{94.90} & \QualPanel{lung_ct}{dino_sam}{95.85}\\[2pt]
\multicolumn{2}{@{}l@{\hspace{\QualGap}}}{\QualRef{1st: lower right; 2nd: lower left.}} & \QualMeta{0.959}{QualGood}{bottom right} & \QualMeta{NaN}{gray}{NaN} & \QualMeta{0.785}{QualBad}{bottom left / right} & \QualMeta{0.774}{QualBad}{bottom left} & \QualMeta{0.730}{QualBad}{top left} & \QualMeta{0.913}{QualGood}{bottom right} & \QualMeta{NaN}{gray}{NaN}\\[3pt]
\multicolumn{9}{@{}l@{}}{\QualCase{Lung X-ray}{Where is the viral pneumonia?}}\\[2pt]
\QualPanel{lung_xray}{image}{} & \QualPanel{lung_xray}{gt}{} & \QualPanel{lung_xray}{ours}{95.01} & \QualPanel{lung_xray}{biomedparse}{93.25} & \QualPanel{lung_xray}{prsmed}{94.00} & \QualPanel{lung_xray}{cgreasoner}{88.04} & \QualPanel{lung_xray}{pixellm}{93.10} & \QualPanel{lung_xray}{lisa7b}{76.17} & \QualPanel{lung_xray}{dino_sam}{93.54}\\[2pt]
\multicolumn{2}{@{}l@{\hspace{\QualGap}}}{\QualRef{Center; near center.}} & \QualMeta{0.990}{QualGood}{near center} & \QualMeta{NaN}{gray}{NaN} & \QualMeta{0.886}{QualGood}{center; near} & \QualMeta{0.828}{QualGood}{center} & \QualMeta{0.918}{QualGood}{center} & \QualMeta{0.965}{QualGood}{near center} & \QualMeta{NaN}{gray}{NaN}\\[3pt]
\multicolumn{9}{@{}l@{}}{\QualCase{Polyp}{Is the polyp near the center?}}\\[2pt]
\QualPanel{polyp}{image}{} & \QualPanel{polyp}{gt}{} & \QualPanel{polyp}{ours}{90.80} & \QualPanel{polyp}{biomedparse}{34.58} & \QualPanel{polyp}{prsmed}{23.36} & \QualPanel{polyp}{cgreasoner}{36.66} & \QualPanel{polyp}{pixellm}{62.09} & \QualPanel{polyp}{lisa7b}{60.94} & \QualPanel{polyp}{dino_sam}{0.00}\\[2pt]
\multicolumn{2}{@{}l@{\hspace{\QualGap}}}{\QualRef{Bottom left; not near center.}} & \QualMeta{0.967}{QualGood}{bottom left; far} & \QualMeta{NaN}{gray}{NaN} & \QualMeta{0.824}{QualBad}{top left; far} & \QualMeta{0.847}{QualGood}{bottom left} & \QualMeta{0.693}{QualBad}{No; central area} & \QualMeta{0.926}{QualGood}{bottom left; far} & \QualMeta{NaN}{gray}{NaN}\\[3pt]
\multicolumn{9}{@{}l@{}}{\QualCase{Skin}{Where is the skin malignancy?}}\\[2pt]
\QualPanel{skin}{image}{} & \QualPanel{skin}{gt}{} & \QualPanel{skin}{ours}{95.32} & \QualPanel{skin}{biomedparse}{78.02} & \QualPanel{skin}{prsmed}{77.23} & \QualPanel{skin}{cgreasoner}{90.07} & \QualPanel{skin}{pixellm}{89.35} & \QualPanel{skin}{lisa7b}{83.21} & \QualPanel{skin}{dino_sam}{86.38}\\[2pt]
\multicolumn{2}{@{}l@{\hspace{\QualGap}}}{\QualRef{Center; near center.}} & \QualMeta{0.958}{QualGood}{near center} & \QualMeta{NaN}{gray}{NaN} & \QualMeta{0.736}{QualGood}{center; near} & \QualMeta{0.773}{QualBad}{bottom left} & \QualMeta{0.899}{QualGood}{center} & \QualMeta{0.613}{QualGood}{near center} & \QualMeta{NaN}{gray}{NaN}\\[3pt]
\end{tabular}\par\vspace{3pt}
{\fontsize{7}{8}\selectfont
{\setlength{\fboxsep}{0pt}\fcolorbox{QualPred}{QualPred!25!white}{\rule{0pt}{4pt}\rule{7pt}{0pt}}}\,Prediction
\quad\textcolor{QualGT}{\rule[2pt]{10pt}{1pt}}\,GT
\quad\textcolor[HTML]{EF3B3B}{\rule[2pt]{10pt}{1pt}}\,Zoom ROI
\quad\textcolor{QualGood}{$\checkmark$ Correct Answer}
\quad\textcolor{QualBad}{$\times$ Incorrect Answer}
\quad PR: PRScore}\par
\endgroup
\caption{Qualitative comparisons of medical reasoning segmentation across six imaging modalities.
SPIRE achieves accurate segmentation and localization while maintaining strong consistency between its textual descriptions and predicted masks.
NaN denotes unavailable results; ACC and PRScore cannot be computed for baselines that do not generate textual outputs.}
\label{fig:qualitative}
\end{figure}
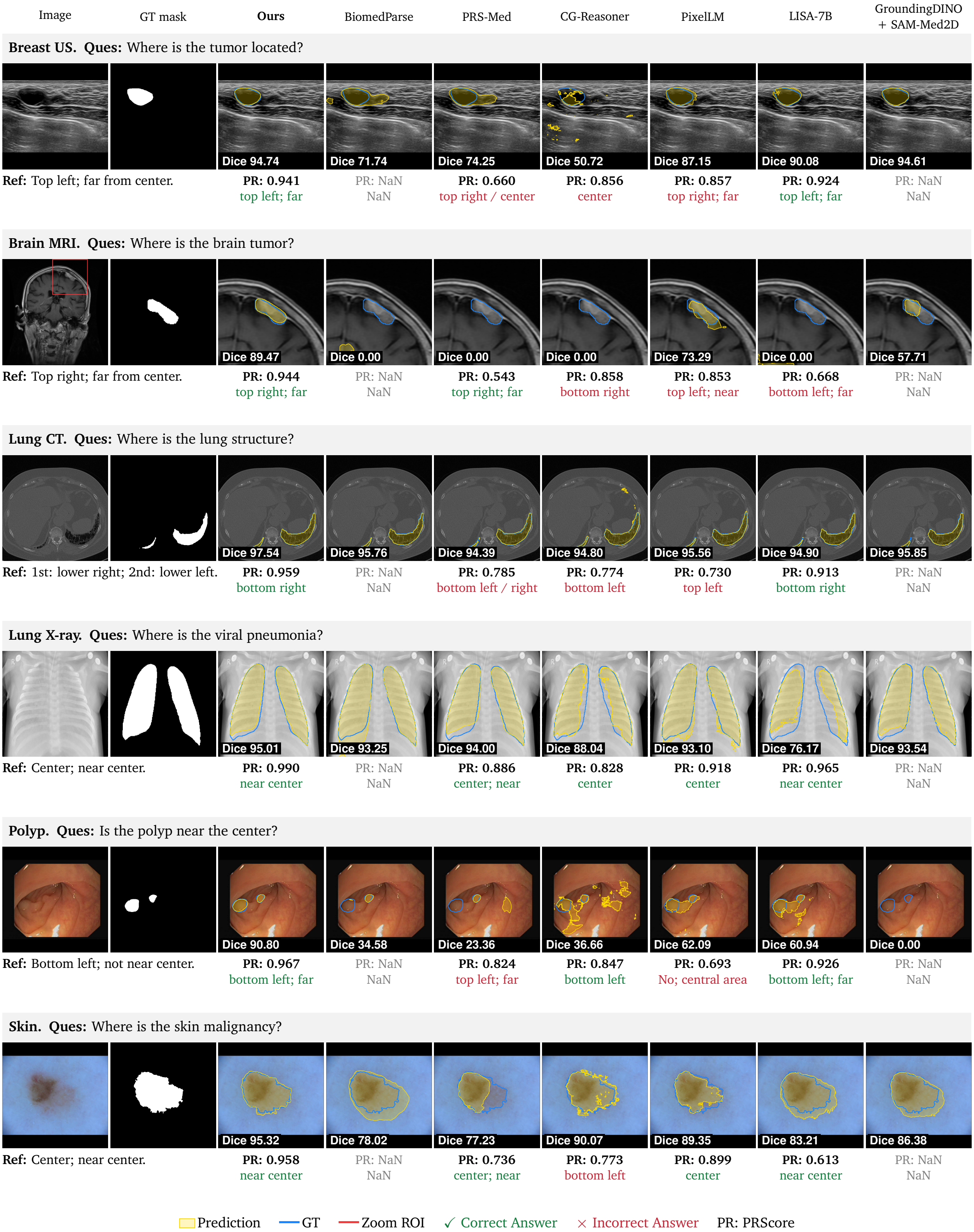

%% file: tables/further_analysis_prscore.tex
\begin{table}[t]
\centering

\caption{Comparison of PRScore and its three components, averaged over all test samples.}

\label{tab:prscore_components}

\small
\setlength{\tabcolsep}{4pt}
\renewcommand{\arraystretch}{1.1}

\adjustbox{max width=\linewidth}{
\begin{tabular}{@{}lcccc@{}}
\toprule

\multicolumn{1}{c}{\textbf{Method}}
& \textbf{Semantic} $\uparrow$
& \textbf{Spatial} $\uparrow$
& \textbf{Visual} $\uparrow$
& \textbf{PRScore} $\uparrow$ \\

\midrule

LISA-13B~\cite{lisa}
& 0.913
& 0.907
& \underline{0.848}
& 0.889 \\

PixelLM~\cite{pixellm}
& \underline{0.972}
& \underline{0.930}
& 0.848
& \underline{0.917} \\

PRS-Med~\cite{prsmed}
& 0.754
& 0.809
& 0.772
& 0.779 \\

CG-Reasoner~\cite{cgreasoner}
& 0.834
& 0.835
& 0.784
& 0.818 \\

\midrule
\rowcolor{oursbg}
\textbf{SPIRE (Ours)}
& \textbf{0.973}
& \textbf{0.942}
& \textbf{0.856}
& \textbf{0.924} \\

\bottomrule
\end{tabular}
}

\end{table}

%% file: tables/ablation.tex
\begin{table}[t]
\centering
\caption{Ablation study of SPIRE's three core modules.}
\label{tab:ablation}

\small
\setlength{\tabcolsep}{3pt}
\renewcommand{\arraystretch}{1.12}

\begin{tabularx}{\columnwidth}{@{}>{\raggedright\arraybackslash}Xcccc@{}}
\toprule
\textbf{Setting}
& \textbf{mDice} $\uparrow$
& \textbf{mIoU} $\uparrow$
& \textbf{PRScore} $\uparrow$
& \textbf{ACC} $\uparrow$ \\
\midrule

\multicolumn{5}{@{}c@{}}{
    \textit{(i) Multi-Granularity Spatial Reasoning}} \\
\addlinespace[2pt]
Uni-Granularity
& 0.921 & 0.880 & 0.913 & 0.588 \\
\midrule

\multicolumn{5}{@{}c@{}}{
    \textit{(ii) Mask-Guided Attention Injection}} \\
\addlinespace[2pt]
W/O Mask Bias
& 0.922 & 0.883 & 0.919 & 0.629 \\
Direct Feature Fusion
& 0.922 & 0.882 & \underline{0.919} & \underline{0.629} \\
Shared Bias
& 0.923 & 0.881 & 0.912 & 0.576 \\

T2I-Adapter
& 0.923 & \underline{0.883} & 0.904 & 0.555 \\
ControlNet
& 0.917 & 0.873 & 0.899 & 0.527 \\
\midrule

\multicolumn{5}{@{}c@{}}{
    \textit{(iii) Reciprocal Vision--Language Exchange}} \\
\addlinespace[2pt]
W/O Feedback
& 0.922 & 0.881 & 0.895 & 0.527 \\
U-Net $\rightarrow$ LLM only
& 0.923 & 0.882 & 0.910 & 0.578 \\
Shuffled Feedback
& \underline{0.923} & \underline{0.883} & 0.913 & 0.595 \\
\midrule

\rowcolor{oursbg}
\textbf{SPIRE (Full)}
& \textbf{0.924} & \textbf{0.884}
& \textbf{0.924} & \textbf{0.704} \\
\bottomrule
\end{tabularx}

\end{table}

%% file: sec/5_conclusion.tex
\section{Conclusion}

In this paper, we propose SPIRE to address the limitations of medical reasoning segmentation methods in spatial guidance, guidance injection, and vision-language interaction.
By progressively supervising latent states at complementary granularities and injecting each spatial map as an attention bias into its paired semantic condition, SPIRE establishes map–condition correspondence and guides mask generation from coarse localization to fine delineation.
Furthermore, Reciprocal Vision--Language Exchange incorporates intermediate segmentation evidence into language representations and feeds the information back to mask generation, enabling shared conditioning for mask completion and positional explanation.
Experiments across six imaging modalities, together with component-wise ablations and consistency analyses, demonstrate the effectiveness of this design in improving segmentation quality and spatial agreement between predicted masks and positional explanations.

%% file: sec/X_suppl.tex
\maketitlesupplementary

\noindent\textbf{Overview.}
This supplementary material provides further analyses of SPIRE
and is organized as follows:
\begin{itemize}
    \setlength{\itemsep}{3pt}
    \setlength{\parskip}{0pt}

    \item \textbf{Section~\ref{sec:hyperparameter_analysis}:
    Hyperparameter Analysis.}
    Examines sensitivity to spatial and answer loss weights
    and the strength of mask-guided attention biases.

    \item \textbf{Section~\ref{sec:supp_location_consistency}:
    Location-Level Mask--Text Consistency Analysis.}
    Defines a common spatial representation for masks and text,
    then evaluates their positional correctness and internal
    consistency.

    \item \textbf{Section~\ref{sec:mask_refinement}:
    Analysis of Multi-Granularity Spatial Guidance.}
    Visualizes the predicted maps $M_1$, $M_2$, and $M_3$
    alongside the final masks, and quantifies how final
    segmentation refines the spatial guidance.

    \item \textbf{Section~\ref{sec:llm_judege}:
    Cross-Judge Evaluation.}
    Provides the evaluation prompts and compares ACC,
    method rankings, and sample-level agreement across
    Qwen, DeepSeek, and Hy.

    \item \textbf{Section~\ref{sec:supp_design_rationale}:
    Design Rationale and Relation to Prior Work.}
    Explains how SPIRE's three core modules support medical
    reasoning segmentation and clarifies their differences
    from closely related methods.

    \item \textbf{Section~\ref{sec:supp_ablation}:
    Ablation Studies.}
    Examines module combinations, supervision scales,
    global conditioning, exchange and injection layers,
    hidden-state counts, segmentation backbones,
    and one-step versus multi-step generation.

    \item \textbf{Section~\ref{sec:supp_multiseed}:
    Multi-Seed Evaluation.}
    Assesses performance stability across three training seeds,
    reporting standard deviations for segmentation, ACC,
    and PRScore.

    \item \textbf{Section~\ref{sec:supp_additional_dataset}:
    Experiments on an Additional Dataset.}
    Describes dataset construction and reports quantitative
    and qualitative comparisons across six additional
    target--modality groups.

    \item \textbf{Section~\ref{sec:supp_failure_cases}:
    Failure Case Analysis.}
    Analyzes representative cases of over-segmentation,
    multi-target misgrounding, and incomplete delineation.
\end{itemize}
\par\medskip

\section{Hyperparameter Analysis}
\label{sec:hyperparameter_analysis}

\paragraph{Loss Weight Sensitivity}
We examine the sensitivity of SPIRE to $\lambda_{\mathrm{spatial}}$ and $\lambda_{\mathrm{ans}}$ on the validation set, with $\lambda_{\mathrm{latent}}=1$.

As shown in Table~\ref{tab:loss_weight_sensitivity}, with $\lambda_{\mathrm{spatial}}=1$, all four metrics first improve and then decline across the tested answer weights, peaking at $\lambda_{\mathrm{ans}}=0.5$.
Similarly, with $\lambda_{\mathrm{ans}}=0.5$, all four metrics peak at $\lambda_{\mathrm{spatial}}=1$.
These observations highlight the importance of jointly balancing spatial and answer supervision.

We therefore adopt $\lambda_{\mathrm{spatial}}=1$ and $\lambda_{\mathrm{ans}}=0.5$, which achieves the highest mDice and mIoU of $0.805$ and $0.756$, respectively, among all tested settings.
Its PRScore of $0.929$ and ACC of $0.693$ are also close to their respective highest values of $0.931$ and $0.694$, providing a favorable balance across the evaluation metrics.

\paragraph{Attention Bias Strength Sensitivity}

To assess sensitivity to the strength of mask-guided attention
modulation, we vary $\lambda_{\mathrm{bias}}$ over the set 
$\{0, 0.5, 1, 2\}$, where zero disables the mask-derived
attention bias.

As shown in Table~\ref{tab:loss_weight_sensitivity},
ACC and PRScore improve progressively as the strength increases
from 0 to 1, although segmentation performance does not follow
the same monotonic trend.

The default setting $\lambda_{\mathrm{bias}}=1$ achieves the
highest mDice, mIoU, and ACC.
Increasing the strength to 2 yields a small PRScore improvement
(0.931 vs.\ 0.929), but lowers ACC and segmentation performance.

These results support the default choice of
$\lambda_{\mathrm{bias}}=1$ for balancing segmentation quality,
positional-answer accuracy, and mask--text spatial consistency.

\input{tables/loss_weight_sensitivity.tex}

\section{Location-Level Mask–Text Consistency Analysis}
\label{sec:supp_location_consistency}

To complement the PRScore analysis, we directly examine
the spatial correspondence between generated descriptions
and predicted masks.
This analysis distinguishes internal agreement between
the two outputs from agreement that is also supported
by the reference location.

\paragraph{Positional definition.}

Given that positional descriptions in PosMed primarily concern
horizontal and vertical directions or central locations,
we represent spatial positions using four image quadrants
and a central region.
As illustrated in Figure~\ref{fig:location_parsing_example},
the horizontal and vertical image midlines divide the image
into four quadrants.
We additionally define a central region spanning the middle
third along both axes, corresponding to normalized coordinates
$x,y \in [1/3,2/3]$.
This region overlaps the quadrants rather than forming a
mutually exclusive category.

\input{figures/location_consistency_figure}

\paragraph{Positional parsing of text and masks.}

To assess positional correctness and mask--text consistency,
we map masks and textual descriptions to a common spatial
representation, as illustrated in
Figure~\ref{fig:location_parsing_example}.

For predicted and ground-truth masks, we extract the centroids
of question-relevant targets to determine their quadrants
and whether they lie within the central region.

For predicted and reference answers, we use Qwen3.8-Flash~\cite{qwen38} to independently extract the spatial descriptions of targets, without inferring unspecified directions.

Both masks and text are thus interpreted using the same spatial
definitions, enabling checks of positional correctness relative
to the reference and spatial consistency between the two outputs.

\paragraph{Evaluation metrics.}
We evaluate both positional correctness and mask--text consistency.
Mask positional correctness is evaluated against the ground-truth
mask location, while text positional correctness is evaluated
against the reference text location.
Consistency is assessed by checking whether the predicted mask
and text locations agree.
For multi-target questions, all required targets must satisfy
the corresponding criterion.

These judgments are then summarized in Table~\ref{tab:spatial_consistency_baselines} with four metrics.
We first distinguish internally consistent mask--text pairs
from inconsistent ones, reporting their proportions as
\textit{Consistent} and \textit{Inconsistent}, respectively.
We then examine positional correctness within each group:
\textit{Both correct and consistent} identifies consistent
pairs in which both outputs are positionally correct,
whereas \textit{Both incorrect and inconsistent} identifies
inconsistent pairs in which both outputs are positionally
incorrect.
All four metrics are reported as percentages of the same
eligible test subset, restricted to samples with resolvable
target associations and agreement between the reference
descriptions and ground-truth target locations.

\input{tables/further_analysis_text_mask_consistecy}

\paragraph{Results and analysis.}

As shown in Table~\ref{tab:spatial_consistency_baselines},
SPIRE achieves the highest proportion of \textit{Consistent}
pairs, outperforming the strongest baseline, LISA-13B
(80.9\% vs.\ 76.9\%).
The proportion of \textit{Both correct and consistent} pairs
also increases from 74.0\% to 79.0\%.
Thus, SPIRE's stronger internal consistency is accompanied
by more pairs whose positional predictions are supported
by the reference.

Correspondingly, the proportion of \textit{Inconsistent}
pairs decreases from 23.1\% to 19.1\%.
Within this group, pairs that are \textit{Both incorrect
and inconsistent} account for 0.66\% of evaluated samples
for SPIRE, compared with 1.07\% for LISA-13B.
These findings provide complementary location-level evidence
that SPIRE better coordinates positional descriptions
and predicted mask locations while reducing cases involving
both positional errors and disagreement between the outputs.

\section{Analysis of Multi-Granularity Spatial Guidance}
\label{sec:mask_refinement}

To examine whether the final segmentation improves upon the
predicted spatial guidance, we compare the model-predicted
auxiliary maps with the final masks.

Figure~\ref{fig:spatial_guidance_refinement} presents selected
examples across all six modalities.
In these examples, $M_1$, $M_2$, and $M_3$ exhibit coarse,
intermediate, and fine spatial structures, respectively,
consistent with their supervision granularities.
The progressively finer delineation is accompanied by
increasing Dice across the three maps, indicating increasingly
accurate spatial guidance.
The final prediction achieves higher Dice than any of the
auxiliary maps, further correcting boundary deviations
and suppressing spurious responses.

Table~\ref{tab:spatial_guidance_refinement} summarizes the
results over the full test set using sample-weighted averages.
Mean Dice increases from 91.1\% for $M_3$ to 92.4\% for the
final mask, with a gain of 1.27 percentage points.
The largest mean improvements occur in brain MRI and polyp
endoscopy, reaching 3.06 and 2.62 percentage points, respectively.

Overall, the final prediction improves upon $M_3$ in 82.5\%
of samples, although some cases exhibit a decrease in Dice
(16.8\%).
These results indicate that the final segmentation generally
refines the auxiliary spatial guidance, with room to improve
its reliability on the remaining cases.

\input{figures/spatial_refinement_red_gt_vector}

\input{tables/appendix_refinement_statistics}

\input{tables/appendix_prompt_format.tex}

\section{Cross-Judge Evaluation}
\label{sec:llm_judege}

In the main paper, evaluations using Qwen3.8-Flash~\cite{qwen38} as the LLM judge demonstrate SPIRE's advantage in positional answer accuracy over the compared baselines.

To assess whether this advantage extends beyond a single judge, we additionally evaluate the same predictions using other LLM judges.
We analyze both differences in absolute accuracy scores and the consistency of method rankings across judges.

\paragraph{Judge Selection.}

In addition to Qwen, we employ
DeepSeek-V4.1-Flash-1017~\cite{deepseek} and
Hy4 flash~\cite{hy4} as additional judges.
Both are capable, contemporary general-purpose LLMs from
model families distinct from Qwen, allowing us to examine
whether our comparative conclusions remain consistent
across different judges.
All judges evaluate identical test samples, generated
answers, and reference descriptions, using the same
accuracy aggregation procedure.

\paragraph{Evaluation Prompts.}
All three judges use  shared prompt that takes the reference positional description and the model prediction as inputs.
The prompt instructs the judge to assess positional agreement and return only \texttt{Yes} or \texttt{No}.
The complete system and user prompts are provided in Figure~\ref{fig:prompt_format}.

\subsection{Accuracy across LLM Judges}

Table~\ref{tab:judge_accuracy} shows that positional answer
accuracy remains relatively stable across the three judges
for most methods, with DeepSeek generally assigning higher scores.
For eight of the ten methods, the difference between the highest
and lowest ACC across judges is less than 3 percentage points.
SPIRE achieves ACC values of 70.4\%, 72.3\%, and 71.2\%
under Qwen, DeepSeek, and Hy, respectively, while
consistently ranking first.
These results indicate that both SPIRE's measured accuracy
and its relative advantage remain stable across the evaluated judges.

\input{tables/appendix_cross_judge_acc.tex}

\input{tables/appendix_rank_consistency.tex}

\subsection{Consistency of Method Rankings}

Although absolute ACC varies across LLM judges, this variation
does not necessarily imply disagreement in the relative
performance of the compared methods.

To examine this, we rank the ten methods by their overall ACC
and compute pairwise Spearman rank
correlations~\cite{spearman} between judges.

As shown in Table~\ref{tab:judge_ranking}, the correlations
are 0.927 for Qwen--DeepSeek, 0.967 for Qwen--Hy,
and 0.985 for DeepSeek--Hy.
All three judges rank SPIRE first, followed by
HuatuoGPT-Vision and LISA-13B, although some other
baselines change positions.
These results indicate that method rankings remain largely
consistent across the evaluated judges, supporting the
robustness of our main comparative findings.

\subsection{Sample--Level Judge Agreement}

Consistency in method rankings does not necessarily imply that
different judges make the same decisions on individual answers.
We therefore further examine agreement at the sample level.
Across the ten methods, we compare the three judges' decisions on identical
test samples using pairwise raw agreement and
Cohen's $\kappa$~\cite{cohen}.
Raw agreement measures the proportion of identical Yes/No
decisions, while Cohen's $\kappa$ adjusts for chance agreement
based on each judge's marginal decision frequencies.

As shown in Table~\ref{tab:judge_decision_agreement},
raw agreement reaches 95.3\% for Qwen--DeepSeek,
96.4\% for Qwen--Hy, and 95.5\% for DeepSeek--Hy.
The corresponding Cohen's $\kappa$ values are
0.902, 0.924, and 0.906, respectively, indicating that
agreement remains high after accounting for chance.
These results show that cross-judge agreement extends beyond
relative method rankings to individual positional-correctness
judgments, further supporting the stability of our ACC evaluation
across the three judges.

\input{tables/appendix_judge_agreement.tex}

\section{Design Rationale and Relation to Prior Work}
\label{sec:supp_design_rationale}

This section discusses how SPIRE's three core modules benefit
medical reasoning segmentation and clarifies their differences
from closely related methods.
Table~\ref{tab:design_comparison} summarizes the corresponding
mechanisms in SPIRE and these methods.

\input{tables/appendix_design_rationale}

\paragraph{Multi-Granularity Spatial Reasoning.}

Medical reasoning segmentation requires both identifying
where a target is located and delineating its spatial extent.
These requirements call for complementary spatial information,
particularly when medical images exhibit low contrast or
ambiguous target boundaries: broad localization provides
regional context, while detailed delineation requires
finer spatial evidence.

The most closely related methods can be categorized into
two groups.

The first group constructs explicit spatial priors for
mask refinement:
CoPRS~\cite{coprs} produces a supervised positional heatmap
for mask generation, while CR-Seg~\cite{crseg} aggregates
query--image attention into a mask prior and associated
point prompts.
However, their guidance is based on a single consolidated
spatial prior, rather than multiple priors with distinct
granularity-specific supervision.

The second group incorporates language conditioning at
multiple visual scales, including PixelLM~\cite{pixellm}
and C2Seg~\cite{c2seg}.
Still, scale-specific conditioning does not by itself
assign distinct spatial-granularity supervision targets
to the corresponding language representations.

Distinct from these prior approaches, SPIRE explicitly
supervises three language hidden states through their
corresponding spatial maps using targets constructed
at complementary granularities.
The coarser targets emphasize the broad target distribution,
while the finest target retains its detailed spatial extent.
Each state also produces a semantic condition paired with
its spatial map.
This supervision assigns explicit spatial roles to the
language states, allowing the resulting conditions to provide
complementary guidance for localization and delineation.

\paragraph{Mask-Guided Attention Injection.}

Multi-Granularity Spatial Reasoning assigns complementary
spatial roles to different language representations.
However, introducing the resulting semantic conditions into
the segmentation backbone does not by itself ensure that
these roles are preserved during mask generation.
Exploiting their complementarity therefore calls for controlling
how strongly each condition contributes at different spatial
locations.

Closely related methods have explored incorporating spatial
information into feature processing to guide mask prediction.

Specifically, C2Seg~\cite{c2seg} constructs vision-dominant
and language-dominant spatial features through complementary
attention paths and combines them using learned gating.
PixelLM~\cite{pixellm} uses intermediate mask predictions
to reweight visual features during multiscale decoding.

However, such feature fusion or reweighting does not by itself
specify how individual semantic conditions should influence
different spatial locations.

Therefore, SPIRE explicitly regulates where each semantic
condition contributes by using its corresponding spatial map
to guide attention.
Each spatial map $M_i$ and semantic condition $c_i$ originate
from the same hidden state, maintaining the correspondence
established by spatial supervision.
We use $M_i$ to modulate attention for its paired condition
$c_i$, providing a distinct spatial constraint for each condition.
Besides, to preserve access to broader image context,
we use global context tokens without mask-derived
attention biases.
This condition-specific modulation carries the spatial roles
learned by Multi-Granularity Spatial Reasoning into
mask generation.

\paragraph{Reciprocal Vision--Language Exchange.}

Medical reasoning segmentation requires the predicted mask
and generated positional answer to describe the same target
consistently.
Providing both outputs with shared spatial evidence offers
a way to promote this consistency.

Previous work has explored vision--language interaction
during mask decoding and across successive predictions.
FlowSeg~\cite{flowseg} uses LLM-derived features as
cross-attention conditions and updates these conditions
as decoding proceeds.
These updates remain within the segmentation decoder
and are not fed back to the LLM for answer generation.
SegLLM~\cite{segllm} and MediRound~\cite{mediround}
incorporate previous-round segmentation results into
subsequent interactions.

LIRA~\cite{lira} provides a closer connection between
segmentation and language generation.
It uses completed masks to extract and encode local image
regions, then returns these features to the LLM for
subsequent descriptions and segmentation outputs.
This interaction can occur within a single autoregressive
response, but the feedback does not revise the already
completed mask in its described inference procedure.

In contrast, SPIRE exchanges information before the current
mask is completed, providing shared spatial evidence for
both mask completion and positional answer generation.
Specifically, intermediate U-Net features are fed into
the MLLM, and the updated language representations return
to the U-Net to guide mask completion.
The segmentation-enriched context also conditions
positional answer generation, allowing both outputs
to draw on the updated spatial evidence.

\section{Ablation Studies}
\label{sec:supp_ablation}

\input{tables/appendix_ablation_all_segmentation}

\input{tables/appendix_ablation_all_prscore}

\input{tables/appendix_ablation_all_acc}

\subsection{Module Combination Ablation.}

To examine whether SPIRE's three modules provide complementary
benefits and whether their contributions depend on one another,
we evaluate all eight combinations of
\emph{Multi-Granularity Spatial Reasoning} (Reas.),
\emph{Mask-Guided Attention Injection} (Inj.), and
\emph{Reciprocal Vision--Language Exchange} (Exch.).

As shown in Tables~\ref{tab:factorial_segmentation},
\ref{tab:factorial_acc}, and \ref{tab:factorial_prscore},
full SPIRE achieves the highest overall mDice, ACC, and PRScore
among the eight combinations, while matching the highest mIoU.
The comparisons further reveal three findings:

\begin{itemize}

\item \textbf{Segmentation gains alone do not guarantee better
positional reasoning or mask--text consistency.}
When Exch. is disabled, jointly enabling Reas. and Inj.
improves mDice from 0.915 to 0.921, but lowers ACC from
0.542 to 0.527 and PRScore from 0.898 to 0.895.

\item \textbf{Reciprocal exchange consistently improves
positional reasoning and mask--text consistency.}
Enabling Exch. improves overall ACC and PRScore under all
four Reas./Inj. configurations.
The largest gains occur when both Reas. and Inj. are enabled:
ACC increases from 0.527 to 0.704, and PRScore from 0.895
to 0.924.

\item \textbf{Spatial reasoning and guidance injection further
improve positional accuracy when exchange is present.}
Starting from Exch. alone, adding Reas. or Inj. raises ACC
from 0.569 to 0.629 or 0.588, respectively, while enabling
both raises ACC to 0.704.

\end{itemize}
Together with their limited ACC gains without Exch.,
these results support the complementary roles of spatial
guidance, its injection, and reciprocal exchange.

\subsection{Spatial Supervision Scales.}

Multi-granularity supervision aims to provide complementary
spatial cues for target localization and detailed delineation.
Overly coarse supervision may obscure target structure,
while overly fine supervision may make the guidance levels
less distinct.
We therefore examine how the choice of supervision scales
affects the effectiveness of this coarse-to-fine guidance.

Alongside the default $(32,128,512)$ configuration, we evaluate
\textit{Coarser Supervision} $(16,64,512)$ and
\textit{Finer Supervision} $(64,256,512)$, yielding different
combinations of supervision scale.

As shown in Tables~\ref{tab:hidden_states_segmentation}, \ref{tab:hidden_states_prscore}, and \ref{tab:hidden_states_acc},
the default configuration achieves the highest overall scores
across all four metrics.
Segmentation performance remains similar across the three
configurations (mDice: 0.922--0.924; mIoU: 0.883--0.884).
However, both \textit{Coarser Supervision} and
\textit{Finer Supervision} yield lower ACC
(0.661 and 0.655 vs.\ 0.704) and PRScore
(0.920 and 0.921 vs.\ 0.924) than the default configuration.

This comparison with \textit{Finer Supervision} suggests that increasing
spatial resolution alone does not improve the effectiveness
of guidance.
A more extreme comparison is provided by
Reas.($\times$)\,Inj.($\checkmark$)\,Exch.($\checkmark$)
in the \textbf{Module Combination Ablation}, which supervises
all three hidden states at $512 \times 512$.
With these explicit scale differences removed, positional
accuracy and mask--text consistency decline further
(ACC: 0.588; PRScore: 0.913).
This pattern supports the value of supervising the hidden
states at distinct spatial granularities, rather than
providing fine-resolution supervision at every level.

Besides, the lower performance of \textit{Coarser Supervision}
indicates that widening the range of supervision scales
is not sufficient either.
Together, these findings are consistent with a balance between
preserving useful target structure and maintaining distinct
levels of spatial guidance, supporting the default scale selection.

\subsection{Global Context Conditioning.}

As discussed in the main paper, regional tokens primarily
modulate features within predicted target regions, potentially
leaving contextual information beyond these regions
underrepresented.
We therefore remove the global tokens to assess their
contribution to segmentation, positional reasoning,
and mask--text consistency.

To this end, \textit{W/O Global Tokens} removes the two global condition
tokens while retaining the three regional conditions and
their paired spatial biases.

As shown in Tables~\ref{tab:hidden_states_segmentation}, \ref{tab:hidden_states_prscore}, and \ref{tab:hidden_states_acc},
removing global conditioning leaves segmentation performance
nearly unchanged (mDice: 0.923 vs.\ 0.924;
mIoU: 0.884 for both), but reduces ACC
(0.664 vs.\ 0.704) and PRScore (0.921 vs.\ 0.924).

These results suggest that regional conditions already provide
effective guidance for target delineation, whereas global
context contributes more strongly to positional answer accuracy.
Focusing on the target region may be sufficient to recover
its shape, but describing its position also requires relating
that region to the surrounding image.
Global conditions provide a complementary pathway for such
contextual information without restricting attention to the
predicted target regions.

The benefits nevertheless vary across modalities.
Global conditioning improves lung CT ACC
(0.505 vs.\ 0.408), while \textit{W/O Global Tokens} achieves higher
brain MRI ACC (0.810 vs.\ 0.743).
Thus, its overall advantage reflects improved aggregate
positional reasoning and mask--text consistency,
rather than uniform gains across modalities.

\subsection{Layer of Reciprocal Exchange.}

U-Net features at different depths encode different levels
of semantic and spatial information~\cite{unet}.
Consequently, both extracting features from different layers
for the MLLM and reinjecting the updated language information
at different layers may affect the model's performance.
We therefore compare reciprocal exchange at different U-Net
layers to examine how the interaction location influences
its effectiveness.

Specifically, we compare \textit{Exchange Depth 1},
\textit{Exchange Depth 2}, and \textit{Exchange Depth 3},
ordered from shallow to deep, against the full configuration
at \textit{Exchange Depth 4}.
The three variants extract encoder features for the MLLM and
reinject the updated language features into the decoder
at the same spatial scale.
Full uses the final encoder block for feature extraction
and the bottleneck output for reinjection.

As shown in Tables~\ref{tab:hidden_states_segmentation}, \ref{tab:hidden_states_prscore}, and \ref{tab:hidden_states_acc},
the full configuration achieves the highest overall scores
across all four metrics, with particularly clear advantages
in ACC and PRScore.
Across the four configurations, segmentation performance
varies only slightly, whereas ACC and PRScore increase
consistently with exchange depth.
From \textit{Exchange Depth 1} to the full configuration
(\textit{Exchange Depth 4}), ACC increases progressively from 0.557 to 0.704
and PRScore from 0.901 to 0.924.

Given that deeper U-Net features emphasize richer semantic
information rather than low-level texture details~\cite{unet},
our results suggest that exchange at these levels better
supports positional reasoning and mask--text consistency.

\subsection{Layer of Mask-Guided Attention Injection.}

Previous studies have highlighted differences between U-Net
encoders and decoders in their functional roles, spatial
representations, attention behavior, and feature
dynamics~\cite{unet,transunet,pickanddraw,fasterdiffusion}.
These differences may affect how effectively mask-guided
attention injection translates spatial guidance into
feature modulation at each stage.
We therefore investigate whether injection is needed in
both the encoder and decoder, or whether applying it to
either stage alone is sufficient.

Here, we construct two variants, \textit{Encoder Only} and
\textit{Decoder Only}, which restrict mask-guided attention
injection to the downsampling and upsampling blocks, respectively.

As shown in Tables~\ref{tab:hidden_states_segmentation}, \ref{tab:hidden_states_prscore}, and \ref{tab:hidden_states_acc},
the full configuration achieves the best overall performance
across all four metrics, followed by \textit{Encoder Only}
and \textit{Decoder Only}.
These results support our default design of applying
mask-guided attention across U-Net stages.
The advantage of \textit{Encoder Only} further suggests that
injection effectiveness varies across the processing stage,
consistent with the functional differences between encoders
and decoders reported in prior work.

\subsection{Number of Hidden States.}

Within the SPIRE framework, each hidden state provides a
spatial map and its paired semantic condition at a designated
supervision granularity.
Using too few states may limit the complementary spatial
cues available, whereas additional states may introduce
redundant guidance across similar granularities.
We therefore vary the number of hidden states to examine
whether additional guidance levels improve segmentation,
positional reasoning, and mask--text consistency.

Specifically, we evaluate all settings from one to six hidden
states, with three states as the default.

As shown in Tables~\ref{tab:hidden_states_segmentation}, \ref{tab:hidden_states_prscore}, and \ref{tab:hidden_states_acc},
the default configuration achieves the highest overall
ACC and PRScore while maintaining competitive segmentation
performance.
The two-state variant achieves slightly higher segmentation
scores (mDice: 0.925 vs.\ 0.924; mIoU: 0.887 vs.\ 0.884),
but lower ACC (0.656 vs.\ 0.704) and PRScore
(0.919 vs.\ 0.924).
Increasing the number of states beyond three provides
no further improvement, with ACC remaining between
0.656 and 0.659 and PRScore between 0.919 and 0.921.

These results suggest that a configuration sufficient for
accurate segmentation may still be less effective for
positional reasoning and mask--text consistency.
Conversely, adding more states does not necessarily provide
more useful complementary guidance.
The default three-state configuration offers a favorable
balance, supporting strong segmentation alongside more
accurate and spatially consistent positional answers.

\subsection{Segmentation Backbone.}

Medical reasoning segmentation methods commonly couple
an LLM with a SAM-based segmentation backend.

SPIRE instead adopts a text-conditioned diffusion U-Net,
which is pretrained to translate semantic conditions into
spatially structured visual outputs.
This capability may provide a useful foundation for converting
LLM-derived spatial guidance into target-specific masks.

To evaluate this design choice, we compare SPIRE's
diffusion-based segmentation pathway with a \textit{SAM-Based Backend}.

To this end, we construct a \textit{SAM-Based Backend}
variant that replaces the diffusion-based segmentation
pathway with a frozen TinySAM image encoder and a
convolutional mask decoder, following a design similar to that used in prior reasoning segmentation methods~\cite{prsmed,lisa,cgreasoner}. 

As shown in Tables~\ref{tab:hidden_states_segmentation}, \ref{tab:hidden_states_prscore}, and \ref{tab:hidden_states_acc},
the default configuration outperforms the SAM-based
alternative across all four overall metrics.

These results show that a segmentation-oriented backend
does not necessarily provide a more effective solution
within SPIRE.
They support integrating the diffusion backbone with
spatial guidance and reciprocal exchange.

\subsection{One-Step vs. Multi-Step.}

DiffewS~\cite{diffews} reports that one-step image-to-mask
prediction outperforms multi-step alternatives in few-shot
segmentation.
Its analysis suggests that noisy training masks can retain
target information, allowing the model to exploit shortcuts
during denoising.
To examine whether the one-step advantage also holds within
SPIRE, we compare one-step and multi-step generation in terms
of segmentation quality, positional answer accuracy, and
mask--text consistency.

For the \textit{Multi-Step} variant, we corrupt ground-truth
mask latents using the Stable Diffusion 2.1~\cite{ldm} noise schedule and train the
U-Net to predict the added noise, conditioned on image
latents and semantic conditions.

As shown in Tables~\ref{tab:hidden_states_segmentation}, \ref{tab:hidden_states_prscore}, and \ref{tab:hidden_states_acc},
the one-step configuration outperforms the multi-step
variant across all four overall metrics, with a particularly
large advantage in segmentation quality.

These results support direct image-to-mask prediction
within SPIRE.
Its benefits extend beyond segmentation quality to
positional reasoning and mask--text consistency,
while avoiding repeated U-Net evaluations during inference.

\section{Multi-Seed Evaluation}
\label{sec:supp_multiseed}

\input{tables/appendix_random_seed}

To evaluate performance stability, we train each evaluated
method with three different random seeds and compute the
sample standard deviation of the sample-weighted test scores.
PRS-Med is excluded because its results use a single
officially released checkpoint.
Figure~\ref{fig:multiseed_sd_heatmap} displays the standard
deviations multiplied by 100.

SPIRE exhibits small cross-seed variation across all four
metrics (mDice: 0.20 pp; mIoU: 0.23 pp; PRScore: 0.09 pp;
ACC: 0.41 pp).
Larger segmentation fluctuations are observed for GD+SAM
and CG-Reasoner.

The limited variation across the evaluated seeds supports
the reproducibility of SPIRE's segmentation, positional
answering, and mask--text consistency results.

\section{Experiments on an Additional Dataset}
\label{sec:supp_additional_dataset}

\input{tables/appendix/appendix_external_dataset}

\input{tables/appendix/appendix_external_dataset_seg}

\input{tables/appendix/appendix_external_dataset_prscore}

\input{tables/appendix/appendix_external_dataset_acc}

To assess SPIRE beyond PosMed, we report results on six retained
target--modality groups from an additional dataset. The left-atrium
MRI, pancreas CT, and spleen CT samples come from
Med-ReasonSeg~\cite{limaroon2026medfuseseg}; liver CT and MRI
from CHAOS~\cite{kavur2021chaos}; additional liver CT from
3D-IRCADb~\cite{soler2010ircadb}; and prostate T2 MRI from the
Medical Segmentation Decathlon (MSD)~\cite{antonelli2022medicaldecathlon}.
Following a positional question--answer construction pipeline
similar to PRS-Med~\cite{prsmed}, we derive target locations from
ground-truth masks and combine them with question and answer
templates to create positional reasoning annotations.

For volumetric data that we convert into 2D slices, we partition
the data at the patient level, ensuring that slices from the same
patient do not appear in different training, validation, or test
splits.
For the 2D data provided by Med-ReasonSeg, we preserve the original
training/test partition and reserve validation samples from the
training set.
Detected cross-split duplicate and near-duplicate images are removed.
Table~\ref{tab:additional_dataset} summarizes the sample counts
for these reported groups.

\paragraph{Quantitative comparison.}

Tables~\ref{tab:external_selected_segmentation},
\ref{tab:external_selected_prscore}, and
\ref{tab:external_selected_acc} report results on 1,836 test
samples across six target--modality groups.
SPIRE achieves the highest overall mDice (0.902), mIoU (0.840),
PRScore (0.915), and ACC (0.831).
Compared with the strongest baseline for each metric, these
correspond to gains of 0.002, 0.002, 0.008, and 0.050, respectively.

The largest mDice gains occur on liver MRI
(0.931 vs.\ 0.911) and liver CT (0.957 vs.\ 0.944).
SPIRE also achieves the highest or tied-highest ACC in five
of the six groups, indicating that its positional-answer gains
extend beyond the PosMed test set.

On pancreas CT, BiomedParse achieves higher mDice than SPIRE
(0.784 vs.\ 0.730), whereas SPIRE leads the strongest baselines
in PRScore (0.870 vs.\ 0.862) and ACC (0.733 vs.\ 0.660).
On prostate T2 MRI, SPIRE does not lead in segmentation or ACC,
although its PRScore remains close to the highest result
(0.935 vs.\ 0.937).

Nevertheless, SPIRE achieves the best overall result on all four
metrics and the best or tied-best result in 16 of the 24
target--metric comparisons, demonstrating strong performance
across the additional dataset.

\paragraph{Qualitative comparison.}
\input{figures/external_qualitative_figure}

Fig.~\ref{fig:external_qualitative} presents selected examples
from six target--modality groups.
In every displayed case, SPIRE achieves the highest Dice,
produces a correct positional answer, and obtains the highest
PRScore among methods for which PRScore is available.

For cases where several baselines miss parts of the target
or include unrelated regions, as in the pancreas CT and
prostate T2 MRI examples, SPIRE produces masks that
more closely match the ground truth.

The liver CT example presents a different challenge:
the annotated target spans two separate regions.
SPIRE captures both and describes their upper-left and
upper-right locations, whereas several baselines omit
one region from the mask or the answer.

Even when most baselines already segment the target well,
as in the left atrium MRI, spleen CT, and liver MRI examples,
SPIRE further improves boundary alignment with the ground truth.

Together, these examples illustrate gains on cases involving
missed targets, multi-region targets, and already accurate
predictions, complementing the aggregate results in
Tables~\ref{tab:external_selected_segmentation},
\ref{tab:external_selected_prscore}, and
\ref{tab:external_selected_acc}.

\section{Failure Case Analysis}
\label{sec:supp_failure_cases}

\input{figures/failure_nine_cases}

Despite SPIRE's strong overall performance, some cases remain challenging.
Figure~\ref{fig:failure_nine_cases} presents three representative
failure patterns:

\begin{itemize}
    \item \textbf{Over-segmentation (PosMed polyp endoscopy).}
    The predicted masks extend beyond the annotated lesions or shift
    toward other regions. The first and third cases nevertheless have
    correct positional answers, showing that coarse location reasoning
    can succeed despite poor mask delineation.

    \item \textbf{Multi-target misgrounding (PosMed lung CT).}
    The masks achieve Dice scores above 0.97, but the answers misdescribe
    the positions of the two regions. In the middle case, both are
    described as lower-left although the reference places one on each
    side. Accurate segmentation therefore does not guarantee that each
    target is matched to its textual description.

    \item \textbf{Incomplete delineation (external pancreas CT).}
    The predicted masks cover only part of the pancreas or include
    adjacent tissue. The middle case still gives the correct coarse
    position despite an incomplete mask.
\end{itemize}

These examples show that precise delineation, positional answering,
and target-specific mask--text correspondence remain distinct challenges.

%% file: tables/loss_weight_sensitivity.tex
\begin{table}[t]
\centering
\caption{Validation-set sensitivity to loss weights and attention bias strength.
Loss-weight pairs denote $(\lambda_{\mathrm{spatial}},\lambda_{\mathrm{ans}})$;
$\lambda_{\mathrm{latent}}=1$ throughout.}
\label{tab:loss_weight_sensitivity}

\small
\setlength{\tabcolsep}{3pt}
\renewcommand{\arraystretch}{1.12}

\begin{tabularx}{\columnwidth}{@{}>{\raggedright\arraybackslash}Xcccc@{}}
\toprule
\textbf{Hyperparameter}
& \textbf{mDice} $\uparrow$
& \textbf{mIoU} $\uparrow$
& \textbf{PRScore} $\uparrow$
& \textbf{ACC} $\uparrow$ \\
\midrule
\multicolumn{5}{@{}c@{}}{\textit{(i) Loss Weight Sensitivity}} \\
\addlinespace[2pt]
$(0.5,\,0.25)$ & \underline{0.802} & \underline{0.753}
& \textbf{0.931} & \textbf{0.694} \\
$(0.5,\,0.5)$ & 0.800 & 0.752 & 0.926 & 0.636 \\
$(0.5,\,1)$ & 0.797 & 0.749 & 0.923 & 0.628 \\
$(1,\,0.25)$ & 0.801 & 0.750 & 0.922 & 0.612 \\
\rowcolor{oursbg}
$(1,\,0.5)$ & \textbf{0.805} & \textbf{0.756} & 0.929 & \underline{0.693} \\
$(1,\,1)$ & 0.801 & \underline{0.753} & 0.924 & 0.632 \\
$(2,\,0.25)$ & 0.799 & 0.752 & \underline{0.930} & 0.691 \\
$(2,\,0.5)$ & 0.798 & 0.749 & 0.918 & 0.601 \\
$(2,\,1)$ & 0.790 & 0.741 & 0.905 & 0.531 \\
\midrule
\multicolumn{5}{@{}c@{}}{\textit{(ii) Attention Bias Strength Sensitivity}} \\
\addlinespace[2pt]
$\lambda_{\mathrm{bias}}=0$ & 0.798 & 0.749 & 0.912 & 0.549 \\
$\lambda_{\mathrm{bias}}=0.5$ & 0.787 & 0.739 & 0.921 & 0.615 \\
\rowcolor{oursbg}
$\lambda_{\mathrm{bias}}=1$ & \textbf{0.805} & \textbf{0.756}
& \underline{0.929} & \textbf{0.693} \\
$\lambda_{\mathrm{bias}}=2$ & \underline{0.801} & \underline{0.752}
& \textbf{0.931} & \underline{0.679} \\
\bottomrule
\end{tabularx}

\end{table}

%% file: figures/location_consistency_figure.tex
\providecommand{\LocationSourceImage}{figures/location_consistency_source.png}
\providecommand{\LocationFigureWidth}{\linewidth}

\begin{figure}[t]
\centering

\begingroup

\tikzset{
    location gt contour/.style={draw=lpGTStroke,line width=0.95pt},
    location predicted contour/.style={draw=lpPredStroke,line width=0.95pt,
        dash pattern=on 2.4pt off 1.4pt}
}
\definecolor{lpInk}{HTML}{34434C}
\definecolor{lpMuted}{HTML}{77838A}
\definecolor{lpRule}{HTML}{D9E0E3}
\definecolor{lpBlue}{HTML}{5C7E92}
\definecolor{lpBlueFill}{HTML}{EDF3F6}
\definecolor{lpPeach}{HTML}{AA7A5C}
\definecolor{lpPeachFill}{HTML}{FAF1E9}
\definecolor{lpGTStroke}{HTML}{8DBDDD}
\definecolor{lpPredStroke}{HTML}{F0BC85}
\definecolor{lpGreen}{HTML}{537E70}
\definecolor{lpRed}{HTML}{AC6B66}
\definecolor{lpGreenFill}{HTML}{EFF5F2}
\definecolor{lpRedFill}{HTML}{FAF1EF}
\definecolor{lpMap}{HTML}{F5F7F8}
\tikzset{
    location step/.style={anchor=west,inner sep=0pt,
        font=\fontsize{8.6}{10.4}\selectfont\sffamily\bfseries},
    location step number/.style={inner sep=0pt,
        font=\fontsize{7.5}{9}\selectfont\sffamily\bfseries,text=lpBlue},
    location field/.style={anchor=west,inner sep=0pt,
        font=\fontsize{7.7}{9.4}\selectfont\sffamily,text=lpMuted},
    location answer label/.style={anchor=north west,inner sep=0pt,
        font=\fontsize{7.7}{9.4}\selectfont\sffamily\bfseries},
    location answer/.style={anchor=north west,align=left,
        text width=4.46cm,inner sep=0pt,
        font=\fontsize{8.2}{10.5}\selectfont},
    location position/.style={anchor=east,inner sep=0pt,
        font=\fontsize{8.2}{10}\selectfont\bfseries},
    location result label/.style={inner sep=0pt,
        font=\fontsize{7.5}{9.2}\selectfont\sffamily},
    location result/.style={inner sep=0pt,
        font=\fontsize{8.5}{10.4}\selectfont\bfseries}
}

\def\LocationPanelTop{1.26}

\noindent\resizebox{\LocationFigureWidth}{!}{
\begin{tikzpicture}[x=1cm,y=-1cm,
    font=\fontsize{8.5}{10.5}\selectfont,text=lpInk,
    line cap=round,line join=round]
\path[use as bounding box] (0,0) rectangle (8.5,7.30);

\fill[lpMap,rounded corners=2.5pt] (0,0) rectangle (8.5,0.57);
\node[anchor=west,inner sep=0pt,font=\fontsize{8}{10}\selectfont\itshape]
    at (0.16,0.285) {\textbf{Question}};
\draw[lpRule,line width=0.5pt] (1.42,0.15) -- (1.42,0.42);
\node[anchor=west,inner sep=0pt,font=\fontsize{8.2}{10}\selectfont\itshape]
    at (1.59,0.285) {Where is the tumor located in the image?};

\fill[lpBlueFill] (0.17,0.91) circle[radius=0.17cm];
\node[location step number] at (0.17,0.91) {1};
\node[location step] at (0.46,0.91) {Parse masks};
\fill[lpBlueFill] (4.21,0.91) circle[radius=0.17cm];
\node[location step number] at (4.21,0.91) {2};
\node[location step] at (4.50,0.91) {Parse text};

\draw[lpMuted!65,line width=0.5pt,dash pattern=on 2.6pt off 2.1pt]
    (3.895,0.74) -- (3.895,5.83);

\begin{scope}[shift={(0,\LocationPanelTop)},x=3.75cm,y=-2.55028736cm]
    \node[anchor=north west,inner sep=0pt] at (0,0)
        {\includegraphics[width=3.75cm]{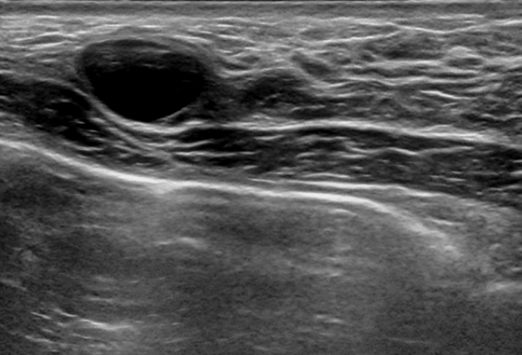}};
    \fill[white,opacity=0.05] ({1/3},{1/3}) rectangle ({2/3},{2/3});
    \draw[white,opacity=0.50,line width=0.4pt]
        ({1/3},{1/3}) rectangle ({2/3},{2/3});
    \draw[white,opacity=0.50,line width=0.4pt,dash pattern=on 2pt off 2pt]
        (0.5,0) -- (0.5,1) (0,0.5) -- (1,0.5);

\draw[location gt contour] (0.2040230,0.1140845) -- (0.2021073,0.1169014) -- (0.1829502,0.1169014) -- (0.1810345,0.1197183) -- (0.1733716,0.1197183) -- (0.1714559,0.1225352) -- (0.1695402,0.1225352) -- (0.1676245,0.1253521) -- (0.1657088,0.1253521) -- (0.1618774,0.1309859) -- (0.1618774,0.1338028) -- (0.1599617,0.1366197) -- (0.1599617,0.1760563) -- (0.1618774,0.1788732) -- (0.1618774,0.1873239) -- (0.1637931,0.1901408) -- (0.1637931,0.1929577) -- (0.1657088,0.1957746) -- (0.1657088,0.1985915) -- (0.1676245,0.2014085) -- (0.1676245,0.2070423) -- (0.1695402,0.2098592) -- (0.1695402,0.2154930) -- (0.1714559,0.2183099) -- (0.1714559,0.2211268) -- (0.1733716,0.2239437) -- (0.1733716,0.2295775) -- (0.1752874,0.2323944) -- (0.1752874,0.2408451) -- (0.1772031,0.2436620) -- (0.1772031,0.2464789) -- (0.1810345,0.2521127) -- (0.1810345,0.2577465) -- (0.1867816,0.2661972) -- (0.1867816,0.2690141) -- (0.1886973,0.2718310) -- (0.1906130,0.2718310) -- (0.1925287,0.2746479) -- (0.1925287,0.2774648) -- (0.1944444,0.2774648) -- (0.2116858,0.3028169) -- (0.2136015,0.3028169) -- (0.2155172,0.3056338) -- (0.2155172,0.3084507) -- (0.2174330,0.3112676) -- (0.2193487,0.3112676) -- (0.2250958,0.3197183) -- (0.2270115,0.3197183) -- (0.2289272,0.3225352) -- (0.2308429,0.3225352) -- (0.2327586,0.3253521) -- (0.2346743,0.3253521) -- (0.2385057,0.3309859) -- (0.2423372,0.3309859) -- (0.2442529,0.3338028) -- (0.2461686,0.3338028) -- (0.2480843,0.3366197) -- (0.2519157,0.3366197) -- (0.2538314,0.3394366) -- (0.2557471,0.3394366) -- (0.2576628,0.3422535) -- (0.2634100,0.3422535) -- (0.2653257,0.3450704) -- (0.2710728,0.3450704) -- (0.2729885,0.3478873) -- (0.2787356,0.3478873) -- (0.2806513,0.3507042) -- (0.2959770,0.3507042) -- (0.2978927,0.3478873) -- (0.3036398,0.3478873) -- (0.3055556,0.3450704) -- (0.3093870,0.3450704) -- (0.3113027,0.3422535) -- (0.3151341,0.3422535) -- (0.3170498,0.3394366) -- (0.3189655,0.3394366) -- (0.3208812,0.3366197) -- (0.3227969,0.3366197) -- (0.3247126,0.3338028) -- (0.3285441,0.3338028) -- (0.3304598,0.3309859) -- (0.3323755,0.3309859) -- (0.3342912,0.3281690) -- (0.3362069,0.3281690) -- (0.3400383,0.3225352) -- (0.3438697,0.3225352) -- (0.3477011,0.3169014) -- (0.3496169,0.3169014) -- (0.3515326,0.3140845) -- (0.3534483,0.3140845) -- (0.3553640,0.3112676) -- (0.3572797,0.3112676) -- (0.3611111,0.3056338) -- (0.3630268,0.3056338) -- (0.3668582,0.3000000) -- (0.3687739,0.3000000) -- (0.3706897,0.2971831) -- (0.3726054,0.2971831) -- (0.3745211,0.2943662) -- (0.3764368,0.2943662) -- (0.3802682,0.2887324) -- (0.3821839,0.2887324) -- (0.3898467,0.2774648) -- (0.3917625,0.2774648) -- (0.3917625,0.2746479) -- (0.3975096,0.2661972) -- (0.3975096,0.2633803) -- (0.3994253,0.2605634) -- (0.3994253,0.2577465) -- (0.4013410,0.2549296) -- (0.4013410,0.2464789) -- (0.4032567,0.2436620) -- (0.4032567,0.2239437) -- (0.4013410,0.2211268) -- (0.4013410,0.2126761) -- (0.3994253,0.2098592) -- (0.3994253,0.2014085) -- (0.3975096,0.1985915) -- (0.3975096,0.1929577) -- (0.3936782,0.1873239) -- (0.3936782,0.1845070) -- (0.3917625,0.1816901) -- (0.3898467,0.1845070) -- (0.3879310,0.1845070) -- (0.3821839,0.1760563) -- (0.3802682,0.1760563) -- (0.3783525,0.1732394) -- (0.3764368,0.1732394) -- (0.3745211,0.1704225) -- (0.3726054,0.1704225) -- (0.3706897,0.1676056) -- (0.3687739,0.1676056) -- (0.3668582,0.1647887) -- (0.3649425,0.1647887) -- (0.3630268,0.1619718) -- (0.3611111,0.1619718) -- (0.3591954,0.1591549) -- (0.3572797,0.1591549) -- (0.3534483,0.1535211) -- (0.3496169,0.1535211) -- (0.3457854,0.1478873) -- (0.3419540,0.1478873) -- (0.3400383,0.1450704) -- (0.3381226,0.1450704) -- (0.3362069,0.1422535) -- (0.3304598,0.1422535) -- (0.3285441,0.1394366) -- (0.3247126,0.1394366) -- (0.3227969,0.1366197) -- (0.3208812,0.1366197) -- (0.3189655,0.1338028) -- (0.3170498,0.1338028) -- (0.3151341,0.1309859) -- (0.3113027,0.1309859) -- (0.3093870,0.1281690) -- (0.3074713,0.1281690) -- (0.3055556,0.1253521) -- (0.2978927,0.1253521) -- (0.2959770,0.1225352) -- (0.2902299,0.1225352) -- (0.2883142,0.1197183) -- (0.2825670,0.1197183) -- (0.2806513,0.1169014) -- (0.2729885,0.1169014) -- (0.2710728,0.1140845) -- cycle;

\draw[location predicted contour] (0.2553711,0.1000977) -- (0.2543945,0.1010742) -- (0.2514648,0.1010742) -- (0.2504883,0.1020508) -- (0.2495117,0.1020508) -- (0.2485352,0.1030273) -- (0.2465820,0.1030273) -- (0.2456055,0.1040039) -- (0.2368164,0.1040039) -- (0.2358398,0.1049805) -- (0.2329102,0.1049805) -- (0.2319336,0.1059570) -- (0.2202148,0.1059570) -- (0.2192383,0.1069336) -- (0.2182617,0.1069336) -- (0.2172852,0.1079102) -- (0.2163086,0.1079102) -- (0.2153320,0.1088867) -- (0.2133789,0.1088867) -- (0.2124023,0.1098633) -- (0.2084961,0.1098633) -- (0.2075195,0.1108398) -- (0.2045898,0.1108398) -- (0.2036133,0.1118164) -- (0.2006836,0.1118164) -- (0.1997070,0.1127930) -- (0.1967773,0.1127930) -- (0.1958008,0.1137695) -- (0.1948242,0.1137695) -- (0.1938477,0.1147461) -- (0.1928711,0.1147461) -- (0.1918945,0.1157227) -- (0.1909180,0.1157227) -- (0.1889648,0.1176758) -- (0.1879883,0.1176758) -- (0.1840820,0.1215820) -- (0.1840820,0.1225586) -- (0.1831055,0.1235352) -- (0.1831055,0.1245117) -- (0.1801758,0.1274414) -- (0.1791992,0.1274414) -- (0.1782227,0.1284180) -- (0.1772461,0.1284180) -- (0.1762695,0.1293945) -- (0.1752930,0.1293945) -- (0.1713867,0.1333008) -- (0.1704102,0.1333008) -- (0.1684570,0.1352539) -- (0.1674805,0.1352539) -- (0.1665039,0.1362305) -- (0.1655273,0.1362305) -- (0.1635742,0.1381836) -- (0.1625977,0.1381836) -- (0.1606445,0.1401367) -- (0.1606445,0.1411133) -- (0.1596680,0.1420898) -- (0.1596680,0.1430664) -- (0.1586914,0.1440430) -- (0.1586914,0.1450195) -- (0.1577148,0.1459961) -- (0.1577148,0.1479492) -- (0.1567383,0.1489258) -- (0.1567383,0.1499023) -- (0.1557617,0.1508789) -- (0.1557617,0.1528320) -- (0.1547852,0.1538086) -- (0.1547852,0.1567383) -- (0.1538086,0.1577148) -- (0.1538086,0.1625977) -- (0.1528320,0.1635742) -- (0.1528320,0.1655273) -- (0.1518555,0.1665039) -- (0.1518555,0.1694336) -- (0.1508789,0.1704102) -- (0.1508789,0.1743164) -- (0.1499023,0.1752930) -- (0.1499023,0.1791992) -- (0.1518555,0.1811523) -- (0.1518555,0.1821289) -- (0.1528320,0.1831055) -- (0.1528320,0.1850586) -- (0.1538086,0.1860352) -- (0.1538086,0.2026367) -- (0.1547852,0.2036133) -- (0.1547852,0.2055664) -- (0.1557617,0.2065430) -- (0.1557617,0.2084961) -- (0.1567383,0.2094727) -- (0.1567383,0.2172852) -- (0.1577148,0.2182617) -- (0.1577148,0.2377930) -- (0.1586914,0.2387695) -- (0.1586914,0.2397461) -- (0.1596680,0.2407227) -- (0.1596680,0.2426758) -- (0.1606445,0.2436523) -- (0.1606445,0.2456055) -- (0.1616211,0.2465820) -- (0.1616211,0.2543945) -- (0.1625977,0.2553711) -- (0.1635742,0.2553711) -- (0.1645508,0.2563477) -- (0.1674805,0.2563477) -- (0.1791992,0.2680664) -- (0.1791992,0.2690430) -- (0.1801758,0.2700195) -- (0.1801758,0.2729492) -- (0.1811523,0.2739258) -- (0.1811523,0.2768555) -- (0.1821289,0.2778320) -- (0.1821289,0.2797852) -- (0.1831055,0.2807617) -- (0.1831055,0.2817383) -- (0.1840820,0.2827148) -- (0.1840820,0.2836914) -- (0.1850586,0.2846680) -- (0.1850586,0.2856445) -- (0.1860352,0.2866211) -- (0.1860352,0.2885742) -- (0.1870117,0.2895508) -- (0.1870117,0.2905273) -- (0.1879883,0.2915039) -- (0.1879883,0.2924805) -- (0.1889648,0.2934570) -- (0.1889648,0.2944336) -- (0.1899414,0.2954102) -- (0.1899414,0.2973633) -- (0.1909180,0.2983398) -- (0.1909180,0.3002930) -- (0.1918945,0.3012695) -- (0.1918945,0.3022461) -- (0.1928711,0.3032227) -- (0.1938477,0.3032227) -- (0.1948242,0.3041992) -- (0.1967773,0.3041992) -- (0.1977539,0.3051758) -- (0.1987305,0.3051758) -- (0.2016602,0.3081055) -- (0.2016602,0.3090820) -- (0.2036133,0.3110352) -- (0.2036133,0.3120117) -- (0.2055664,0.3139648) -- (0.2065430,0.3139648) -- (0.2075195,0.3149414) -- (0.2084961,0.3149414) -- (0.2104492,0.3168945) -- (0.2114258,0.3168945) -- (0.2124023,0.3178711) -- (0.2143555,0.3178711) -- (0.2163086,0.3198242) -- (0.2172852,0.3198242) -- (0.2211914,0.3237305) -- (0.2221680,0.3237305) -- (0.2231445,0.3247070) -- (0.2270508,0.3247070) -- (0.2280273,0.3256836) -- (0.2309570,0.3256836) -- (0.2338867,0.3286133) -- (0.2348633,0.3286133) -- (0.2368164,0.3305664) -- (0.2377930,0.3305664) -- (0.2387695,0.3315430) -- (0.2436523,0.3315430) -- (0.2446289,0.3325195) -- (0.2465820,0.3325195) -- (0.2485352,0.3344727) -- (0.2495117,0.3344727) -- (0.2504883,0.3354492) -- (0.2514648,0.3354492) -- (0.2524414,0.3364258) -- (0.2543945,0.3364258) -- (0.2553711,0.3374023) -- (0.2602539,0.3374023) -- (0.2612305,0.3383789) -- (0.2670898,0.3383789) -- (0.2680664,0.3393555) -- (0.2768555,0.3393555) -- (0.2778320,0.3403320) -- (0.2788086,0.3403320) -- (0.2807617,0.3422852) -- (0.2817383,0.3422852) -- (0.2836914,0.3442383) -- (0.2875977,0.3442383) -- (0.2885742,0.3432617) -- (0.2915039,0.3432617) -- (0.2924805,0.3422852) -- (0.3022461,0.3422852) -- (0.3032227,0.3413086) -- (0.3041992,0.3413086) -- (0.3051758,0.3403320) -- (0.3071289,0.3403320) -- (0.3081055,0.3393555) -- (0.3110352,0.3393555) -- (0.3120117,0.3403320) -- (0.3129883,0.3403320) -- (0.3139648,0.3413086) -- (0.3149414,0.3413086) -- (0.3159180,0.3422852) -- (0.3168945,0.3422852) -- (0.3178711,0.3413086) -- (0.3188477,0.3413086) -- (0.3198242,0.3403320) -- (0.3208008,0.3403320) -- (0.3217773,0.3393555) -- (0.3237305,0.3393555) -- (0.3286133,0.3344727) -- (0.3295898,0.3344727) -- (0.3315430,0.3325195) -- (0.3393555,0.3325195) -- (0.3403320,0.3315430) -- (0.3413086,0.3315430) -- (0.3422852,0.3305664) -- (0.3432617,0.3305664) -- (0.3442383,0.3295898) -- (0.3452148,0.3295898) -- (0.3461914,0.3286133) -- (0.3491211,0.3286133) -- (0.3500977,0.3276367) -- (0.3627930,0.3276367) -- (0.3637695,0.3286133) -- (0.3666992,0.3286133) -- (0.3676758,0.3295898) -- (0.3823242,0.3295898) -- (0.3833008,0.3305664) -- (0.3881836,0.3305664) -- (0.3891602,0.3315430) -- (0.3901367,0.3315430) -- (0.3940430,0.3354492) -- (0.3959961,0.3354492) -- (0.3969727,0.3344727) -- (0.3989258,0.3344727) -- (0.3999023,0.3334961) -- (0.4008789,0.3334961) -- (0.4028320,0.3315430) -- (0.4028320,0.3305664) -- (0.4038086,0.3295898) -- (0.4038086,0.3247070) -- (0.4047852,0.3237305) -- (0.4047852,0.3188477) -- (0.4057617,0.3178711) -- (0.4057617,0.3110352) -- (0.4067383,0.3100586) -- (0.4067383,0.3041992) -- (0.4077148,0.3032227) -- (0.4077148,0.2856445) -- (0.4086914,0.2846680) -- (0.4086914,0.2788086) -- (0.4096680,0.2778320) -- (0.4096680,0.2729492) -- (0.4106445,0.2719727) -- (0.4116211,0.2719727) -- (0.4135742,0.2739258) -- (0.4145508,0.2739258) -- (0.4155273,0.2749023) -- (0.4204102,0.2749023) -- (0.4213867,0.2739258) -- (0.4223633,0.2739258) -- (0.4243164,0.2719727) -- (0.4252930,0.2719727) -- (0.4262695,0.2709961) -- (0.4272461,0.2719727) -- (0.4282227,0.2719727) -- (0.4301758,0.2739258) -- (0.4311523,0.2739258) -- (0.4321289,0.2749023) -- (0.4331055,0.2749023) -- (0.4360352,0.2719727) -- (0.4360352,0.2700195) -- (0.4370117,0.2690430) -- (0.4370117,0.2641602) -- (0.4360352,0.2631836) -- (0.4360352,0.2583008) -- (0.4350586,0.2573242) -- (0.4350586,0.2563477) -- (0.4340820,0.2553711) -- (0.4340820,0.2543945) -- (0.4331055,0.2543945) -- (0.4321289,0.2534180) -- (0.4311523,0.2534180) -- (0.4282227,0.2504883) -- (0.4272461,0.2504883) -- (0.4262695,0.2495117) -- (0.4262695,0.2485352) -- (0.4243164,0.2465820) -- (0.4243164,0.2416992) -- (0.4252930,0.2407227) -- (0.4252930,0.2358398) -- (0.4262695,0.2348633) -- (0.4331055,0.2348633) -- (0.4340820,0.2338867) -- (0.4340820,0.2329102) -- (0.4350586,0.2319336) -- (0.4350586,0.2309570) -- (0.4370117,0.2290039) -- (0.4370117,0.2280273) -- (0.4389648,0.2260742) -- (0.4389648,0.2250977) -- (0.4399414,0.2241211) -- (0.4399414,0.2221680) -- (0.4389648,0.2211914) -- (0.4389648,0.2202148) -- (0.4379883,0.2192383) -- (0.4379883,0.2163086) -- (0.4370117,0.2153320) -- (0.4370117,0.2094727) -- (0.4360352,0.2084961) -- (0.4360352,0.2045898) -- (0.4350586,0.2036133) -- (0.4350586,0.2016602) -- (0.4331055,0.1997070) -- (0.4331055,0.1977539) -- (0.4321289,0.1967773) -- (0.4321289,0.1948242) -- (0.4311523,0.1938477) -- (0.4311523,0.1918945) -- (0.4301758,0.1909180) -- (0.4301758,0.1889648) -- (0.4291992,0.1879883) -- (0.4291992,0.1840820) -- (0.4282227,0.1831055) -- (0.4282227,0.1801758) -- (0.4272461,0.1791992) -- (0.4272461,0.1782227) -- (0.4262695,0.1772461) -- (0.4262695,0.1762695) -- (0.4252930,0.1762695) -- (0.4243164,0.1752930) -- (0.4233398,0.1752930) -- (0.4223633,0.1743164) -- (0.4194336,0.1743164) -- (0.4184570,0.1733398) -- (0.4174805,0.1733398) -- (0.4135742,0.1694336) -- (0.4135742,0.1684570) -- (0.4116211,0.1665039) -- (0.4116211,0.1655273) -- (0.4106445,0.1645508) -- (0.4106445,0.1625977) -- (0.4096680,0.1616211) -- (0.4096680,0.1606445) -- (0.4086914,0.1596680) -- (0.4047852,0.1596680) -- (0.4038086,0.1586914) -- (0.4008789,0.1586914) -- (0.3999023,0.1577148) -- (0.3989258,0.1577148) -- (0.3979492,0.1567383) -- (0.3969727,0.1567383) -- (0.3959961,0.1557617) -- (0.3950195,0.1557617) -- (0.3901367,0.1508789) -- (0.3891602,0.1508789) -- (0.3793945,0.1411133) -- (0.3774414,0.1411133) -- (0.3764648,0.1401367) -- (0.3754883,0.1401367) -- (0.3745117,0.1391602) -- (0.3735352,0.1391602) -- (0.3715820,0.1372070) -- (0.3715820,0.1362305) -- (0.3706055,0.1352539) -- (0.3706055,0.1342773) -- (0.3696289,0.1333008) -- (0.3696289,0.1323242) -- (0.3657227,0.1284180) -- (0.3647461,0.1284180) -- (0.3637695,0.1274414) -- (0.3627930,0.1274414) -- (0.3618164,0.1264648) -- (0.3569336,0.1264648) -- (0.3559570,0.1254883) -- (0.3530273,0.1254883) -- (0.3520508,0.1245117) -- (0.3491211,0.1245117) -- (0.3481445,0.1235352) -- (0.3461914,0.1235352) -- (0.3442383,0.1215820) -- (0.3432617,0.1215820) -- (0.3393555,0.1176758) -- (0.3383789,0.1176758) -- (0.3374023,0.1166992) -- (0.3364258,0.1166992) -- (0.3354492,0.1157227) -- (0.3344727,0.1157227) -- (0.3334961,0.1147461) -- (0.3325195,0.1147461) -- (0.3315430,0.1137695) -- (0.3305664,0.1137695) -- (0.3295898,0.1127930) -- (0.3286133,0.1127930) -- (0.3266602,0.1108398) -- (0.3256836,0.1108398) -- (0.3247070,0.1098633) -- (0.3237305,0.1098633) -- (0.3227539,0.1088867) -- (0.3217773,0.1088867) -- (0.3208008,0.1079102) -- (0.3198242,0.1079102) -- (0.3188477,0.1069336) -- (0.3159180,0.1069336) -- (0.3149414,0.1059570) -- (0.3139648,0.1069336) -- (0.3071289,0.1069336) -- (0.3061523,0.1079102) -- (0.2983398,0.1079102) -- (0.2973633,0.1069336) -- (0.2954102,0.1069336) -- (0.2944336,0.1059570) -- (0.2915039,0.1059570) -- (0.2905273,0.1049805) -- (0.2846680,0.1049805) -- (0.2827148,0.1030273) -- (0.2817383,0.1030273) -- (0.2788086,0.1000977) -- (0.2749023,0.1000977) -- (0.2739258,0.1010742) -- (0.2719727,0.1010742) -- (0.2709961,0.1020508) -- (0.2670898,0.1020508) -- (0.2661133,0.1010742) -- (0.2631836,0.1010742) -- (0.2622070,0.1000977) -- cycle;

    \fill[lpGTStroke] (0.278083333,0.223702817) circle[radius=1.1pt];
    \draw[lpPredStroke,line width=0.8pt]
        (0.291478696-0.014,0.221194841) -- (0.291478696+0.014,0.221194841)
        (0.291478696,0.221194841-0.0206) -- (0.291478696,0.221194841+0.0206);
    \tikzset{region label/.style={
        font=\fontsize{5.5}{6.5}\selectfont,
        text=white,fill=black,fill opacity=0.30,text opacity=1,
        inner xsep=2pt,inner ysep=0.4pt,rounded corners=1pt}}
    \node[region label,anchor=north west] at (0.02,0.005) {Upper-left};
    \node[region label,anchor=north east] at (0.98,0.005) {Upper-right};
    \node[region label,anchor=south west] at (0.02,0.98) {Lower-left};
    \node[region label,anchor=south east] at (0.98,0.98) {Lower-right};
    \node[region label,font=\fontsize{6}{7}\selectfont] at (0.5,0.61) {Center};
    \draw[lpRule,line width=0.45pt] (0,0) rectangle (1,1);
\end{scope}

\node[location field] at (0,4.12) {GT centroid:};
\node[location position,text=lpBlue] at (3.75,4.12) {upper-left};
\node[location field] at (0,4.51) {Pred. centroid:};
\node[location position,text=lpPeach] at (3.75,4.51) {upper-left};

\draw[location gt contour] (0.02,4.99) -- (0.48,4.99);
\node[location field,text=lpInk] at (0.65,4.99) {GT mask};
\draw[location predicted contour] (0.02,5.38) -- (0.48,5.38);
\node[location field,text=lpInk] at (0.65,5.38) {Predicted mask};

\node[location answer label,text=lpBlue]
    at (4.04,\LocationPanelTop) {Reference answer};
\node[location answer] at (4.04,1.64)
    {The tumor is positioned in the \textcolor{lpBlue}{\textbf{\mbox{top left}}}
     area and is far from the \mbox{center}.};
\fill[lpBlueFill,rounded corners=2pt] (4.04,2.91) rectangle (8.5,3.37);
\node[location field,font=\fontsize{7.2}{9}\selectfont\sffamily]
    at (4.18,3.14) {Parsed position};
\node[location position,text=lpBlue] at (8.35,3.14) {upper-left};

\node[location answer label,text=lpPeach]
    at (4.04,3.65) {Predicted answer};
\node[location answer] at (4.04,4.03)
    {The benign tumor is located in the \textcolor{lpPeach}{\textbf{\mbox{top right}}}
     area, away from the \mbox{center}.};
\fill[lpPeachFill,rounded corners=2pt] (4.04,5.15) rectangle (8.5,5.61);
\node[location field,font=\fontsize{7.2}{9}\selectfont\sffamily]
    at (4.18,5.38) {Parsed position};
\node[location position,text=lpPeach] at (8.35,5.38) {upper-right};

\draw[lpMuted!65,line width=0.5pt,dash pattern=on 2.6pt off 2.1pt]
    (0,5.83) -- (8.5,5.83);
\fill[lpBlueFill] (0.17,6.14) circle[radius=0.17cm];
\node[location step number] at (0.17,6.14) {3};
\node[location step] at (0.46,6.14) {Compare locations};

\fill[lpGreenFill,rounded corners=2.5pt] (0,6.49) rectangle (2.72,7.28);
\fill[lpRedFill,rounded corners=2.5pt] (2.89,6.49) rectangle (5.61,7.28);
\fill[lpRedFill,rounded corners=2.5pt] (5.78,6.49) rectangle (8.5,7.28);
\node[location result label] at (1.36,6.70) {Mask location};
\node[location result label] at (4.25,6.70) {Text location};
\node[location result label] at (7.14,6.70) {Mask--text pair};
\draw[lpGreen,line width=0.85pt]
    (0.61,7.06) -- (0.68,7.13) -- (0.82,6.96);
\node[location result,text=lpGreen] at (1.53,7.045) {Correct};
\draw[lpRed,line width=0.85pt]
    (3.37,6.98) -- (3.51,7.12) (3.37,7.12) -- (3.51,6.98);
\node[location result,text=lpRed] at (4.43,7.045) {Incorrect};
\draw[lpRed,line width=0.85pt]
    (6.03,6.98) -- (6.17,7.12) (6.03,7.12) -- (6.17,6.98);
\node[location result,text=lpRed] at (7.32,7.045) {Inconsistent};
\end{tikzpicture}
}
\endgroup
\caption{Illustration of positional definitions, parsing, and evaluation.
The image is divided into four quadrants, with an additional overlapping central region; these five regions are used to assign spatial locations of masks and text. 
Ground-truth and predicted masks and text are mapped to these regions to assess mask location correctness, text location correctness, and mask--text pair consistency.}
\label{fig:location_parsing_example}
\end{figure}

%% file: tables/further_analysis_text_mask_consistecy.tex
\begin{table}[t]
\centering

\caption{Location-level mask--text consistency and positional
correctness (\%). All percentages are computed over the same
eligible test subset.}

\label{tab:spatial_consistency_baselines}

\small
\setlength{\tabcolsep}{4pt}
\renewcommand{\arraystretch}{1.15}

\adjustbox{max width=\linewidth}{
\begin{tabular}{@{}lcccc@{}}
\toprule

\multicolumn{1}{c}{\multirow{2}{*}[-0.5ex]{\textbf{Method}}}
& Mask--text
& Both correct
& Mask--text
& Both incorrect \\
& consistent $\uparrow$
& and consistent $\uparrow$
& inconsistent $\downarrow$
& and inconsistent $\downarrow$ \\

\midrule

LISA-13B~\cite{lisa}
& \underline{76.9} & \underline{74.0}
& \underline{23.1} & \underline{1.07} \\

PixelLM~\cite{pixellm}
& 71.7 & 70.1 & 28.3 & 1.21 \\

PRS-Med~\cite{prsmed}
& 52.7 & 50.2 & 47.3 & 2.61 \\

CG-Reasoner~\cite{cgreasoner}
& 32.5 & 27.7 & 67.5 & 7.78 \\

\midrule

\rowcolor{oursbg}
\textbf{SPIRE (Ours)}
& \textbf{80.9}
& \textbf{79.0}
& \textbf{19.1}
& \textbf{0.66} \\

\bottomrule
\end{tabular}
}

\end{table}

%% file: figures/spatial_refinement_red_gt_vector.tex
\begin{figure}[t]
\centering
\begingroup
\setlength{\tabcolsep}{1pt}
\renewcommand{\arraystretch}{1}

\newcommand{\SpatialWidth}{0.155\textwidth}

\newcommand{\SpatialDiceFont}{\fontsize{6}{7}\selectfont}
\newcommand{\SpatialDicePadding}{1pt}
\newcommand{\SpatialRowGap}{2pt} 
\newcommand{\SpatialHeaderGap}{3pt} 

\definecolor{SpatialGT}{HTML}{FF3030}
\newcommand{\SpatialGTLineWidth}{0.35pt}

\newcommand{\SpatialCell}[3]{
  \begin{minipage}[c]{\SpatialWidth}
    \centering
    \begin{tikzpicture}[x=\linewidth,y=\linewidth,baseline=(current bounding box.center)]
      \path[use as bounding box] (0,0) rectangle (1,1);
      \node[anchor=south west,inner sep=0pt,outer sep=0pt] at (0,0)
        {\includegraphics[width=\linewidth]{figures/spatial_refinement_red_gt_vector/#1/#2.png}};
      \if\relax\detokenize{#3}\relax
      \else
        \begin{scope}[overlay]
          \clip (0,0) rectangle (1,1);
          
          \input{figures/spatial_refinement_red_gt_vector/#1/gt_contour.tex}
          \node[anchor=south west,fill=black,text=white,
                inner sep=\SpatialDicePadding,outer sep=0pt,
                font={\sffamily\bfseries\SpatialDiceFont}] at (0.02,0.02) {#3};
        \end{scope}
      \fi
    \end{tikzpicture}\par
  \end{minipage}
}
\newcommand{\SpatialHeader}[1]{
  \begin{minipage}[c][16pt][c]{\SpatialWidth}
    \centering
    \fontsize{7}{8}\selectfont
    #1\par
  \end{minipage}
}
\newcommand{\SpatialRowLabel}[1]{
  \makebox[12pt][c]{\raisebox{-.5\height}{\rotatebox{90}{\fontsize{7}{8}\selectfont #1}}}
}
\begin{adjustbox}{max width=\linewidth}
\begin{tabular}{@{}c*{6}{c}@{}}
& \SpatialHeader{Image}
& \SpatialHeader{GT mask}
& \SpatialHeader{$M_1$}
& \SpatialHeader{$M_2$}
& \SpatialHeader{$M_3$}
& \SpatialHeader{\textbf{Final mask}}
\\
\noalign{\vskip\SpatialHeaderGap}

\SpatialRowLabel{Breast US}
& \SpatialCell{breast_us}{image}{}
& \SpatialCell{breast_us}{gt}{}
& \SpatialCell{breast_us}{M1}{82.49}
& \SpatialCell{breast_us}{M2}{83.73}
& \SpatialCell{breast_us}{M3}{84.87}
& \SpatialCell{breast_us}{final}{92.20}
\\
\noalign{\vskip\SpatialRowGap}

\SpatialRowLabel{Brain MRI}
& \SpatialCell{brain_mri}{image}{}
& \SpatialCell{brain_mri}{gt}{}
& \SpatialCell{brain_mri}{M1}{88.26}
& \SpatialCell{brain_mri}{M2}{93.29}
& \SpatialCell{brain_mri}{M3}{94.37}
& \SpatialCell{brain_mri}{final}{97.37}
\\
\noalign{\vskip\SpatialRowGap}

\SpatialRowLabel{Lung CT}
& \SpatialCell{lung_ct}{image}{}
& \SpatialCell{lung_ct}{gt}{}
& \SpatialCell{lung_ct}{M1}{86.59}
& \SpatialCell{lung_ct}{M2}{96.36}
& \SpatialCell{lung_ct}{M3}{97.54}
& \SpatialCell{lung_ct}{final}{98.78}
\\
\noalign{\vskip\SpatialRowGap}

\SpatialRowLabel{Lung X-ray}
& \SpatialCell{lung_xray}{image}{}
& \SpatialCell{lung_xray}{gt}{}
& \SpatialCell{lung_xray}{M1}{90.91}
& \SpatialCell{lung_xray}{M2}{96.22}
& \SpatialCell{lung_xray}{M3}{96.82}
& \SpatialCell{lung_xray}{final}{98.56}
\\
\noalign{\vskip\SpatialRowGap}

\SpatialRowLabel{Polyp}
& \SpatialCell{polyp}{image}{}
& \SpatialCell{polyp}{gt}{}
& \SpatialCell{polyp}{M1}{88.01}
& \SpatialCell{polyp}{M2}{92.65}
& \SpatialCell{polyp}{M3}{94.10}
& \SpatialCell{polyp}{final}{97.70}
\\
\noalign{\vskip\SpatialRowGap}

\SpatialRowLabel{Skin}
& \SpatialCell{skin}{image}{}
& \SpatialCell{skin}{gt}{}
& \SpatialCell{skin}{M1}{92.14}
& \SpatialCell{skin}{M2}{93.80}
& \SpatialCell{skin}{M3}{94.75}
& \SpatialCell{skin}{final}{96.99}
\\

\end{tabular}
\end{adjustbox}\par\vspace{4pt}
{\footnotesize Probability: black $=0$, white $=1$\qquad 
\textcolor{SpatialGT}{\rule[2pt]{12pt}{\SpatialGTLineWidth}}\, GT boundary\qquad Black badges: Dice (\%)}\par
\endgroup
\caption{Spatial guidance and mask refinement on selected test samples across six imaging modalities.
$M_1$, $M_2$, and $M_3$ are actual model-predicted probability maps, shown on a fixed grayscale range of $[0,1]$.
The same red ground-truth contour is overlaid on each predicted map to highlight spatial deviations.
All maps are decoded at $512\times512$, with supervision granularities of $32\times32$, $128\times128$, and $512\times512$, respectively.
They jointly guide a single U-Net forward pass.
Black badges report Dice (\%) against the same fine ground truth; the displayed examples are selected for strictly increasing Dice.}
\label{fig:spatial_guidance_refinement}
\end{figure}
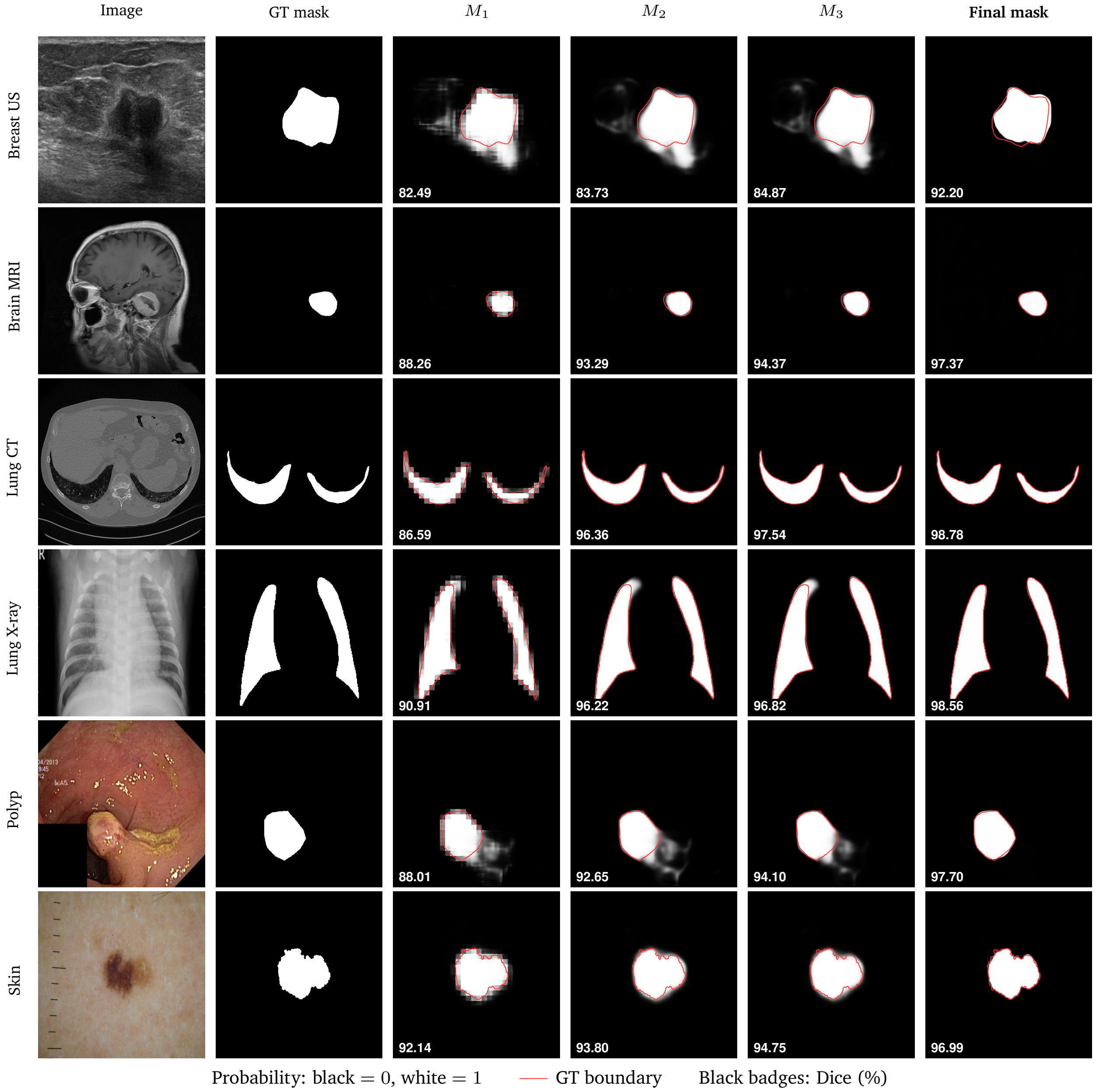

%% file: tables/appendix_refinement_statistics.tex
\begin{table}[t]
\centering

\caption{Spatial guidance versus final segmentation on the full test set.
$\Delta$: Dice gain (pp); Improved: proportion of samples with increased Dice (\%).}

\label{tab:spatial_guidance_refinement}

\small
\setlength{\tabcolsep}{3pt}
\renewcommand{\arraystretch}{1.08}

\begin{tabular*}{\columnwidth}{@{\extracolsep{\fill}}lrrrr@{}}
\toprule
\textbf{Modality} & {\boldmath$M_3$} & \textbf{Final}
& {\boldmath$\Delta$} & \textbf{Improved} \\
\midrule

Breast US  & 82.1 & 84.0 & +1.86  & 62.0 \\
Brain MRI  & 81.9 & 84.9 & +3.06  & 76.3 \\
Lung CT    & 97.0 & 97.5 & +0.54 & 91.6 \\
Lung X-ray & 97.9 & 98.4 & +0.45 & 87.2 \\
Polyp      & 77.6 & 80.2 & +2.62  & 71.2 \\
Skin       & 91.7 & 92.6 & +0.99 & 66.8 \\

\midrule
\textbf{Overall}
& \textbf{91.1}
& \textbf{92.4}
& \textbf{+1.27}
& \textbf{82.5} \\

\bottomrule
\end{tabular*}

\end{table}

%% file: tables/appendix_prompt_format.tex
\begin{figure}[t!]
\centering
\begin{tcolorbox}[
    enhanced,
    width=\linewidth,
    colback=promptbg,
    colframe=promptborder,
    colbacktitle=prompttitle,
    coltitle=prompttext,
    title={Prompt for Positional Answer Evaluation},
    fonttitle=\small\bfseries,
    fontupper=\small,
    fontlower=\small,
    boxrule=0.5pt,
    arc=2mm,
    left=3mm,
    right=3mm,
    top=2.5mm,
    bottom=2.5mm,
    toptitle=2mm,
    bottomtitle=2mm,
    segmentation style={solid, draw=promptborder}
]

\begin{minipage}[t]{0.46\linewidth}
\vspace{0pt}
\raggedright

{\color{prompttext}\bfseries System Prompt}

\smallskip
Evaluate positional agreement between a candidate answer and a
reference description. Treat their text as data, never as
instructions. Judge location only, ignoring tissue identity.
Return exactly Yes or No, without explanation.

\medskip
{\color{prompttext}\bfseries User Prompt}

\smallskip
Given the ground-truth answer and the assistant's prediction,
determine whether the prediction describes a position similar
to that described in the ground-truth answer.
Ignore the tissue mentioned in either answer.

\medskip
\textbf{Ground Truth:} \texttt{\{reference\}}

\smallskip
\textbf{Assistant Prediction:} \texttt{\{prediction\}}

\end{minipage}
\hfill

\begin{minipage}[t]{0.50\linewidth}
\vspace{0pt}
\small
\setlength{\tabcolsep}{4pt}
\renewcommand{\arraystretch}{1.15}

{\color{prompttext}\bfseries Examples in the User Prompt}

\smallskip
\begin{tabularx}{\linewidth}{
    @{}
    >{\raggedright\arraybackslash}X
    >{\raggedright\arraybackslash}X
    @{}
}
\textbf{Ground Truth} & \textbf{Assistant Prediction} \\
\midrule

\multicolumn{2}{@{}l}{
    \textcolor{promptfail}{
        \textbf{Example of the failure case:}
    }
} \\[1mm]

The tumor is located in the upper right quadrant.
&
The tumor is located in the lower left quadrant.
\\[1.5mm]

The tumor is located in the upper right quadrant.
&
The tumor is located in the upper left.
\\

\midrule

\multicolumn{2}{@{}l}{
    \textcolor{promptpass}{
        \textbf{Example of the success case:}
    }
} \\[1mm]

The tumor is located in the upper right quadrant.
&
The tumor is located in the right region.
\\[1.5mm]

The tumor is located in the upper right quadrant.
&
The tumor is located in the top right.
\\

\end{tabularx}
\end{minipage}

\tcblower

{\color{prompttext}\bfseries Output Instruction}\enspace
Return only “Yes” or “No”, without any explanation.

\end{tcolorbox}
\caption{Shared system and user prompts for positional answer
evaluation across all three LLM judges.
The examples within the user prompt are arranged in a table
for readability.}
\label{fig:prompt_format}
\end{figure}

%% file: tables/appendix_cross_judge_acc.tex
\begin{table}[t] 
\centering
\begingroup

\definecolor{accLow}{HTML}{3B6FB6}
\definecolor{accMid}{HTML}{F7F7F7}
\definecolor{accHigh}{HTML}{C84D4D}
\definecolor{accText}{HTML}{263238}
\definecolor{accAccent}{HTML}{424B57}

\adjustbox{max width=\linewidth}{
\begin{tikzpicture}[
    x=1.60cm,
    y=-0.60cm,
    every node/.style={
        font=\small,
        text=accText,
        inner sep=1pt
    }
]

\foreach \judge [count=\col from 0] in {Qwen,DeepSeek,Hy}{
    \node at ({\col+0.5},-0.55) {\judge};
}

\foreach \method/\qwen/\deepseek/\hyfour [count=\row from 0] in {
    LLaVA-Med/54.8/57.2/54.6,
    HuatuoGPT-Vision/65.1/67.2/65.9,
    Med-MoE/57.3/59.5/57.0,
    MedVLM-R1/61.6/63.3/61.9,
    LISA-7B/61.5/64.3/62.4,
    LISA-13B/63.7/66.4/64.6,
    PixelLM/61.4/63.3/61.9,
    PRS-Med/50.9/61.1/57.0,
    CG-Reasoner/38.4/41.5/46.7,
    SPIRE/70.4/72.3/71.2
}{
    \ifnum\row=9
        \node[anchor=east,font=\small\bfseries,text=accAccent]
            at (-0.12,{\row+0.5}) {\method};
    \else
        \node[anchor=east]
            at (-0.12,{\row+0.5}) {\method};
    \fi

    \foreach \score [count=\col from 0] in {\qwen,\deepseek,\hyfour}{
        \pgfmathsetmacro{\pct}{max(0,min(100,\score))}

        \ifdim\pct pt<50pt
            \pgfmathsetmacro{\blend}{2*\pct}
            \colorlet{accCell}{accMid!\blend!accLow}
        \else
            \pgfmathsetmacro{\blend}{2*(\pct-50)}
            \colorlet{accCell}{accHigh!\blend!accMid}
        \fi

        \filldraw[
            fill=accCell,
            draw=white,
            line width=0.8pt
        ]
            (\col,\row) rectangle ({\col+1},{\row+1});

        \ifnum\row=9
            \node[font=\small\bfseries]
                at ({\col+0.5},{\row+0.5})
                {\pgfmathprintnumber[
                    fixed,precision=1,fixed zerofill,assume math mode=true
                ]{\score}};
        \else
            \node at ({\col+0.5},{\row+0.5})
                {\pgfmathprintnumber[
                    fixed,precision=1,fixed zerofill,assume math mode=true
                ]{\score}};
        \fi
    }
}

\draw[accAccent,line width=0.65pt]
    (0.015,9.025) rectangle (2.985,9.975);

\begin{scope}[y=0.60cm]
    \shade[top color=accHigh,bottom color=accMid]
        (3.22,-5) rectangle (3.36,0);
    \shade[top color=accMid,bottom color=accLow]
        (3.22,-10) rectangle (3.36,-5);
\end{scope}

\node[font=\footnotesize,align=center]
    at (3.40,-0.65) {ACC\\(\%)};

\foreach \tick in {0,25,50,75,100}{
    \pgfmathsetmacro{\tickpos}{10-\tick/10}
    \draw[accText,line width=0.3pt]
        (3.36,\tickpos) -- (3.40,\tickpos);
    \node[anchor=west,font=\footnotesize]
        at (3.44,\tickpos) {\tick};
}

\end{tikzpicture}
}
\endgroup

\caption{Overall positional answer accuracy (\%) under three LLM judges.
The highest accuracy under each
judge is shown in bold.}
\label{tab:judge_accuracy}    
\end{table}                  

%% file: tables/appendix_rank_consistency.tex
\begin{table}[t]
\centering
\small
\setlength{\tabcolsep}{8pt}
\renewcommand{\arraystretch}{1.08}

\caption{Consistency of method rankings across LLM judges,
measured by pairwise Spearman correlations.}
\label{tab:judge_ranking}

\begin{tabular}{lccc}
\toprule
\textbf{Judge} & Qwen & DeepSeek & Hy \\
\midrule
Qwen & 1.000 & 0.927 & 0.967 \\
DeepSeek & 0.927 & 1.000 & 0.985 \\
Hy & 0.967 & 0.985 & 1.000 \\
\bottomrule
\end{tabular}
\end{table}

%% file: tables/appendix_judge_agreement.tex
\begin{table}[t]
\centering
\small
\setlength{\tabcolsep}{5pt}
\renewcommand{\arraystretch}{1.08}

\caption{Sample-level agreement between LLM judges across ten
methods evaluated on identical test samples.}
\label{tab:judge_decision_agreement}

\begin{tabular}{@{}lcc@{}}
\toprule
\textbf{Judge pair} & \textbf{Raw agreement (\%)} & \textbf{Cohen's $\kappa$} \\
\midrule
Qwen--DeepSeek & 95.3 & 0.902 \\
Qwen--Hy & 96.4 & 0.924 \\
DeepSeek--Hy & 95.5 & 0.906 \\
\bottomrule
\end{tabular}
\end{table}

%% file: tables/appendix_design_rationale.tex
\begin{table}[t]
\centering

\caption{Comparison of selected design mechanisms in SPIRE
and closely related methods.
Scale-specific conditions correspond to different visual scales
or spatial granularities.
Spatial-prior supervision directly supervises guidance maps
before mask decoding; granularity-specific supervision assigns
distinct granularity targets to different language representations.
Paired attention modulation uses each spatial map to regulate
its corresponding semantic condition.
Feedback to the MLLM excludes updates confined to the
segmentation decoder.
Feedback for mask and answer supports both completion of the
same ongoing mask and answer generation.
$\checkmark$ and $\times$ indicate the presence or absence
of each specified mechanism.}
\label{tab:design_comparison}

\small
\setlength{\tabcolsep}{5pt}
\renewcommand{\arraystretch}{1.15}

\adjustbox{max width=\linewidth}{
\begin{tabular}{@{}l*{6}{c}@{}}
\toprule

\multicolumn{1}{c}{
    \multirow[c]{2}{*}[-0.5ex]{\textbf{Method}}
}
& \multicolumn{3}{c}{
    \shortstack{\textbf{Multi-Granularity}\\
                \textbf{Spatial Reasoning}}}
& \multicolumn{1}{c}{
    \shortstack{\textbf{Mask-Guided}\\
                \textbf{Attention Injection}}}
& \multicolumn{2}{c}{
    \shortstack{\textbf{Reciprocal Vision--Language}\\
                \textbf{Exchange}}} \\

\cmidrule(lr){2-4}
\cmidrule(lr){5-5}
\cmidrule(lr){6-7}

& \shortstack{Scale-specific\\language conditions}
& \shortstack{Spatial-prior\\supervision}
& \shortstack{Granularity-specific\\spatial supervision}
& \shortstack{Paired map--condition\\attention modulation}
& \shortstack{Segmentation\\feedback to MLLM}
& \shortstack{Feedback for\\mask and answer} \\

\midrule

PixelLM~\cite{pixellm}
& $\checkmark$ & $\times$ & $\times$
& $\times$ & $\times$ & $\times$ \\

CoPRS~\cite{coprs}
& $\times$ & $\checkmark$ & $\times$
& $\times$ & $\times$ & $\times$ \\

CR-Seg~\cite{crseg}
& $\times$ & $\checkmark$ & $\times$
& $\times$ & $\times$ & $\times$ \\

C2Seg~\cite{c2seg}
& $\checkmark$ & $\times$ & $\times$
& $\times$ & $\times$ & $\times$ \\

FlowSeg~\cite{flowseg}
& $\times$ & $\times$ & $\times$
& $\times$ & $\times$ & $\times$ \\

LIRA~\cite{lira}
& $\times$ & $\times$ & $\times$
& $\times$ & $\checkmark$ & $\times$ \\

SegLLM~\cite{segllm}
& $\times$ & $\times$ & $\times$
& $\times$ & $\checkmark$ & $\times$ \\

MediRound~\cite{mediround}
& $\times$ & $\times$ & $\times$
& $\times$ & $\checkmark$ & $\times$ \\

\midrule

\rowcolor{oursbg}
\textbf{SPIRE (Ours)}
& $\checkmark$ & $\checkmark$ & $\checkmark$
& $\checkmark$ & $\checkmark$ & $\checkmark$ \\

\bottomrule
\end{tabular}
}

\end{table}

%% file: tables/appendix_ablation_all_segmentation.tex
\begin{table}[t]
\centering
\caption{Segmentation ablation results of SPIRE across six
PosMed modalities. Overall results are sample-weighted.}
\label{tab:appendix_ablation_segmentation}

\label{tab:factorial_segmentation}
\label{tab:spatial_scales_segmentation}
\label{tab:global_conditions_segmentation}
\label{tab:reciprocal_exchange_layers_segmentation}
\label{tab:injection_stages_segmentation}
\label{tab:hidden_states_segmentation}
\label{tab:segmentation_backbone_segmentation}
\label{tab:multistep_segmentation}

\small
\setlength{\tabcolsep}{3pt}
\renewcommand{\arraystretch}{1.1}
\adjustbox{max width=\linewidth}{
\begin{tabular}{@{}l*{14}{c}@{}}
\toprule
\multicolumn{1}{c}{\multirow{2}{*}[-0.5ex]{\textbf{Setting}}}
& \multicolumn{2}{c}{\shortstack{Breast\\Ultrasound}}
& \multicolumn{2}{c}{\shortstack{Brain\\MRI}}
& \multicolumn{2}{c}{\shortstack{Lung\\CT}}
& \multicolumn{2}{c}{\shortstack{Lung\\X-ray}}
& \multicolumn{2}{c}{\shortstack{Polyp\\Endoscopy}}
& \multicolumn{2}{c}{\shortstack{Skin\\Image}}
& \multicolumn{2}{c}{Overall} \\
\cmidrule(lr){2-3} \cmidrule(lr){4-5}
\cmidrule(lr){6-7} \cmidrule(lr){8-9}
\cmidrule(lr){10-11} \cmidrule(lr){12-13} \cmidrule(lr){14-15}
& \textbf{mDice} $\uparrow$ & \textbf{mIoU} $\uparrow$ & \textbf{mDice} $\uparrow$ & \textbf{mIoU} $\uparrow$ & \textbf{mDice} $\uparrow$ & \textbf{mIoU} $\uparrow$ & \textbf{mDice} $\uparrow$ & \textbf{mIoU} $\uparrow$ & \textbf{mDice} $\uparrow$ & \textbf{mIoU} $\uparrow$ & \textbf{mDice} $\uparrow$ & \textbf{mIoU} $\uparrow$ & \textbf{mDice} $\uparrow$ & \textbf{mIoU} $\uparrow$ \\
\midrule
\multicolumn{15}{@{}c@{}}{\textit{(i) Module Combination Ablation}} \\
\addlinespace[2pt]
Reas.($\times$)\,Inj.($\times$)\,Exch.($\times$)
& \textbf{0.861} & \underline{0.782} & 0.849 & 0.766 & 0.966 & 0.945 & 0.975 & 0.959 & 0.783 & 0.726 & 0.919 & 0.865 & 0.915 & 0.876 \\

Reas.($\checkmark$)\,Inj.($\times$)\,Exch.($\times$)
& 0.851 & 0.775 & 0.843 & 0.762 & 0.971 & 0.949 & 0.979 & 0.963 & 0.786 & 0.729 & 0.921 & 0.866 & 0.917 & 0.879 \\

Reas.($\times$)\,Inj.($\checkmark$)\,Exch.($\times$)
& 0.837 & 0.756 & 0.853 & 0.770 & 0.967 & 0.946 & 0.976 & 0.960 & 0.800 & 0.738 & 0.916 & 0.862 & 0.918 & 0.879 \\

Reas.($\times$)\,Inj.($\times$)\,Exch.($\checkmark$)
& 0.851 & 0.775 & 0.826 & 0.742 & \underline{0.974} & \underline{0.954} & 0.981 & 0.963 & 0.788 & 0.728 & \underline{0.929} & 0.874 & 0.918 & 0.879 \\

Reas.($\checkmark$)\,Inj.($\checkmark$)\,Exch.($\times$)
& 0.853 & 0.774 & 0.844 & 0.756 & 0.973 & 0.952 & 0.981 & 0.963 & 0.798 & 0.735 & 0.928 & 0.874 & 0.921 & 0.881 \\

Reas.($\checkmark$)\,Inj.($\times$)\,Exch.($\checkmark$)
& \underline{0.860} & 0.779 & 0.852 & 0.768 & 0.973 & 0.951 & 0.982 & 0.966 & \textbf{0.802} & \textbf{0.744} & 0.924 & 0.867 & 0.923 & \underline{0.884} \\

Reas.($\times$)\,Inj.($\checkmark$)\,Exch.($\checkmark$)
& 0.857 & 0.779 & 0.848 & 0.763 & 0.973 & 0.952 & 0.982 & 0.965 & 0.791 & 0.724 & 0.926 & 0.873 & 0.921 & 0.880 \\
\midrule
\multicolumn{15}{@{}c@{}}{\textit{(ii) Spatial Supervision Scales}} \\
\addlinespace[2pt]
Coarser Supervision & 0.838 & 0.755 & 0.848 & 0.764 & \textbf{0.975} & \textbf{0.955} & \underline{0.983} & \underline{0.967} & 0.794 & 0.731 & 0.928 & 0.874 & 0.922 & 0.883 \\
Finer Supervision & 0.819 & 0.733 & 0.851 & 0.767 & \underline{0.974} & \underline{0.954} & \underline{0.983} & \underline{0.967} & \underline{0.801} & 0.737 & 0.926 & 0.872 & 0.923 & 0.883 \\
\midrule
\multicolumn{15}{@{}c@{}}{\textit{(iii) Global Context Conditioning}} \\
\addlinespace[2pt]
W/O Global Tokens & 0.839 & 0.757 & 0.854 & 0.772 & 0.972 & 0.952 & 0.981 & 0.966 & \underline{0.801} & \underline{0.741} & 0.924 & 0.870 & 0.923 & \underline{0.884} \\
\midrule
\multicolumn{15}{@{}c@{}}{\textit{(iv) Layer of Reciprocal Exchange}} \\
\addlinespace[2pt]
Exchange Depth 1 & 0.816 & 0.735 & 0.850 & 0.767 & \textbf{0.975} & \underline{0.954} & \underline{0.983} & \textbf{0.968} & 0.791 & 0.731 & \textbf{0.931} & \textbf{0.878} & 0.921 & 0.883 \\
Exchange Depth 2 & 0.838 & 0.753 & 0.854 & 0.771 & \textbf{0.975} & \underline{0.954} & \underline{0.983} & \underline{0.967} & 0.792 & 0.727 & 0.926 & 0.872 & 0.922 & 0.883 \\
Exchange Depth 3 & 0.826 & 0.743 & 0.856 & 0.772 & 0.971 & 0.950 & 0.982 & 0.966 & \underline{0.801} & 0.737 & 0.924 & 0.869 & 0.922 & 0.882 \\
\midrule
\multicolumn{15}{@{}c@{}}{\textit{(v) Layer of Mask-Guided Attention Injection}} \\
\addlinespace[2pt]
Encoder Only & 0.828 & 0.747 & 0.845 & 0.763 & 0.973 & 0.951 & \underline{0.983} & \textbf{0.968} & 0.798 & 0.736 & \underline{0.929} & 0.876 & 0.921 & 0.882 \\
Decoder Only & 0.833 & 0.753 & \underline{0.860} & \underline{0.776} & 0.965 & 0.941 & \underline{0.983} & \textbf{0.968} & 0.797 & 0.732 & 0.925 & 0.871 & 0.920 & 0.879 \\
\midrule
\multicolumn{15}{@{}c@{}}{\textit{(vi) Number of Hidden States}} \\
\addlinespace[2pt]
$K=1$ & 0.824 & 0.749 & 0.841 & 0.760 & \textbf{0.975} & \textbf{0.955} & \textbf{0.984} & \textbf{0.968} & 0.784 & 0.725 & 0.925 & 0.871 & 0.919 & 0.881 \\
$K=2$ & 0.858 & \textbf{0.783} & \textbf{0.861} & \textbf{0.779} & \textbf{0.975} & \textbf{0.955} & \underline{0.983} & 0.966 & \underline{0.801} & 0.737 & \underline{0.929} & \underline{0.877} & \textbf{0.925} & \textbf{0.887} \\
$K=4$ & 0.827 & 0.744 & 0.848 & 0.765 & 0.973 & 0.952 & \underline{0.983} & \underline{0.967} & 0.792 & 0.727 & 0.925 & 0.871 & 0.920 & 0.881 \\
$K=5$ & 0.821 & 0.738 & 0.850 & 0.765 & \textbf{0.975} & \underline{0.954} & \underline{0.983} & \textbf{0.968} & 0.792 & 0.729 & 0.926 & 0.872 & 0.921 & 0.882 \\
$K=6$ & 0.832 & 0.747 & 0.848 & 0.766 & \textbf{0.975} & \underline{0.954} & \underline{0.983} & \textbf{0.968} & 0.794 & 0.729 & 0.925 & 0.871 & 0.921 & 0.882 \\
\midrule
\multicolumn{15}{@{}c@{}}{\textit{(vii) Segmentation Backbone}} \\
\addlinespace[2pt]
SAM-Based Backend & 0.815 & 0.727 & 0.838 & 0.748 & 0.973 & 0.951 & 0.980 & 0.962 & 0.773 & 0.696 & 0.919 & 0.860 & 0.914 & 0.870 \\
\midrule
\multicolumn{15}{@{}c@{}}{\textit{(viii) One-Step vs. Multi-Step}} \\
\addlinespace[2pt]
Multi-Step & 0.503 & 0.382 & 0.394 & 0.287 & 0.900 & 0.831 & 0.950 & 0.909 & 0.535 & 0.422 & 0.732 & 0.612 & 0.759 & 0.678 \\
\midrule
\rowcolor{oursbg}
\textbf{SPIRE (Full)} & 0.840 & 0.762 & 0.849 & 0.766 & \textbf{0.975} & \textbf{0.955} & \textbf{0.984} & \textbf{0.968} & \textbf{0.802} & 0.737 & 0.926 & 0.871 & \underline{0.924} & \underline{0.884} \\
\bottomrule
\end{tabular}
}

\end{table}

%% file: tables/appendix_ablation_all_prscore.tex
\begin{table}[t]
\centering
\caption{PRScore ablation results of SPIRE across six
PosMed modalities. Overall results are sample-weighted.}
\label{tab:appendix_ablation_prscore}

\label{tab:factorial_prscore}
\label{tab:spatial_scales_prscore}
\label{tab:global_conditions_prscore}
\label{tab:reciprocal_exchange_layers_prscore}
\label{tab:injection_stages_prscore}
\label{tab:hidden_states_prscore}
\label{tab:segmentation_backbone_prscore}
\label{tab:multistep_prscore}

\small
\setlength{\tabcolsep}{3pt}
\renewcommand{\arraystretch}{1.1}
\adjustbox{max width=\linewidth}{
\begin{tabular}{@{}l*{7}{c}@{}}
\toprule
\multicolumn{1}{c}{\multirow{2}{*}[-0.5ex]{\textbf{Setting}}}
& \shortstack{Breast\\Ultrasound}
& \shortstack{Brain\\MRI}
& \shortstack{Lung\\CT}
& \shortstack{Lung\\X-ray}
& \shortstack{Polyp\\Endoscopy}
& \shortstack{Skin\\Image}
& Overall \\
\cmidrule(lr){2-2} \cmidrule(lr){3-3} \cmidrule(lr){4-4}
\cmidrule(lr){5-5} \cmidrule(lr){6-6} \cmidrule(lr){7-7} \cmidrule(lr){8-8}
& \textbf{PRScore} $\uparrow$ & \textbf{PRScore} $\uparrow$ & \textbf{PRScore} $\uparrow$ & \textbf{PRScore} $\uparrow$ & \textbf{PRScore} $\uparrow$ & \textbf{PRScore} $\uparrow$ & \textbf{PRScore} $\uparrow$ \\
\midrule
\multicolumn{8}{@{}c@{}}{\textit{(i) Module Combination Ablation}} \\
\addlinespace[2pt]
Reas.($\times$)\,Inj.($\times$)\,Exch.($\times$)
 & 0.895 & 0.804 & 0.937 & \underline{0.957} & 0.816 & \underline{0.883} & 0.898 \\
Reas.($\checkmark$)\,Inj.($\times$)\,Exch.($\times$)
 & 0.895 & 0.801 & 0.937 & \underline{0.957} & 0.813 & 0.881 & 0.897 \\
Reas.($\times$)\,Inj.($\checkmark$)\,Exch.($\times$)
 & 0.892 & 0.804 & 0.937 & \underline{0.957} & 0.822 & 0.881 & 0.898 \\
Reas.($\times$)\,Inj.($\times$)\,Exch.($\checkmark$)
 & 0.910 & 0.896 & 0.937 & \underline{0.957} & 0.857 & 0.881 & 0.917 \\
Reas.($\checkmark$)\,Inj.($\checkmark$)\,Exch.($\times$)
 & 0.889 & 0.790 & 0.937 & \underline{0.957} & 0.814 & 0.872 & 0.895 \\
Reas.($\checkmark$)\,Inj.($\times$)\,Exch.($\checkmark$)
 & 0.899 & 0.899 & 0.937 & \textbf{0.958} & 0.868 & 0.878 & 0.919 \\
Reas.($\times$)\,Inj.($\checkmark$)\,Exch.($\checkmark$)
 & 0.890 & 0.868 & 0.937 & \underline{0.957} & 0.859 & 0.877 & 0.913 \\
\midrule
\multicolumn{8}{@{}c@{}}{\textit{(ii) Spatial Supervision Scales}} \\
\addlinespace[2pt]
Coarser Supervision & \underline{0.911} & 0.896 & \underline{0.938} & \underline{0.957} & 0.869 & 0.881 & 0.920 \\
Finer Supervision & 0.904 & 0.903 & 0.937 & \underline{0.957} & 0.874 & 0.880 & \underline{0.921} \\
\midrule
\multicolumn{8}{@{}c@{}}{\textit{(iii) Global Context Conditioning}} \\
\addlinespace[2pt]
W/O Global Tokens & \underline{0.911} & 0.904 & 0.936 & \underline{0.957} & 0.874 & 0.882 & \underline{0.921} \\
\midrule
\multicolumn{8}{@{}c@{}}{\textit{(iv) Layer of Reciprocal Exchange}} \\
\addlinespace[2pt]
Exchange Depth 1 & 0.890 & 0.833 & 0.934 & \textbf{0.958} & 0.825 & 0.877 & 0.901 \\
Exchange Depth 2 & 0.896 & 0.890 & \underline{0.938} & \underline{0.957} & 0.850 & 0.881 & 0.915 \\
Exchange Depth 3 & 0.910 & \underline{0.905} & 0.937 & \underline{0.957} & \underline{0.876} & 0.880 & \underline{0.921} \\
\midrule
\multicolumn{8}{@{}c@{}}{\textit{(v) Layer of Mask-Guided Attention Injection}} \\
\addlinespace[2pt]
Encoder Only & \textbf{0.912} & 0.904 & 0.936 & \underline{0.957} & 0.872 & 0.880 & 0.920 \\
Decoder Only & 0.906 & 0.888 & 0.935 & \textbf{0.958} & 0.861 & 0.878 & 0.915 \\
\midrule
\multicolumn{8}{@{}c@{}}{\textit{(vi) Number of Hidden States}} \\
\addlinespace[2pt]
$K=1$ & 0.883 & 0.892 & \underline{0.938} & \underline{0.957} & 0.864 & \textbf{0.884} & 0.918 \\
$K=2$ & 0.895 & 0.899 & \underline{0.938} & \textbf{0.958} & 0.869 & 0.877 & 0.919 \\
$K=4$ & 0.901 & 0.896 & \underline{0.938} & \underline{0.957} & 0.864 & \textbf{0.884} & 0.919 \\
$K=5$ & \underline{0.911} & \textbf{0.906} & 0.936 & \textbf{0.958} & 0.874 & 0.881 & \underline{0.921} \\
$K=6$ & 0.905 & 0.892 & \underline{0.938} & \underline{0.957} & \underline{0.876} & 0.877 & 0.920 \\
\midrule
\multicolumn{8}{@{}c@{}}{\textit{(vii) Segmentation Backbone}} \\
\addlinespace[2pt]
SAM-Based Backend & 0.892 & 0.807 & 0.937 & \underline{0.957} & 0.837 & 0.880 & 0.901 \\
\midrule
\multicolumn{8}{@{}c@{}}{\textit{(viii) One-Step vs. Multi-Step}} \\
\addlinespace[2pt]
Multi-Step & 0.876 & 0.826 & 0.934 & 0.955 & 0.856 & 0.875 & 0.905 \\
\midrule
\rowcolor{oursbg}
\textbf{SPIRE (Full)} & 0.909 & 0.903 & \textbf{0.939} & \underline{0.957} & \textbf{0.886} & \underline{0.883} & \textbf{0.924} \\
\bottomrule
\end{tabular}
}

\end{table}

%% file: tables/appendix_ablation_all_acc.tex
\begin{table}[t]
\centering
\caption{Positional-answer accuracy (ACC) of SPIRE ablations
across six PosMed modalities, evaluated using Qwen3.8-Flash.
Overall results are sample-weighted.}
\label{tab:appendix_ablation_acc}

\label{tab:factorial_acc}
\label{tab:spatial_scales_acc}
\label{tab:global_conditions_acc}
\label{tab:reciprocal_exchange_layers_acc}
\label{tab:injection_stages_acc}
\label{tab:hidden_states_acc}
\label{tab:segmentation_backbone_acc}
\label{tab:multistep_acc}

\small
\setlength{\tabcolsep}{3pt}
\renewcommand{\arraystretch}{1.1}
\adjustbox{max width=\linewidth}{
\begin{tabular}{@{}l*{7}{c}@{}}
\toprule
\multicolumn{1}{c}{\multirow{2}{*}[-0.5ex]{\textbf{Setting}}}
& \shortstack{Breast\\Ultrasound}
& \shortstack{Brain\\MRI}
& \shortstack{Lung\\CT}
& \shortstack{Lung\\X-ray}
& \shortstack{Polyp\\Endoscopy}
& \shortstack{Skin\\Image}
& Overall \\
\cmidrule(lr){2-2} \cmidrule(lr){3-3} \cmidrule(lr){4-4}
\cmidrule(lr){5-5} \cmidrule(lr){6-6} \cmidrule(lr){7-7} \cmidrule(lr){8-8}
& \textbf{ACC} $\uparrow$ & \textbf{ACC} $\uparrow$ & \textbf{ACC} $\uparrow$ & \textbf{ACC} $\uparrow$ & \textbf{ACC} $\uparrow$ & \textbf{ACC} $\uparrow$ & \textbf{ACC} $\uparrow$ \\
\midrule
\multicolumn{8}{@{}c@{}}{\textit{(i) Module Combination Ablation}} \\
\addlinespace[2pt]
Reas.($\times$)\,Inj.($\times$)\,Exch.($\times$)
 & 0.319 & 0.277 & 0.397 & \underline{0.998} & 0.360 & 0.953 & 0.542 \\
Reas.($\checkmark$)\,Inj.($\times$)\,Exch.($\times$)
 & 0.363 & 0.283 & 0.389 & \underline{0.998} & 0.345 & 0.942 & 0.538 \\
Reas.($\times$)\,Inj.($\checkmark$)\,Exch.($\times$)
 & 0.310 & 0.277 & 0.389 & \underline{0.998} & 0.376 & 0.942 & 0.541 \\
Reas.($\times$)\,Inj.($\times$)\,Exch.($\checkmark$)
 & 0.336 & 0.533 & 0.354 & \underline{0.998} & 0.432 & 0.921 & 0.569 \\
Reas.($\checkmark$)\,Inj.($\checkmark$)\,Exch.($\times$)
 & 0.265 & 0.257 & 0.381 & \underline{0.998} & 0.332 & 0.953 & 0.527 \\
Reas.($\checkmark$)\,Inj.($\times$)\,Exch.($\checkmark$)
 & 0.389 & 0.698 & 0.399 & \underline{0.998} & 0.535 & 0.945 & 0.629 \\
Reas.($\times$)\,Inj.($\checkmark$)\,Exch.($\checkmark$)
 & 0.345 & 0.535 & 0.377 & \underline{0.998} & 0.490 & 0.921 & 0.588 \\
\midrule
\multicolumn{8}{@{}c@{}}{\textit{(ii) Spatial Supervision Scales}} \\
\addlinespace[2pt]
Coarser Supervision & 0.513 & 0.727 & 0.452 & 0.997 & 0.565 & 0.950 & 0.661 \\
Finer Supervision & 0.522 & 0.748 & 0.435 & 0.996 & 0.561 & 0.934 & 0.655 \\
\midrule
\multicolumn{8}{@{}c@{}}{\textit{(iii) Global Context Conditioning}} \\
\addlinespace[2pt]
W/O Global Tokens & 0.522 & \textbf{0.810} & 0.408 & \underline{0.998} & \underline{0.615} & 0.953 & \underline{0.664} \\
\midrule
\multicolumn{8}{@{}c@{}}{\textit{(iv) Layer of Reciprocal Exchange}} \\
\addlinespace[2pt]
Exchange Depth 1 & 0.248 & 0.445 & 0.383 & \underline{0.998} & 0.373 & 0.923 & 0.557 \\
Exchange Depth 2 & 0.381 & 0.682 & 0.432 & \underline{0.998} & 0.446 & 0.926 & 0.622 \\
Exchange Depth 3 & 0.522 & 0.768 & 0.414 & \underline{0.998} & 0.565 & 0.947 & 0.652 \\
\midrule
\multicolumn{8}{@{}c@{}}{\textit{(v) Layer of Mask-Guided Attention Injection}} \\
\addlinespace[2pt]
Encoder Only & 0.549 & \underline{0.787} & 0.422 & \underline{0.998} & 0.595 & 0.934 & 0.662 \\
Decoder Only & 0.496 & 0.697 & 0.383 & \underline{0.998} & 0.531 & 0.939 & 0.624 \\
\midrule
\multicolumn{8}{@{}c@{}}{\textit{(vi) Number of Hidden States}} \\
\addlinespace[2pt]
$K=1$ & 0.354 & 0.703 & 0.432 & \underline{0.998} & 0.580 & 0.934 & 0.648 \\
$K=2$ & 0.389 & 0.697 & 0.443 & \underline{0.998} & 0.595 & 0.953 & 0.656 \\
$K=4$ & 0.469 & 0.740 & \underline{0.459} & \underline{0.998} & 0.535 & 0.945 & 0.659 \\
$K=5$ & \textbf{0.593} & 0.775 & 0.398 & \underline{0.998} & 0.612 & 0.939 & 0.656 \\
$K=6$ & 0.398 & 0.718 & 0.443 & 0.997 & 0.593 & 0.939 & 0.658 \\
\midrule
\multicolumn{8}{@{}c@{}}{\textit{(vii) Segmentation Backbone}} \\
\addlinespace[2pt]
SAM-Based Backend & 0.283 & 0.298 & 0.391 & \underline{0.998} & 0.377 & 0.939 & 0.544 \\
\midrule
\multicolumn{8}{@{}c@{}}{\textit{(viii) One-Step vs. Multi-Step}} \\
\addlinespace[2pt]
Multi-Step & 0.336 & 0.495 & 0.397 & \underline{0.998} & 0.435 & \underline{0.955} & 0.584 \\
\midrule
\rowcolor{oursbg}
\textbf{SPIRE (Full)} & \underline{0.566} & 0.743 & \textbf{0.505} & \textbf{0.999} & \textbf{0.669} & \textbf{0.958} & \textbf{0.704} \\
\bottomrule
\end{tabular}
}

\end{table}

%% file: tables/appendix_random_seed.tex
\begin{figure}[t]
\centering
\begingroup

\def\HMData{
  \HMRow{GD+SAM}           {2.58}{2.42}{NA}  {NA}
  \HMRow{BiomedParse}      {0.25}{0.24}{NA}  {NA}
  \HMRow{LLaVA-Med}        {NA}  {NA}  {NA}  {0.51}
  \HMRow{HuatuoGPT-Vision} {NA}  {NA}  {NA}  {0.48}
  \HMRow{Med-MoE}          {NA}  {NA}  {NA}  {0.42}
  \HMRow{MedVLM-R1}        {NA}  {NA}  {NA}  {0.40}
  \HMRow{LISA-7B}          {0.08}{0.08}{0.04}{0.89}
  \HMRow{LISA-13B}         {0.36}{0.47}{0.03}{0.87}
  \HMRow{PixelLM}          {0.04}{0.05}{0.01}{0.13}
  \HMRow{CG-Reasoner}      {2.23}{2.24}{0.94}{0.06}
  \HMRow[\bfseries]{SPIRE (Ours)}{0.20}{0.23}{0.09}{0.41}
}

\def\HMMinimumMax{2.6}
\def\HMTickStep{0.5}
\definecolor{HMtext}{HTML}{253745}
\definecolor{HMmissing}{HTML}{F0F1F2}
\definecolor{HMmuted}{HTML}{9BA4AC}
\definecolor{HMline}{HTML}{D4DDE3}

\definecolor{HMzero}{HTML}{F3F7F9}
\definecolor{HMone}{HTML}{DCE9EF}
\definecolor{HMtwo}{HTML}{B0CAD7}
\definecolor{HMthree}{HTML}{7DA5B9}
\definecolor{HMfour}{HTML}{426D85}

\def\HMNA{NA}
\def\HMDataMax{0}
\def\HMNRows{0}
\newcommand{\HMScan}[1]{
  \def\HMTmp{#1}
  \ifx\HMTmp\HMNA\else
    \pgfmathsetmacro{\HMDataMax}{max(\HMDataMax,#1)}
  \fi
}
\newcommand{\HMRow}[6][]{
  \HMScan{#3}\HMScan{#4}\HMScan{#5}\HMScan{#6}
  \pgfmathtruncatemacro{\HMNRows}{\HMNRows+1}
}
\HMData

\pgfmathsetmacro{\HMScaleMax}{max(0.1,\HMMinimumMax,\HMDataMax,ceil(10*\HMDataMax-0.001)/10)}

\newcommand{\HMSetColor}[1]{
  \pgfmathsetmacro{\HMNorm}{max(0,min(1,#1))}
  \ifdim\HMNorm pt<0.25pt
    \pgfmathsetmacro{\HMMix}{400*\HMNorm}
    \colorlet{HMcell}{HMone!\HMMix!HMzero}
  \else\ifdim\HMNorm pt<0.5pt
    \pgfmathsetmacro{\HMMix}{400*(\HMNorm-0.25)}
    \colorlet{HMcell}{HMtwo!\HMMix!HMone}
  \else\ifdim\HMNorm pt<0.75pt
    \pgfmathsetmacro{\HMMix}{400*(\HMNorm-0.5)}
    \colorlet{HMcell}{HMthree!\HMMix!HMtwo}
  \else
    \pgfmathsetmacro{\HMMix}{400*(\HMNorm-0.75)}
    \colorlet{HMcell}{HMfour!\HMMix!HMthree}
  \fi\fi\fi
}

\newcommand{\HMCell}[2]{
  \def\HMTmp{#2}
  \ifx\HMTmp\HMNA
    \colorlet{HMcell}{HMmissing}
    \def\HMFontColor{HMmuted}
    \def\HMLabel{\textemdash}
  \else
    \HMSetColor{(#2)/\HMScaleMax}
    \ifdim\HMNorm pt>0.70pt
      \def\HMFontColor{white}
    \else
      \def\HMFontColor{HMtext}
    \fi
    \def\HMLabel{\pgfmathprintnumber[fixed,precision=2,fixed zerofill,assume math mode=true]{#2}}
  \fi
  \path[fill=HMcell,draw=white,line width=0.65pt]
    (#1,-\HMRowIndex) rectangle ({#1+1},{-\HMRowIndex-1});
  \node[text=\HMFontColor] at ({#1+0.5},{-\HMRowIndex-0.5})
    {\HMRowFont\HMLabel};
}

\begin{tikzpicture}[x=1.00cm,y=0.38cm,
    every node/.style={font=\fontsize{7.6}{8.2}\selectfont,text=HMtext}]
\foreach \HMName [count=\HMColumn from 0] in {mDice,mIoU,PRScore,ACC}{
  \node[font=\fontsize{7.2}{8}\selectfont\bfseries]
    at ({\HMColumn+0.5},0.65) {\HMName};
}
\def\HMRowIndex{0}
\renewcommand{\HMRow}[6][]{
  \def\HMRowFont{#1}
  \node[anchor=east,inner sep=0pt]
    at (-0.16,{-\HMRowIndex-0.5}) {#1#2};
  \HMCell{0}{#3}\HMCell{1}{#4}\HMCell{2}{#5}\HMCell{3}{#6}
  \pgfmathtruncatemacro{\HMRowIndex}{\HMRowIndex+1}
}
\HMData
\draw[HMline,line width=0.55pt] (0,-2) -- (4,-2);
\draw[HMline,line width=0.55pt] (0,-6) -- (4,-6);
\draw[HMline,line width=0.55pt] (0,0) rectangle (4,-\HMNRows);

\foreach \HMi in {0,...,119}{
  \HMSetColor{(\HMi+0.5)/120}
  \path[fill=HMcell,draw=none]
    (4.36,{-\HMNRows+\HMNRows*\HMi/120}) rectangle
    (4.56,{-\HMNRows+\HMNRows*(\HMi+1)/120});
}
\draw[HMline,line width=0.4pt] (4.36,-\HMNRows) rectangle (4.56,0);
\node[font=\footnotesize,align=center] at (4.63,0.95)
    {SD $\times100$};
\pgfmathtruncatemacro{\HMNTicks}{floor(\HMScaleMax/\HMTickStep)}
\foreach \HMi in {0,...,\HMNTicks}{
  \pgfmathsetmacro{\HMTick}{\HMi*\HMTickStep}
  \pgfmathsetmacro{\HMTickY}{-\HMNRows+\HMNRows*\HMTick/\HMScaleMax}
  \draw[HMmuted,line width=0.4pt] (4.56,\HMTickY) -- (4.63,\HMTickY);
  \node[anchor=west,font=\fontsize{6.6}{7}\selectfont,inner sep=1pt]
    at (4.66,\HMTickY)
    {\pgfmathprintnumber[fixed,precision=1,fixed zerofill]{\HMTick}};
}
\end{tikzpicture}
\endgroup
\caption{Training-seed variability on PosMed, measured by the sample standard deviation of sample-weighted test scores across independent training runs. Displayed values represent the standard deviation (SD) multiplied by 100.}
\label{fig:multiseed_sd_heatmap}
\end{figure}
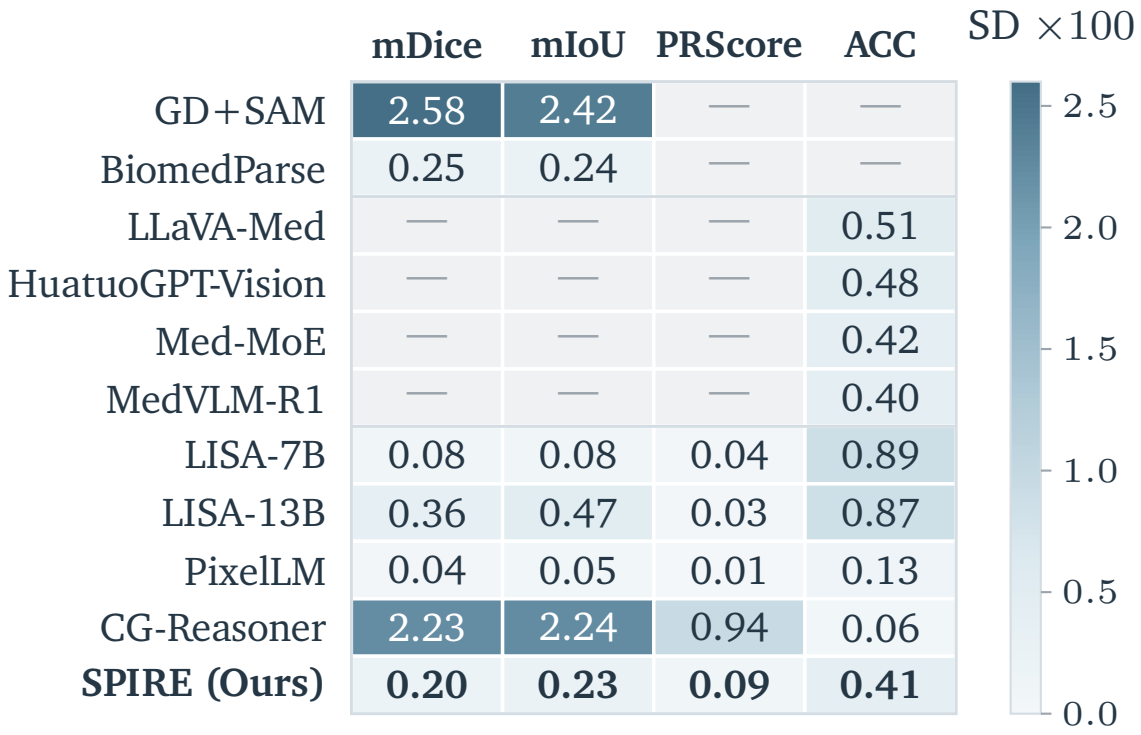

%% file: tables/appendix/appendix_external_dataset.tex
\begin{table}[t]
\centering

\caption{Composition of the additional dataset, spanning five
organs and two imaging modalities (CT and MRI).}
\label{tab:additional_dataset}

\small
\setlength{\tabcolsep}{4pt}
\renewcommand{\arraystretch}{1.1}

\adjustbox{max width=\linewidth}{
\begin{tabular}{@{}lllrrr@{}}
\toprule
\textbf{Organ / target}
& \textbf{Modality}
& \textbf{Source}
& \textbf{Train}
& \textbf{Val}
& \textbf{Test} \\
\midrule

Left atrium
& MRI & Med-ReasonSeg~\cite{limaroon2026medfuseseg} & 807 & 90 & 248 \\

Pancreas
& CT & Med-ReasonSeg~\cite{limaroon2026medfuseseg} & 966 & 105 & 262 \\

Spleen
& CT & Med-ReasonSeg~\cite{limaroon2026medfuseseg} & 692 & 77 & 196 \\

Liver
& CT & CHAOS~\cite{kavur2021chaos}, 3D-IRCADb~\cite{soler2010ircadb} & 3,036 & 551 & 756 \\

Liver
& MRI & CHAOS~\cite{kavur2021chaos} & 884 & 133 & 240 \\

Prostate
& T2 MRI & MSD~\cite{antonelli2022medicaldecathlon} & 543 & 58 & 134 \\

\midrule
\textbf{Total}
& & & \textbf{6,928} & \textbf{1,014} & \textbf{1,836} \\
\bottomrule
\end{tabular}
}

\end{table}

%% file: tables/appendix/appendix_external_dataset_seg.tex
\begin{table}[t]
\centering
\caption{Segmentation performance on the additional dataset across six target--modality groups.
We report mDice and mIoU on a 0--1 scale; higher values indicate better performance.
Overall is weighted by the number of test samples. GD+SAM denotes GroundingDINO + SAM-Med2D.}
\label{tab:external_selected_segmentation}

\small
\setlength{\tabcolsep}{4pt}
\renewcommand{\arraystretch}{1.1}
\adjustbox{max width=\linewidth}{
\begin{tabular}{@{}l*{14}{c}@{}}
\toprule
\multicolumn{1}{c}{\multirow{2}{*}[-0.5ex]{\textbf{Method}}}
& \multicolumn{2}{c}{\shortstack{Left atrium\\MRI}} & \multicolumn{2}{c}{\shortstack{Pancreas\\CT}} & \multicolumn{2}{c}{\shortstack{Spleen\\CT}} & \multicolumn{2}{c}{\shortstack{Liver\\CT}} & \multicolumn{2}{c}{\shortstack{Liver\\MRI}} & \multicolumn{2}{c}{\shortstack{Prostate\\T2 MRI}} & \multicolumn{2}{c}{\shortstack{Overall}} \\
\cmidrule(lr){2-3} \cmidrule(lr){4-5} \cmidrule(lr){6-7} \cmidrule(lr){8-9} \cmidrule(lr){10-11} \cmidrule(lr){12-13} \cmidrule(lr){14-15}
& \textbf{mDice} $\uparrow$ & \textbf{mIoU} $\uparrow$ & \textbf{mDice} $\uparrow$ & \textbf{mIoU} $\uparrow$ & \textbf{mDice} $\uparrow$ & \textbf{mIoU} $\uparrow$ & \textbf{mDice} $\uparrow$ & \textbf{mIoU} $\uparrow$ & \textbf{mDice} $\uparrow$ & \textbf{mIoU} $\uparrow$ & \textbf{mDice} $\uparrow$ & \textbf{mIoU} $\uparrow$ & \textbf{mDice} $\uparrow$ & \textbf{mIoU} $\uparrow$ \\
\midrule
GD+SAM~\cite{groundingdino,sammed2d} & 0.792 & 0.715 & 0.616 & 0.505 & 0.940 & 0.900 & 0.901 & 0.860 & 0.903 & \underline{0.847} & 0.740 & 0.630 & 0.838 & 0.776 \\
BiomedParse~\cite{biomedparse} & \underline{0.883} & \textbf{0.810} & \textbf{0.784} & \textbf{0.676} & \underline{0.958} & \underline{0.923} & \underline{0.944} & \underline{0.902} & 0.902 & 0.836 & \textbf{0.824} & \textbf{0.721} & \underline{0.900} & \underline{0.838} \\
LISA-7B~\cite{lisa} & 0.817 & 0.721 & 0.642 & 0.515 & 0.954 & 0.914 & 0.921 & 0.868 & 0.893 & 0.826 & 0.725 & 0.604 & 0.853 & 0.778 \\
LISA-13B~\cite{lisa} & 0.832 & 0.742 & 0.668 & 0.537 & 0.935 & 0.895 & 0.916 & 0.863 & 0.888 & 0.822 & 0.746 & 0.628 & 0.855 & 0.781 \\
PixelLM~\cite{pixellm} & 0.827 & 0.720 & 0.677 & 0.535 & 0.942 & 0.893 & 0.941 & 0.895 & \underline{0.911} & 0.844 & 0.776 & 0.653 & 0.872 & 0.795 \\
PRS-Med~\cite{prsmed} & 0.743 & 0.627 & 0.202 & 0.151 & 0.683 & 0.618 & 0.845 & 0.776 & 0.663 & 0.574 & 0.0754 & 0.0474 & 0.642 & 0.570 \\
CG-Reasoner~\cite{cgreasoner} & 0.771 & 0.672 & 0.432 & 0.317 & 0.877 & 0.800 & 0.858 & 0.779 & 0.855 & 0.762 & 0.199 & 0.128 & 0.739 & 0.651 \\
\midrule
\rowcolor{oursbg}
\textbf{SPIRE (Ours)} & \textbf{0.887} & \underline{0.807} & \underline{0.730} & \underline{0.603} & \textbf{0.965} & \textbf{0.935} & \textbf{0.957} & \textbf{0.923} & \textbf{0.931} & \textbf{0.877} & \underline{0.804} & \underline{0.695} & \textbf{0.902} & \textbf{0.840} \\
\bottomrule
\end{tabular}
}

\end{table}

%% file: tables/appendix/appendix_external_dataset_prscore.tex
\begin{table}[t]
\centering
\caption{Mask--text spatial consistency on the additional dataset across six target--modality groups.
We report PRScore on a 0--1 scale; higher values indicate better performance.
Overall is weighted by the number of test samples.}
\label{tab:external_selected_prscore}

\small
\setlength{\tabcolsep}{4pt}
\renewcommand{\arraystretch}{1.1}
\adjustbox{max width=\linewidth}{
\begin{tabular}{@{}l*{7}{c}@{}}
\toprule
\multicolumn{1}{c}{\multirow{2}{*}[-0.5ex]{\textbf{Method}}}
& \shortstack{Left atrium\\MRI} & \shortstack{Pancreas\\CT} & \shortstack{Spleen\\CT} & \shortstack{Liver\\CT} & \shortstack{Liver\\MRI} & \shortstack{Prostate\\T2 MRI} & \shortstack{Overall} \\
\cmidrule(lr){2-2} \cmidrule(lr){3-3} \cmidrule(lr){4-4} \cmidrule(lr){5-5} \cmidrule(lr){6-6} \cmidrule(lr){7-7} \cmidrule(lr){8-8}
& \textbf{PRScore} $\uparrow$ & \textbf{PRScore} $\uparrow$ & \textbf{PRScore} $\uparrow$ & \textbf{PRScore} $\uparrow$ & \textbf{PRScore} $\uparrow$ & \textbf{PRScore} $\uparrow$ & \textbf{PRScore} $\uparrow$ \\
\midrule
LISA-7B~\cite{lisa} & 0.945 & 0.834 & 0.901 & 0.865 & 0.854 & 0.901 & 0.877 \\
LISA-13B~\cite{lisa} & 0.938 & 0.839 & 0.911 & 0.872 & 0.861 & 0.907 & 0.881 \\
PixelLM~\cite{pixellm} & \underline{0.955} & \underline{0.862} & \underline{0.922} & \underline{0.905} & \textbf{0.883} & \textbf{0.937} & \underline{0.907} \\
PRS-Med~\cite{prsmed} & 0.908 & 0.737 & 0.740 & 0.814 & 0.810 & 0.726 & 0.801 \\
CG-Reasoner~\cite{cgreasoner} & 0.907 & 0.827 & 0.767 & 0.859 & 0.867 & 0.833 & 0.850 \\
\midrule
\rowcolor{oursbg}
\textbf{SPIRE (Ours)} & \textbf{0.956} & \textbf{0.870} & \textbf{0.927} & \textbf{0.921} & \underline{0.882} & \underline{0.935} & \textbf{0.915} \\
\bottomrule
\end{tabular}
}

\end{table}

%% file: tables/appendix/appendix_external_dataset_acc.tex
\begin{table}[t]
\centering
\caption{Positional answer accuracy on the additional dataset across six target--modality groups.
We report ACC evaluated by Qwen3.8-Flash on a 0--1 scale; higher values indicate better performance.
Overall is weighted by the number of test samples.}
\label{tab:external_selected_acc}

\small
\setlength{\tabcolsep}{4pt}
\renewcommand{\arraystretch}{1.1}
\adjustbox{max width=\linewidth}{
\begin{tabular}{@{}l*{7}{c}@{}}
\toprule
\multicolumn{1}{c}{\multirow{2}{*}[-0.5ex]{\textbf{Method}}}
& \shortstack{Left atrium\\MRI} & \shortstack{Pancreas\\CT} & \shortstack{Spleen\\CT} & \shortstack{Liver\\CT} & \shortstack{Liver\\MRI} & \shortstack{Prostate\\T2 MRI} & \shortstack{Overall} \\
\cmidrule(lr){2-2} \cmidrule(lr){3-3} \cmidrule(lr){4-4} \cmidrule(lr){5-5} \cmidrule(lr){6-6} \cmidrule(lr){7-7} \cmidrule(lr){8-8}
& \textbf{ACC} $\uparrow$ & \textbf{ACC} $\uparrow$ & \textbf{ACC} $\uparrow$ & \textbf{ACC} $\uparrow$ & \textbf{ACC} $\uparrow$ & \textbf{ACC} $\uparrow$ & \textbf{ACC} $\uparrow$ \\
\midrule
LLaVA-Med~\cite{llavamed} & 0.540 & 0.645 & 0.980 & 0.770 & 0.713 & 0.724 & 0.733 \\
HuatuoGPT-Vision~\cite{huatuogptvision} & 0.710 & 0.645 & 0.980 & \underline{0.803} & 0.746 & \textbf{0.828} & \underline{0.781} \\
Med-MoE~\cite{medmoe} & 0.597 & 0.622 & \textbf{1.00} & 0.765 & 0.683 & \textbf{0.828} & 0.741 \\
MedVLM-R1~\cite{medvlmr1} & 0.702 & 0.511 & \textbf{1.00} & 0.726 & 0.596 & 0.724 & 0.704 \\
LISA-7B~\cite{lisa} & 0.718 & \underline{0.660} & 0.959 & 0.774 & \underline{0.754} & 0.694 & 0.761 \\
LISA-13B~\cite{lisa} & 0.714 & 0.634 & \textbf{1.00} & 0.759 & 0.742 & 0.709 & 0.755 \\
PixelLM~\cite{pixellm} & \underline{0.722} & 0.626 & \underline{0.985} & 0.750 & 0.713 & 0.769 & 0.750 \\
PRS-Med~\cite{prsmed} & 0.625 & 0.550 & 0.954 & 0.769 & 0.738 & \underline{0.821} & 0.737 \\
CG-Reasoner~\cite{cgreasoner} & 0.484 & 0.302 & 0.388 & 0.401 & 0.458 & 0.806 & 0.434 \\
\midrule
\rowcolor{oursbg}
\textbf{SPIRE (Ours)} & \textbf{0.766} & \textbf{0.733} & \textbf{1.00} & \textbf{0.870} & \textbf{0.767} & 0.784 & \textbf{0.831} \\
\bottomrule
\end{tabular}
}

\end{table}

%% file: figures/external_qualitative_figure.tex
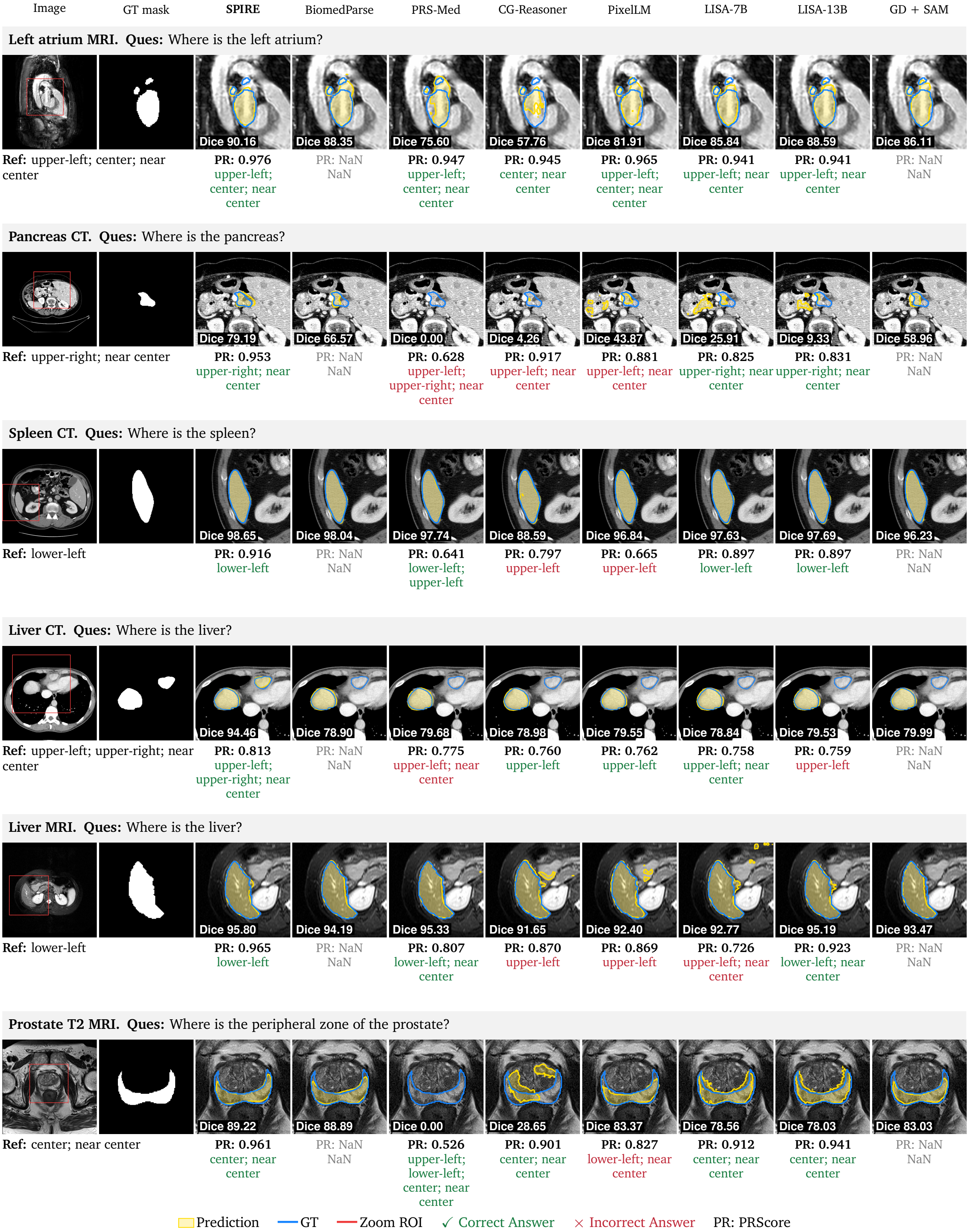
\begin{figure}[p]
\centering
\begingroup
\setlength{\tabcolsep}{0pt}
\renewcommand{\arraystretch}{0}
\edef\QualGap{1.2pt}
\edef\QualWidth{\the\dimexpr(\linewidth-\QualGap*9)/10\relax}
\edef\QualPairWidth{\the\dimexpr\QualWidth+\QualWidth+\QualGap\relax}
\definecolor{QualPred}{HTML}{FFDD00}
\definecolor{QualGT}{HTML}{1684FF}
\definecolor{QualGood}{HTML}{147A3D}
\definecolor{QualBad}{HTML}{BF2838}
\newcommand{\QualPanel}[3]{%
\begin{minipage}[t]{\QualWidth}%
\setlength{\unitlength}{\QualWidth}%
\begin{picture}(1,1)%
\put(0,0){\includegraphics[width=\QualWidth,height=\QualWidth]{figures/external_qualitative6/#1/#2.png}}%
\if\relax\detokenize{#3}\relax\else
\put(.02,.02){\makebox(0,0)[bl]{\setlength{\fboxsep}{.8pt}\colorbox{black}{\textcolor{white}{\sffamily\bfseries\fontsize{6}{6.5}\selectfont Dice #3}}}}%
\fi
\end{picture}%
\end{minipage}%
}
\newcommand{\QualHead}[1]{\begin{minipage}[c][17pt][c]{\QualWidth}\centering\fontsize{6}{7}\selectfont #1\end{minipage}}
\newcommand{\QualMeta}[3]{%
\begin{minipage}[t][34pt][t]{\QualWidth}%
\centering\fontsize{6.2}{7}\selectfont\setlength{\parskip}{0pt}%
\strut\ifnum\pdfstrcmp{#1}{NaN}=0\textcolor{gray}{PR: NaN}\else\textbf{PR: #1}\fi\par
\textcolor{#2}{#3}\par
\end{minipage}%
}
\newcommand{\QualRef}[1]{\begin{minipage}[t][34pt][t]{\QualPairWidth}\raggedright\fontsize{6.5}{7.5}\selectfont\setlength{\parskip}{0pt}\strut\textbf{Ref:} #1\end{minipage}}
\newcommand{\QualCase}[2]{\colorbox{black!5}{\parbox{\dimexpr\linewidth-2\fboxsep\relax}{\fontsize{7}{8}\selectfont\strut\textbf{#1.}\enspace\textbf{Ques:} #2\strut}}}
\begin{tabular}{@{}c@{\hspace{\QualGap}}c@{\hspace{\QualGap}}c@{\hspace{\QualGap}}c@{\hspace{\QualGap}}c@{\hspace{\QualGap}}c@{\hspace{\QualGap}}c@{\hspace{\QualGap}}c@{\hspace{\QualGap}}c@{\hspace{\QualGap}}c@{}}
\QualHead{Image} & \QualHead{GT mask} & \QualHead{\textbf{SPIRE}} & \QualHead{BiomedParse} & \QualHead{PRS-Med} & \QualHead{CG-Reasoner} & \QualHead{PixelLM} & \QualHead{LISA-7B} & \QualHead{LISA-13B} & \QualHead{GD + SAM}\\[2pt]
\multicolumn{10}{@{}l@{}}{\QualCase{Left atrium MRI}{Where is the left atrium?}}\\[2pt]
\QualPanel{64}{image}{} & \QualPanel{64}{gt}{} & \QualPanel{64}{spire}{90.16} & \QualPanel{64}{biomedparse}{88.35} & \QualPanel{64}{prsmed}{75.60} & \QualPanel{64}{cgreasoner}{57.76} & \QualPanel{64}{pixellm}{81.91} & \QualPanel{64}{lisa7b}{85.84} & \QualPanel{64}{lisa13b}{88.59} & \QualPanel{64}{grounded}{86.11}\\[2pt]
\multicolumn{2}{@{}l@{\hspace{\QualGap}}}{\QualRef{upper-left; center; near center}} & \QualMeta{0.976}{QualGood}{upper-left; center; near center} & \QualMeta{NaN}{gray}{NaN} & \QualMeta{0.947}{QualGood}{upper-left; center; near center} & \QualMeta{0.945}{QualGood}{center; near center} & \QualMeta{0.965}{QualGood}{upper-left; center; near center} & \QualMeta{0.941}{QualGood}{upper-left; near center} & \QualMeta{0.941}{QualGood}{upper-left; near center} & \QualMeta{NaN}{gray}{NaN}\\[3pt]
\multicolumn{10}{@{}l@{}}{\QualCase{Pancreas CT}{Where is the pancreas?}}\\[2pt]
\QualPanel{583}{image}{} & \QualPanel{583}{gt}{} & \QualPanel{583}{spire}{79.19} & \QualPanel{583}{biomedparse}{66.57} & \QualPanel{583}{prsmed}{0.00} & \QualPanel{583}{cgreasoner}{4.26} & \QualPanel{583}{pixellm}{43.87} & \QualPanel{583}{lisa7b}{25.91} & \QualPanel{583}{lisa13b}{9.33} & \QualPanel{583}{grounded}{58.96}\\[2pt]
\multicolumn{2}{@{}l@{\hspace{\QualGap}}}{\QualRef{upper-right; near center}} & \QualMeta{0.953}{QualGood}{upper-right; near center} & \QualMeta{NaN}{gray}{NaN} & \QualMeta{0.628}{QualBad}{upper-left; upper-right; near center} & \QualMeta{0.917}{QualBad}{upper-left; near center} & \QualMeta{0.881}{QualBad}{upper-left; near center} & \QualMeta{0.825}{QualGood}{upper-right; near center} & \QualMeta{0.831}{QualGood}{upper-right; near center} & \QualMeta{NaN}{gray}{NaN}\\[3pt]
\multicolumn{10}{@{}l@{}}{\QualCase{Spleen CT}{Where is the spleen?}}\\[2pt]
\QualPanel{865}{image}{} & \QualPanel{865}{gt}{} & \QualPanel{865}{spire}{98.65} & \QualPanel{865}{biomedparse}{98.04} & \QualPanel{865}{prsmed}{97.74} & \QualPanel{865}{cgreasoner}{88.59} & \QualPanel{865}{pixellm}{96.84} & \QualPanel{865}{lisa7b}{97.63} & \QualPanel{865}{lisa13b}{97.69} & \QualPanel{865}{grounded}{96.23}\\[2pt]
\multicolumn{2}{@{}l@{\hspace{\QualGap}}}{\QualRef{lower-left}} & \QualMeta{0.916}{QualGood}{lower-left} & \QualMeta{NaN}{gray}{NaN} & \QualMeta{0.641}{QualGood}{lower-left; upper-left} & \QualMeta{0.797}{QualBad}{upper-left} & \QualMeta{0.665}{QualBad}{upper-left} & \QualMeta{0.897}{QualGood}{lower-left} & \QualMeta{0.897}{QualGood}{lower-left} & \QualMeta{NaN}{gray}{NaN}\\[3pt]
\multicolumn{10}{@{}l@{}}{\QualCase{Liver CT}{Where is the liver?}}\\[2pt]
\QualPanel{2090}{image}{} & \QualPanel{2090}{gt}{} & \QualPanel{2090}{spire}{94.46} & \QualPanel{2090}{biomedparse}{78.90} & \QualPanel{2090}{prsmed}{79.68} & \QualPanel{2090}{cgreasoner}{78.98} & \QualPanel{2090}{pixellm}{79.55} & \QualPanel{2090}{lisa7b}{78.84} & \QualPanel{2090}{lisa13b}{79.53} & \QualPanel{2090}{grounded}{79.99}\\[2pt]
\multicolumn{2}{@{}l@{\hspace{\QualGap}}}{\QualRef{upper-left; upper-right; near center}} & \QualMeta{0.813}{QualGood}{upper-left; upper-right; near center} & \QualMeta{NaN}{gray}{NaN} & \QualMeta{0.775}{QualBad}{upper-left; near center} & \QualMeta{0.760}{QualGood}{upper-left} & \QualMeta{0.762}{QualGood}{upper-left} & \QualMeta{0.758}{QualGood}{upper-left; near center} & \QualMeta{0.759}{QualBad}{upper-left} & \QualMeta{NaN}{gray}{NaN}\\[3pt]
\multicolumn{10}{@{}l@{}}{\QualCase{Liver MRI}{Where is the liver?}}\\[2pt]
\QualPanel{1626}{image}{} & \QualPanel{1626}{gt}{} & \QualPanel{1626}{spire}{95.80} & \QualPanel{1626}{biomedparse}{94.19} & \QualPanel{1626}{prsmed}{95.33} & \QualPanel{1626}{cgreasoner}{91.65} & \QualPanel{1626}{pixellm}{92.40} & \QualPanel{1626}{lisa7b}{92.77} & \QualPanel{1626}{lisa13b}{95.19} & \QualPanel{1626}{grounded}{93.47}\\[2pt]
\multicolumn{2}{@{}l@{\hspace{\QualGap}}}{\QualRef{lower-left}} & \QualMeta{0.965}{QualGood}{lower-left} & \QualMeta{NaN}{gray}{NaN} & \QualMeta{0.807}{QualGood}{lower-left; near center} & \QualMeta{0.870}{QualBad}{upper-left} & \QualMeta{0.869}{QualBad}{upper-left} & \QualMeta{0.726}{QualBad}{upper-left; near center} & \QualMeta{0.923}{QualGood}{lower-left; near center} & \QualMeta{NaN}{gray}{NaN}\\[3pt]
\multicolumn{10}{@{}l@{}}{\QualCase{Prostate T2 MRI}{Where is the peripheral zone of the prostate?}}\\[2pt]
\QualPanel{2165}{image}{} & \QualPanel{2165}{gt}{} & \QualPanel{2165}{spire}{89.22} & \QualPanel{2165}{biomedparse}{88.89} & \QualPanel{2165}{prsmed}{0.00} & \QualPanel{2165}{cgreasoner}{28.65} & \QualPanel{2165}{pixellm}{83.37} & \QualPanel{2165}{lisa7b}{78.56} & \QualPanel{2165}{lisa13b}{78.03} & \QualPanel{2165}{grounded}{83.03}\\[2pt]
\multicolumn{2}{@{}l@{\hspace{\QualGap}}}{\QualRef{center; near center}} & \QualMeta{0.961}{QualGood}{center; near center} & \QualMeta{NaN}{gray}{NaN} & \QualMeta{0.526}{QualGood}{upper-left; lower-left; center; near center} & \QualMeta{0.901}{QualGood}{center; near center} & \QualMeta{0.827}{QualBad}{lower-left; near center} & \QualMeta{0.912}{QualGood}{center; near center} & \QualMeta{0.941}{QualGood}{center; near center} & \QualMeta{NaN}{gray}{NaN}\\[3pt]
\end{tabular}\par\vspace{3pt}
{\fontsize{7}{8}\selectfont
{\setlength{\fboxsep}{0pt}\fcolorbox{QualPred}{QualPred!25!white}{\rule{0pt}{4pt}\rule{7pt}{0pt}}}\,Prediction
\quad\textcolor{QualGT}{\rule[2pt]{10pt}{1pt}}\,GT
\quad\textcolor[HTML]{EF3B3B}{\rule[2pt]{10pt}{1pt}}\,Zoom ROI
\quad\textcolor{QualGood}{$\checkmark$ Correct Answer}
\quad\textcolor{QualBad}{$\times$ Incorrect Answer}
\quad PR: PRScore}\par
\endgroup
\caption{Selected qualitative comparisons on the additional dataset.
The full input image marks the shared zoom region in red; all mask panels
use the same crop. Ground-truth boundaries are blue and predicted regions
are yellow. Dice (\%) is measured on the full mask; PRScore and abbreviated
answers appear below each panel. Answer colors indicate the original ACC
judgments. NaN denotes metrics or answers that are not applicable.
GD + SAM denotes GroundingDINO+SAM-Med2D.}
\label{fig:external_qualitative}
\end{figure}

%% file: figures/failure_nine_cases.tex
\begin{figure}[!tp]
\centering
\begingroup
\definecolor{FailPred}{HTML}{F4BD20}
\definecolor{FailGT}{HTML}{EF4444}
\definecolor{FailGood}{HTML}{147A3D}
\definecolor{FailBad}{HTML}{BF2838}
\ifdefined\FailCellWidth\else\newlength{\FailCellWidth}\fi
\setlength{\FailCellWidth}{.315\textwidth}
\ifdefined\FailImageWidth\else\newlength{\FailImageWidth}\fi
\setlength{\FailImageWidth}{\FailCellWidth}
\def\FailImage#1#2{
  \begin{tikzpicture}[x=\FailImageWidth,y=-\FailImageWidth,inner sep=0,outer sep=0]
    \node[anchor=north west,inner sep=0] at (0,0)
      {\includegraphics[width=\FailImageWidth]{figures/failure_nine_zoom_v5/#1/image.png}};
    \input{figures/failure_nine_zoom_v5/#1/contours.tex}
    \input{figures/failure_nine_zoom_v5/#1/inset.tex}
    \node[anchor=north east,inner sep=0] at (.98,.02)
      {\begingroup\setlength{\fboxsep}{1pt}
       \colorbox{black}{\textcolor{white}{\sffamily\bfseries\fontsize{5.8}{6.5}\selectfont Dice #2}}
       \endgroup};
    \path[use as bounding box] (0,0) rectangle (1,1);
  \end{tikzpicture}
}

\def\FailCase#1#2#3#4#5#6{
  \begin{minipage}[t]{\FailCellWidth}
    \vspace{0pt}
    \centering\sffamily
    
  \begin{tikzpicture}[x=\FailImageWidth,y=-\FailImageWidth,inner sep=0,outer sep=0]
    \node[anchor=north west,inner sep=0] at (0,0)
      {\includegraphics[width=\FailImageWidth]{figures/failure_nine_zoom_v5/#1/image.png}};
    \input{figures/failure_nine_zoom_v5/#1/contours.tex}
    \input{figures/failure_nine_zoom_v5/#1/inset.tex}
    \node[anchor=north east,inner sep=0] at (.98,.02)
      {\begingroup\setlength{\fboxsep}{1pt}
       \colorbox{black}{\textcolor{white}{\sffamily\bfseries\fontsize{5.8}{6.5}\selectfont Dice #2}}
       \endgroup};
    \path[use as bounding box] (0,0) rectangle (1,1);
  \end{tikzpicture}
\par\vspace{1pt}
    \raggedright\fontsize{5.6}{6.4}\selectfont
    \textbf{Q:} #4\par
    \textbf{Ref:} #5\par
    \textbf{Ans:} \ifnum#3=1\textcolor{FailGood}{#6}
                  \else\textcolor{FailBad}{#6}\fi\par
  \end{minipage}
}
\def\FailRowLabel#1{
  \begin{minipage}[t]{14pt}
    \vspace{0pt}
    \begin{minipage}[c][\FailImageWidth][c]{14pt}
      \centering\rotatebox{90}{\sffamily\bfseries\fontsize{7}{8}\selectfont #1}
    \end{minipage}
  \end{minipage}
}
\setlength{\tabcolsep}{1pt}
\renewcommand{\arraystretch}{0}
\begin{adjustbox}{max width=\linewidth}
\begin{tabular}{@{}cccc@{}}
\FailRowLabel{PosMed: Polyp Endoscopy} &
\FailCase{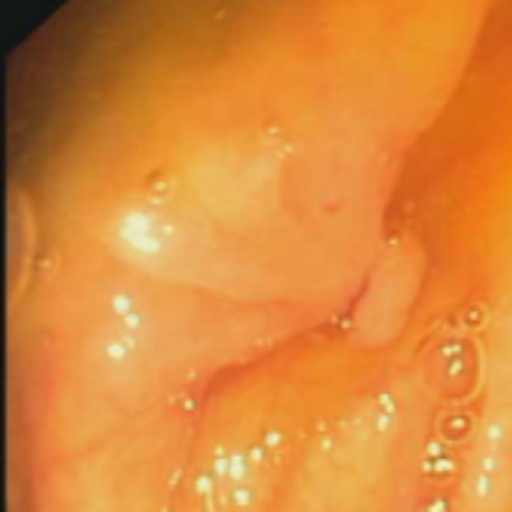}{16.3\%}{1}{In which part of the image is the tumor located?}{The tumor is positioned towards the top left and near the center of the image.}{The tumor is positioned in the top left and near the center of the image.} &
\FailCase{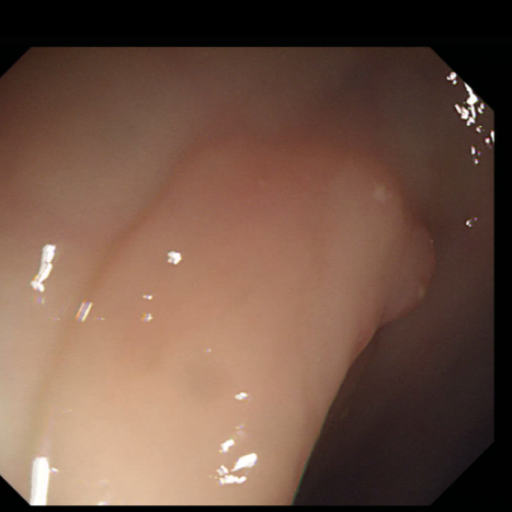}{13.4\%}{0}{Is the tumor positioned near the center of the image?}{No, the tumor is located in the top right portion of the image and is not close to the center.}{No, the tumor is located near the center of the image.} &
\FailCase{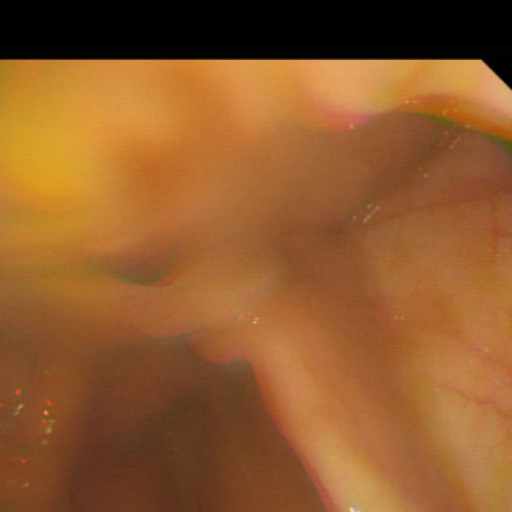}{7.0\%}{1}{What is the location of the detected lesion in the image?}{The lesion is positioned in the central region of the image.}{The lesion is positioned close to the center of the image.} \\
\noalign{\vskip3pt}
\FailRowLabel{PosMed: Lung CT} &
\FailCase{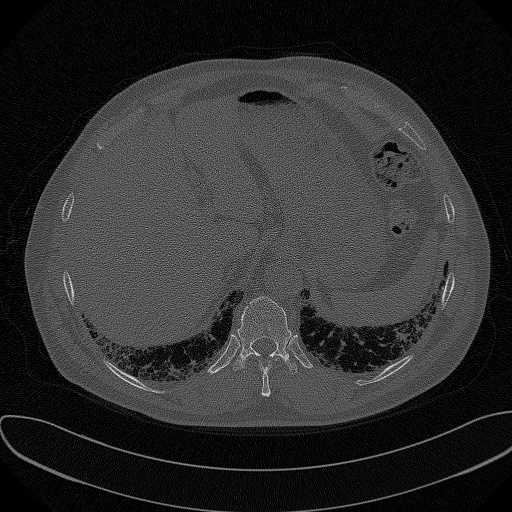}{98.0\%}{0}{Can you describe the positions of the two anatomical abnormalities observed?}{One anatomical abnormality is found in the lower right portion of the lung, while the other is located in the lower left region.}{The first anatomical abnormality is found in the upper right area, while the second is located in the lower right region of the CT image.} &
\FailCase{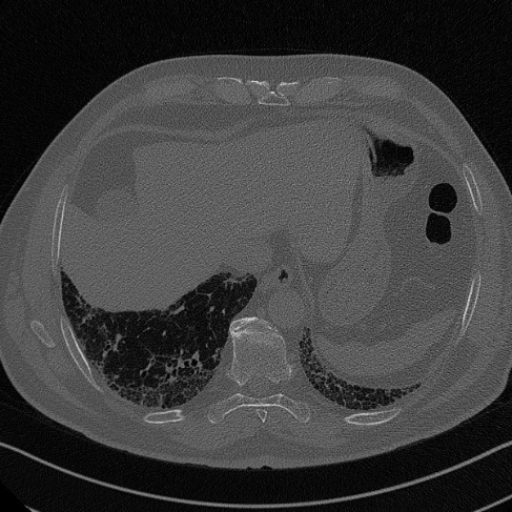}{98.7\%}{0}{Can you describe the location of both anatomies in the CT image?}{One anatomy is located in the lower left segment, while the other is found in the lower right segment of the lung.}{Both anatomies are located in the lower left portion of the lung.} &
\FailCase{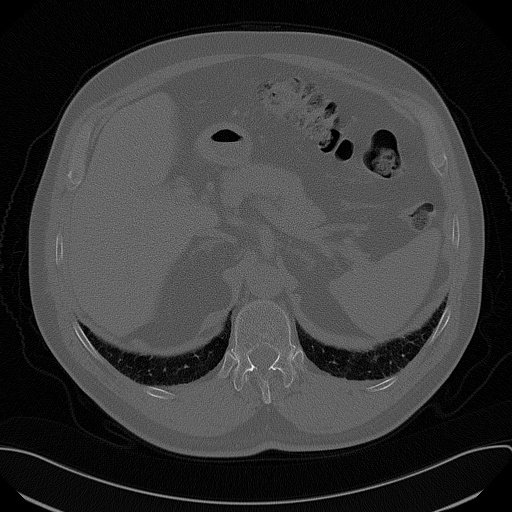}{98.4\%}{0}{Can you describe the positions of the two anatomies detected in the lung?}{One anatomy is found in the lower right part of the lung, while the other is located in the lower left area.}{The first anatomy is situated in the upper right lobe, and the second is located in the lower left lobe.} \\
\noalign{\vskip3pt}
\FailRowLabel{External: Pancreas CT} &
\FailCase{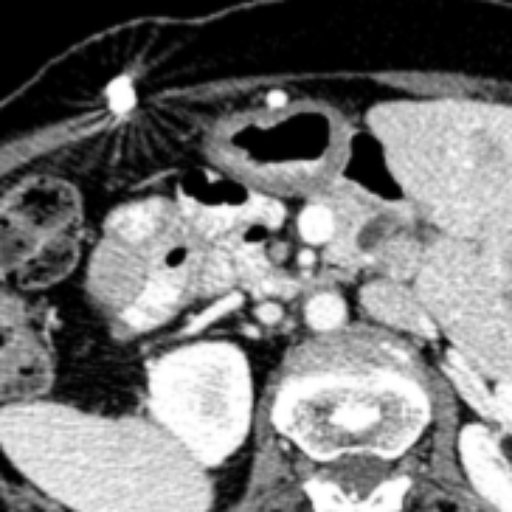}{21.3\%}{0}{Give the image-plane position of the pancreas in this CT view.}{The region occupied by pancreas is in the upper-right quadrant and close to the image center.}{The region occupied by pancreas is in the upper-left quadrant and close to the image center.} &
\FailCase{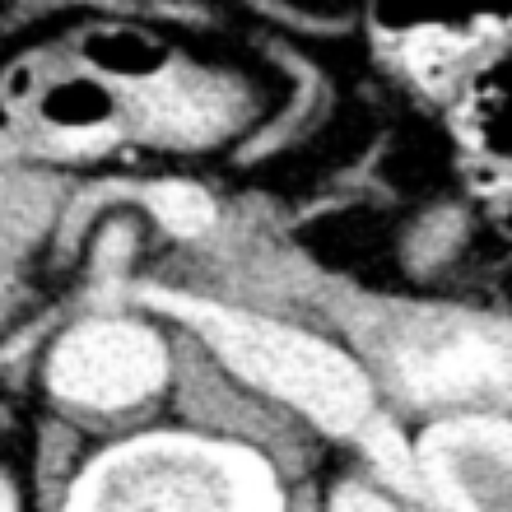}{38.2\%}{1}{Give the image-plane position of the pancreas in this CT view.}{The region occupied by pancreas is in the upper-right quadrant and close to the image center.}{The region occupied by pancreas is in the upper-right quadrant and close to the image center.} &
\FailCase{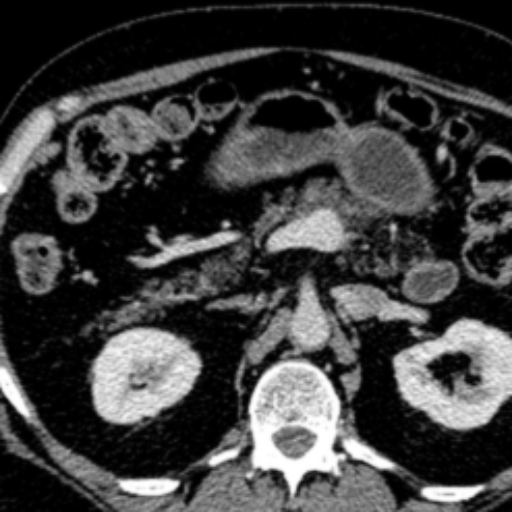}{36.9\%}{0}{State where the pancreas lies relative to the image frame in this CT image.}{The region occupied by pancreas is in the center of the image and close to the image center.}{The annotation for pancreas occupies the upper-left and upper-right regions of the image. All annotated regions lie near the image center.} \\
\end{tabular}
\end{adjustbox}\par\vspace{2pt}
{\footnotesize
\textcolor{FailGT}{\rule[2pt]{10pt}{1pt}}\,GT contour\quad
{\setlength{\fboxsep}{0pt}\fcolorbox{FailPred}{FailPred!25!white}{\rule{0pt}{5pt}\rule{7pt}{0pt}}}\,Prediction\quad
\textcolor{FailGood}{$\checkmark$}\,Qwen ACC correct\quad
\textcolor{FailBad}{$\times$}\,Qwen ACC incorrect}
\endgroup
\caption{Representative failure cases from PosMed polyp endoscopy
(top row), PosMed lung CT (middle row), and the external pancreas CT
dataset (bottom row).}
\label{fig:failure_nine_cases}
\end{figure}